\pdfoutput=1
\newif\ifanonymous \anonymousfalse
\newif\ifhighlight \highlightfalse
\ifanonymous\PassOptionsToClass{doubleblind}{elsarticle}\fi
\documentclass[preprint,12pt,authoryear]{elsarticle}

\usepackage{amsmath,amsfonts,amssymb}
\usepackage{algorithmic}
\usepackage{algorithm}
\usepackage{array}
\usepackage{subcaption}
\usepackage{textcomp}
\usepackage{booktabs}
\usepackage{diagbox}
\usepackage{multirow}
\usepackage{url}
\usepackage{verbatim}
\usepackage{graphicx}
\usepackage{xcolor}
\usepackage{hyperref}
\usepackage{xspace}
\usepackage{wrapfig}

\usepackage{tikz}
\definecolor{creal}{HTML}{94CDC6}
\definecolor{creal_edge}{HTML}{5EB4AA}
\definecolor{csg1}{HTML}{F29BA2}
\definecolor{csg2}{HTML}{F9D0AF}
\definecolor{csg3}{HTML}{EA9393}
\definecolor{csgxl}{HTML}{FABE7F}
\definecolor{csdv14}{HTML}{F3E1B4}
\definecolor{csdv21}{HTML}{FDDEA3}

\usepackage{pifont}
\usepackage[dvipsnames]{xcolor}

\newcommand{\cmark}{\textcolor{ForestGreen}{\ding{51}}}
\newcommand{\xmark}{\textcolor{BrickRed}{\ding{55}}}

\usepackage{comment}

\newcommand{\method}{CFD-RR\xspace}

\newcommand{\revcolor}{\ifhighlight\color{blue}\fi}
\newcommand{\REV}[1]{\ifhighlight\textcolor{blue}{#1}\else#1\fi}

\journal{Computer Vision and Image Understanding}

\begin{document}

\begin{frontmatter}

\title{Continual Facial Deepfake Detection\\Using Relative Representations}

\author[indip]{Gianluca~Giuliani}
\ead{giulianigianluca495@gmail.com}
\author[unitn]{Niccolò~Biondi\corref{cor1}}
\cortext[cor1]{Corresponding author.}
\ead{niccolo.biondi@unitn.it}
\author[cnit]{Andrea~Ciamarra}
\ead{andrea.ciamarra@unifi.it}
\author[cnit,mercatorum]{Roberto~Caldelli}
\ead{roberto.caldelli@unifi.it}
\author[unifi]{Alberto~Del~Bimbo}
\ead{alberto.delbimbo@unifi.it}

\affiliation[indip]{
  country={Independent Researcher}
}

 \affiliation[unifi]{
   organization={University of Florence},
   city={Florence},
   country={Italy}
 }

\affiliation[unitn]{
  organization={University of Trento},
  city={Trento},
  country={Italy}
}

\affiliation[cnit]{
  organization={CNIT},
  city={Florence},
  country={Italy}
}

\affiliation[mercatorum]{
  organization={Universitas Mercatorum},
  city={Rome},
  country={Italy}
}

\begin{abstract}
Facial deepfake detection is increasingly challenged by the rapid emergence of new generative models, whose artifacts may differ substantially from those observed during training.
While existing detectors often achieve strong closed-set performance, adapting them to new forgery domains can cause catastrophic forgetting.
In this work, we formulate facial image deepfake detection as a dataset-incremental learning problem, where the binary task remains fixed but the fake distribution changes over time, and previous synthetic samples are not stored or replayed.
We propose \method, a Continual Facial Deepfake detection approach based on Relative Representations.
\method keeps the backbone frozen, selects a fixed set of real facial anchors, and represents each image through its similarities to these anchors, enabling lightweight updates in which only a compact classifier is trained across sequential domains. We evaluate \method on HQFD, a novel facial deepfake benchmark, and on the established CDDB benchmark.
Results show that \method achieves strong final AUC, reduces forgetting, and improves forward transfer compared with representative continual-learning baselines. The HQFD dataset and code are available at \mbox{\href{https://niccobiondi.github.io/projects/cfd-rr/}{in the project page}}.
\end{abstract}


\end{frontmatter}

\section{Introduction}
\label{sec:introduction}

The integrity of visual media has become a central concern in modern information security, particularly for human facial imagery~\citep{verdoliva2020media,tolosana2020deepfakes,mirsky2021creation,pei2024deepfake}.
Recent advances in Generative Artificial Intelligence, in particular, have substantially lowered the barrier to producing highly realistic facial forgeries and fully synthetic faces, raising serious risks for crucial scenarios such as biometric authentication, identity verification, digital evidence, and public trust \cite{khan2025generative}.
As a consequence, facial deepfake detection has become a central research topic in computer vision and multimedia forensics, with growing attention shifting from closed-set accuracy toward robustness to unseen and evolving manipulation techniques.

A major challenge is that the generative landscape is inherently non-stationary.
Early synthetic face generators often introduced visible or easily detectable artifacts, whereas modern generative models require forensic analysis at a much finer level.
The evolution from Generative Adversarial Networks (GANs)~\citep{goodfellow2014generative}
and StyleGAN-based architectures~\citep{karras2019style,karras2020analyzing,karras2021alias,sauer2022stylegan}
to diffusion-based models~\citep{ho2020denoising,rombach2022high}
has introduced substantially different synthesis mechanisms and, consequently, different visual,
spectral, and statistical traces.
Deepfake detectors deployed in practice are therefore expected to face forgery domains that may differ significantly from those observed during training.

Although many detectors report strong performance on closed-set benchmarks, their generalization to unseen generators and out-of-distribution synthetic domains remains limited.
Models trained on a fixed set of manipulation methods often fail when evaluated on images produced by novel architectures, different training pipelines, or more recent generative families~\citep{wang2020cnn,chai2020makes,frank2020leveraging,ojha2023towards,cozzolino2024raising}.
This limitation has motivated several research directions, including RGB-domain artifact analysis, frequency-domain cues, patch-based forensic features, and stronger pretrained visual backbones.
However, most approaches still assume a static training scenario, where the detector is trained once on a fixed collection of real and fake images and then evaluated on future data.
This assumption is restrictive in real-world settings, where new deepfake generators emerge sequentially and may introduce previously unseen artifacts.
Furthermore, naively finetuning pretrained detectors suffers from catastrophic forgetting~\citep{mccloskey1989catastrophic} and degrades under distribution shifts~\citep{li2025clip}.

A natural way to address this evolving scenario is to formulate facial deepfake detection as a continual learning problem. In this setting, the detector is progressively updated as new forgery datasets become available, each associated with different generators, implementations, or synthesis domains. Early work by \citep{marra2019incremental} adapted the iCaRL framework~\citep{rebuffi2017icarl} to mitigate forgetting through exemplar replay across previously observed GAN generators. Building upon this idea, \citep{kim2021cored} combined memory replay with teacher-student knowledge distillation (KD)~\citep{hinton2015distilling} to reduce catastrophic forgetting, and evaluated continual learning on both GAN-generated and manipulated images. More recently, \citep{li2023continual} and \citep{tassone2024continuous} compared distillation-, replay- and regularization-based continual learning strategies across GAN, non-GAN and unknown models. However, these evaluations do not include recent high-fidelity generators such as StyleGAN3~\citep{karras2021alias}, StyleGAN-XL~\citep{sauer2022stylegan}, or latent diffusion models such as Stable Diffusion~\citep{rombach2022high}. Similarly, \citep{pan2023dfil} proposed a multi-perspective knowledge distillation framework combined with memory replay, but evaluated only on manipulated images rather than fully synthetic facial images. Overall, existing continual deepfake detection methods mitigate forgetting primarily through exemplar replay, often complemented by knowledge distillation or parameter regularization, while their evaluation protocols remain limited with respect to modern high-fidelity generative models and realistic high-resolution synthetic faces. To address these limitations, we introduce HQFD, a high-quality facial deepfake benchmark containing high-resolution and photorealistic facial images generated by recent GANs and diffusion-based models, together with corresponding real images from FFHQ~\citep{ffhqdataset}. HQFD enables systematic evaluation of continual deepfake detectors under different domain-incremental scenarios, including chronological, generator-family, and random learning orders.

Despite the effectiveness of existing continual deepfake detectors, replay-based strategies introduce practical limitations for forensic applications.\\While rehearsal-based continual learning can mitigate forgetting by storing and replaying previous samples~\citep{rebuffi2017icarl}, storing previous synthetic datasets may be infeasible due to storage requirements, data availability constraints, licensing restrictions, or privacy concerns.
We therefore focus on rehearsal-free dataset-incremental facial deepfake detection, where each learning step introduces a new forgery domain without replaying previously observed synthetic samples. Unlike standard class-incremental learning, where new semantic categories are introduced, the semantic task remains binary, namely distinguishing real from fake facial images, while the distribution of the fake class changes across learning steps. At each learning step, real samples are available as the genuine counterpart of the current binary detection task, whereas previous fake samples are not stored or replayed. Consequently, the objective is to preserve the ability to detect previously observed forgery domains while adapting to newly emerging generators without relying on rehearsal.
To address this challenge, we propose \method, a continual facial deepfake detection approach based on Relative Representations~\citep{moschella2022relative}.

Unlike previous continual learning methods~\citep{marra2019incremental,kim2021cored,tassone2024continuous,pan2023dfil} which preserve knowledge through exemplar replay or parameter regularization, \method mitigates forgetting by constructing a stable feature representation that remains fixed throughout the continual learning process.
Our key intuition is that, while synthetic faces change as new generators emerge, authentic facial images provide a comparatively stable reference domain.
To exploit this asymmetry, \method selects a fixed set of real samples as anchors and maps backbone features through a deterministic, non-trainable transformation, so that each image is represented by its similarities to these anchors rather than by absolute feature coordinates that may be sensitive to generator-specific shifts.
Since the backbone is frozen and the anchors are fixed, the anchor embeddings remain unchanged throughout the continual learning sequence.
The resulting relative mapping defines a stable representation space in which samples from both previous and newly introduced forgery domains are encoded with respect to the same real-image reference frame.
The classifier is therefore updated over a fixed relational representation, making previously learned decision regions less susceptible to representation drift and reducing the risk that adaptation to a new generator overwrites information needed to detect earlier forgery domains.
By preserving the representation rather than replaying previous data, \method mitigates catastrophic forgetting while continually adapting to newly emerging forgery domains.
\begin{figure}[!t]
\centering
\begin{subfigure}[t]{0.47\textwidth}
\centering
\includegraphics[trim={0.7cm 0 0.3cm 0},clip,height=6cm]{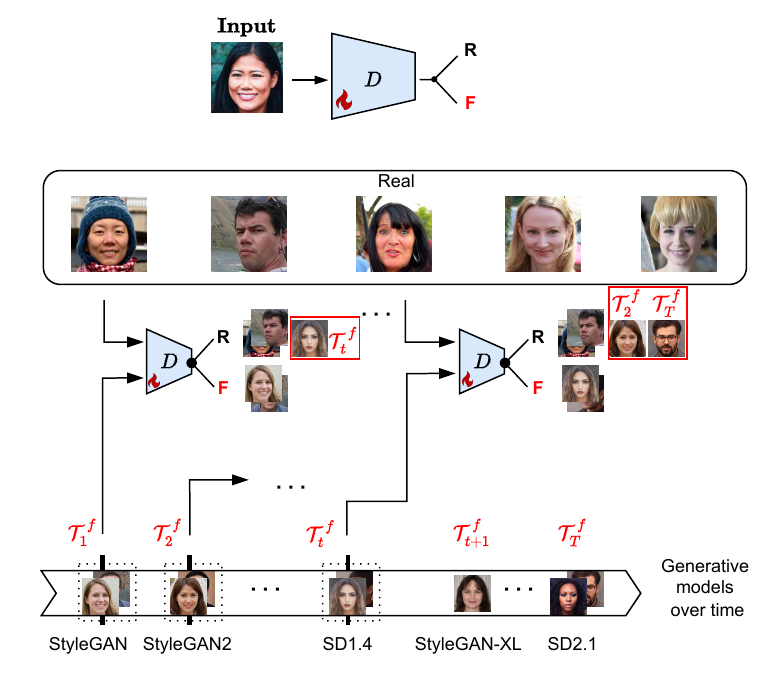}
\caption{Conventional Deepfake Detection}
\label{fig:workflow_left}
\end{subfigure}
\hfil
\begin{subfigure}[t]{0.47\textwidth}
\centering
\includegraphics[trim={0.5cm 0 1cm 0},clip,height=6cm]{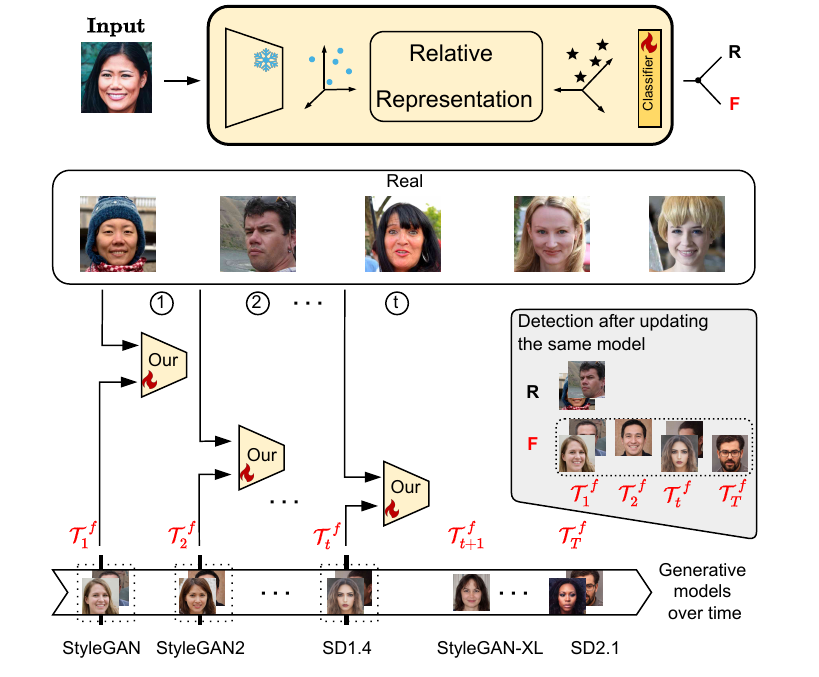}
\caption{Our proposed  \method}
\label{fig:workflow_right}
\end{subfigure}
\caption{Overview of our proposed \method. (a) Conventional detectors $\mathbf{D}$ learn to distinguish real from fake anomalies using a specific fake generator $\mathcal{T}_t^f$, but struggle to adapt to unseen generators over time, and fine-tuning often causes catastrophic forgetting. (b) \method addresses this limitation with a dataset-incremental continual learning framework that leverages relative representations anchored by real samples, improving adaptation to unseen generators while preserving prior knowledge.}
\label{fig:workflow}
\end{figure}
This design enables lightweight continual adaptation, since the backbone and relative mapping remain fixed while only a compact classifier is updated across sequential domains.
The overall workflow of our approach is shown in Fig.~\ref{fig:workflow}.

The main contributions of this work are summarized as follows:
\begin{itemize}
    \item We formulate facial image deepfake detection as a rehearsal-free dataset-incremental learning problem, where new forgery domains are observed sequentially, real samples remain available as the genuine counterpart of the binary task, and previous synthetic training samples are not stored or replayed.

    \item We propose \method, a continual facial deepfake detection approach based on real-anchored relative representations. \method maps frozen backbone features into an anchor-defined relative space through a deterministic, non-trainable transformation computed with respect to fixed real facial anchors, enabling lightweight updates in which only a compact classifier is trained across sequential domains.

    \item We introduce HQFD, a high-quality facial deepfake benchmark built from FFHQ real images and recent GAN- and diffusion-based synthetic face generators, and evaluate \method under chronological, generator-family, and random continual orders.

    \item We further evaluate \method on the established CDDB benchmark, including Easy, Hard, Long, and Grouped Long protocols, to assess robustness under more heterogeneous fake-media streams. Across both benchmarks, \method achieves strong final AUC and balanced accuracy, reduced forgetting, and improved forward transfer compared with standard fine-tuning and representative continual-learning baselines.
\end{itemize}

The remainder of the paper is organized as follows.
Sec.~\ref{sec:related_work} reviews related work on deepfake detection and continual learning.
Sec.~\ref{sec:problem_formulation} formalizes the rehearsal-free dataset-incremental setting considered in this work.
Sec.~\ref{sec:method} introduces \method and its real-anchored relative representation.
Sec.~\ref{sec:experiments} reports the experimental evaluation on HQFD and CDDB, using AUC-based and balanced accuracy-based (ACC-based) continual-learning metrics to assess final performance, forgetting, and forward transfer. Finally, Sec.~\ref{sec:limitation_future_work} discusses the main limitations of the proposed approach and outlines future research directions, while  Sec.~\ref{sec:conclusions} concludes the paper.

\section{Related Work}
\label{sec:related_work}

Recent generative models have substantially improved the synthesis of high-quality and high-resolution images.
Among GAN-based architectures, the StyleGAN family~\citep{karras2019style,karras2020analyzing,karras2021alias,sauer2022stylegan} has shown a strong ability to model complex image distributions and generate realistic class-specific content, including human faces.
Diffusion-based models have further expanded the generative landscape.
Latent diffusion models, including Stable Diffusion~\citep{rombach2022high}, generate images by conditioning an iterative denoising process on text and/or image prompts, enabling realistic visual content across several categories, including people and human faces.
As a result, distinguishing real from AI-generated content has become increasingly challenging, motivating numerous detection approaches aimed at limiting misinformation and reducing privacy and security threats~\citep{gragnaniello2021gan}.

\subsection{Spatial-based approaches}
Existing image-based detectors typically exploit artifacts extracted from specific signal domains.
A first group of methods operates directly on RGB pixels or on visual representations learned from RGB images.
\citep{wang2020cnn} introduced a CNN-based detector capable of generalizing across different CNN-generated image datasets.
\citep{barni2020cnn} computed cross-band co-occurrence matrices from RGB images and used them as input to CNNs to capture inter-channel inconsistencies, while \citep{qiao2023csc} further improved detection by leveraging cross-color spatial co-occurrence matrices as discriminative features.
Other approaches have leveraged self-blended images (SBIs) for deepfake detection. While conventional deepfakes are typically created by blending facial regions from a source image onto a target image, \citep{shiohara2022detecting} generated SBI samples with multiple transformations to simulate common manipulation artifacts and improve generalization. Building upon this idea, \citep{liu2024enhancing} incorporated SBIs into a dual-branch framework that jointly learns image and residual representations. More recently, \citep{han2025deepfake} improved cross-dataset generalization by jointly exploiting low-level spatial artifacts and high-level semantic inconsistencies through facial embedding discrepancies. Although these methods generalize well to unseen manipulation techniques, they are primarily designed for partially manipulated face scenarios and are less effective for fully synthetic images generated by modern generative models.
\citep{cozzolino2021towards} adopted a contrastive learning strategy with strong data augmentation to improve robustness across diverse image sources.
\citep{mandelli2022detecting} proposed an ensemble of CNNs trained to enhance generalization to previously unseen synthetic images.
Complementarily, \citep{chai2020makes} focused on local image statistics by training a patch-based classifier with limited receptive fields, while \citep{tan2023learning} transformed images into gradient-based representations before classification.
Since altered and AI-generated images are not produced by a standard camera acquisition process, acquisition-related inconsistencies have also been investigated.
Surface-frame features reveal fine-grained distortions between real and fake images~\citep{ciamarra2024deepfake}, including inconsistencies observed under different scene perspectives~\citep{ciamarra2024detecting}.
Further improvements have been obtained by combining surface frames with UV textures extracted from 3D Morphable Models (3DMM)~\citep{affatato20253d}.
More recent methods rely on stronger pretrained backbones, such as CLIP ViT, to extract visual features and train lightweight classifiers on top of them, showing improved generalization across generative models~\citep{ojha2023towards,cozzolino2024raising,koutlis2024leveraging, berlincioni2025clip}. However, these approaches fail to generalize to high-quality images and require fine-tuning to adapt to more realistic real-world datasets~\citep{li2025clip} due to domain shift, while also exhibiting catastrophic forgetting. To address these issues, our approach leverages a continual learning strategy to adapt to emerging generators, resulting in limited catastrophic forgetting and robust performance across multiple generators.

\subsection{Frequency-based approaches}
Another prominent direction analyzes synthetic traces in the frequency domain rather than in the RGB space.
\citep{frank2020leveraging} identified frequency anomalies induced by upsampling operations, while \citep{zhang2019detecting} used AutoGAN to simulate GAN artifacts and trained a detector on frequency-spectrum representations to improve generalization.
\citep{jeong2022frepgan} introduced FrePGAN, which generates frequency-level perturbations and employs a ResNet50 classifier to distinguish real from fake images.
FSBI~\citep{hasanaath2025fsbi} improves upon traditional self-blended images (SBI)~\citep{shiohara2022detecting} by introducing Discrete Wavelet Transform (DWT) to capture hidden, frequency-domain anomalies that spatial methods miss.
Although frequency-based methods can improve robustness in some settings, most existing detectors are still evaluated under closed-set or limited cross-domain protocols and do not explicitly address the sequential emergence of new generators.
The continuous proliferation of generative tools and implementations limits the long-term reliability of static detectors.
Even when a detector learns useful real-versus-fake cues, images generated by newly released models may contain visual, semantic, spectral, or statistical properties that were absent during training.
Moreover, fine-tuning a detector on new fake domains can overwrite previously learned decision boundaries, leading to catastrophic forgetting.
In this work, we therefore consider facial deepfake detection as a dataset-incremental learning problem, where each incremental step introduces a new fake generator or dataset, while the binary decision problem remains real versus fake and the real domain acts as a stable reference distribution.

\subsection{Continual learning based approaches}
Continual learning has been widely studied in computer vision, especially for image classification, but remains comparatively less explored in deepfake detection.
\citep{marra2019incremental} were among the first to investigate incremental learning for detecting and classifying GAN-generated images, relying on iCaRL~\citep{rebuffi2017icarl}.
A related incremental formulation was later explored for video deepfake detection by \citet{khan2021video}. \citet{kim2021cored} proposed COReD, combining knowledge distillation with a representation learning loss to preserve fake-media detection performance across domains.
\citet{pan2023dfil} introduced DFIL, which learns semantically consistent representations through supervised contrastive learning and exploits a curated replay set to retain domain-invariant forgery clues.
However, many of these approaches have been tested on classical manipulations, limited-scale settings, or earlier GAN families such as ProGAN and StarGAN, with less emphasis on high-resolution facial images generated by recent StyleGAN and diffusion-based models.

To support more systematic evaluation, \citet{li2023continual} introduced CDDB, a continual deepfake detection benchmark containing multiple fake sources and sequence lengths.
\REV{Recent rehearsal-free approaches to continual deepfake detection rely on pretrained Vision Transformers and vision-language models, and exploit prompt learning to preserve the knowledge encoded in the frozen backbone.
S-Prompts~\citep{wang2022s} freezes a pretrained Transformer and learns independent domain-specific prompts, which are selected at inference through a K-NN domain identifier. \citet{nicolas2024mopclip} extended this paradigm with a mixture of prompt-tuned CLIP models that learns domain-specific visual and textual prompts to improve robustness to unseen domains. Prompt2Guard~\citep{laiti2024conditioned}, specifically designed for continual deepfake detection, employs domain-specific multimodal read-only prompts together with prediction ensembling. These methods limit interference by isolating domain knowledge in dedicated prompt parameters while keeping the pretrained encoder frozen, but they introduce domain-specific trainable components and require domain selection or aggregation at inference. Moreover, their prompts are learnable tokens prepended to the patch tokens of a Vision Transformer, which have no direct counterpart in the ResNet-50 backbone adopted in this work and in all compared baselines. A direct comparison would therefore conflate the continual-learning strategy with the backbone architecture and its large-scale vision-language pretraining; for this reason, all methods are compared on a common ResNet-50 backbone.}
Despite its importance, CDDB does not include several high-realism facial generators considered in this work, such as StyleGAN2~\citep{karras2020analyzing}, StyleGAN3~\citep{karras2021alias}, StyleGAN-XL~\citep{sauer2022stylegan}, and Stable-Diffusion-based generators~\citep{rombach2022high}.
Building on CDDB, \citep{tassone2024continuous} proposed a pipeline based on Knowledge Distillation (KD)~\citep{hinton2015distilling} and Elastic Weight Consolidation (EWC)~\citep{kirkpatrick2017overcoming} to adapt fake-media detectors to short and long fake sequences from CDDB.
\citep{fontana2025revisiting} evaluated CNN and Transformer-based backbones by updating the classifier and investigating various existing continual learning strategies, including replay, EWC, CLS-ER, and DER++. To do so, they simulated a real-world scenario by following the chronological order of data acquisition to reflect the nature release of deepfake generators; however, their experiments were limited to more heterogeneous datasets and relatively low-resolution images. In contrast, our continual learning approach also considers the chronological order but specifically focuses on high-resolution, high-quality facial images. \citep{khalid2026frocl} proposed FRoCL, a modular framework designed for manipulated facial images that employs a teacher-student learning approach and replay memory, in which training occurs at the loss level while the classifier head and backbone remain unchanged.

Motivated by these limitations, we focus on high-resolution, realistic facial images generated by recent StyleGAN and Stable Diffusion implementations, and formulate detection as a rehearsal-free dataset-incremental problem.
In this setting, the binary task remains fixed, namely real-versus-fake classification, while the fake distribution changes as new generative domains are observed sequentially.
We propose \method, a continual facial deepfake detector that maps frozen backbone features into a relative representation space~\citep{moschella2022relative}.
Rather than defining the representation with respect to previously observed fake generators, \method computes cosine similarities to a fixed set of real facial anchors, so that all samples are encoded through the same authentic reference frame.
Since the backbone, anchors, and relative projection remain fixed, only the final binary classifier is updated across incremental steps, while the overall number of model parameters remains constant.
This design enables lightweight adaptation to newly observed generators while reducing representation drift and limiting catastrophic forgetting in the absence of replay.

\section{Problem Formulation}
\label{sec:problem_formulation}

We consider facial image deepfake detection in a rehearsal-free dataset-incremental setting.
A detector $D_t$ at learning step $t$ is composed of a feature backbone $\phi_t$ and a binary classifier $g_t$, and outputs the probability that an input facial image $x$ is fake.
The detector is updated over a sequence of learning steps indexed by $t=1,\dots,N$.
Each step introduces fake facial images produced by a newly observed synthetic source, such as a generator family, model version, or generation pipeline.
We use the term \emph{synthetic source} to denote a change in the fake-image generation process, while the semantic task and the real-image set remain fixed.

At step $t$, the available training data are
\begin{equation}
\label{eq:continual_training_set}
\mathcal{T}_t = \mathcal{T}^{r} \cup \mathcal{T}^{f}_t ,
\end{equation}
where $\mathcal{T}^{r}$ denotes the fixed set of real facial images shared across all learning steps, and $\mathcal{T}^{f}_t$ contains fake facial images generated by the current synthetic source.

This formulation reflects the asymmetric nature of continual facial deepfake detection.
The real class is constrained to genuine human faces and provides a persistent reference distribution throughout the sequence.
In contrast, the fake class is non-stationary: each newly observed synthetic source may introduce artifacts, statistics, or semantic regularities that were absent from earlier fake domains.
Moreover, previous fake training sets $\{\mathcal{T}^{f}_i\}_{i<t}$ are unavailable during step $t$ and are neither stored nor replayed.
This rehearsal-free constraint is motivated by practical forensic scenarios, where past synthetic datasets may be large, restricted by licensing, unavailable after deployment, or undesirable to retain.

This setting differs from standard class-incremental learning.
The label space does not expand over time, and no new semantic class is introduced.
At every step, the task remains the same binary classification problem:
\[
y \in \{0,1\},
\qquad
y=0 \text{ for real images},
\qquad
y=1 \text{ for fake images}.
\]
The continual-learning difficulty therefore does not arise from adding new classes, but from the progressive shift of the fake distribution.
The detector must adapt to the fake traces introduced by the current synthetic source while preserving its ability to detect fake images produced by sources observed in previous steps.

After each update, the detector is evaluated on all fake domains observed so far, each paired with the same real facial test distribution.
The objective is to learn a sequence of detectors $\{D_t\}_{t=1}^{N}$ such that, after step $t$, $D_t$ performs well on the current fake distribution $\mathcal{T}^{f}_t$ while maintaining performance on previously observed fake distributions $\{\mathcal{T}^{f}_i\}_{i<t}$.
This captures the stability--plasticity trade-off in continual deepfake detection: the detector must remain plastic enough to incorporate traces introduced by new synthetic sources, while remaining stable enough to retain discriminative cues learned from earlier ones.

\section{Proposed Method}
\label{sec:method}

\begin{figure}[t]
\centering
\includegraphics[width=\linewidth]{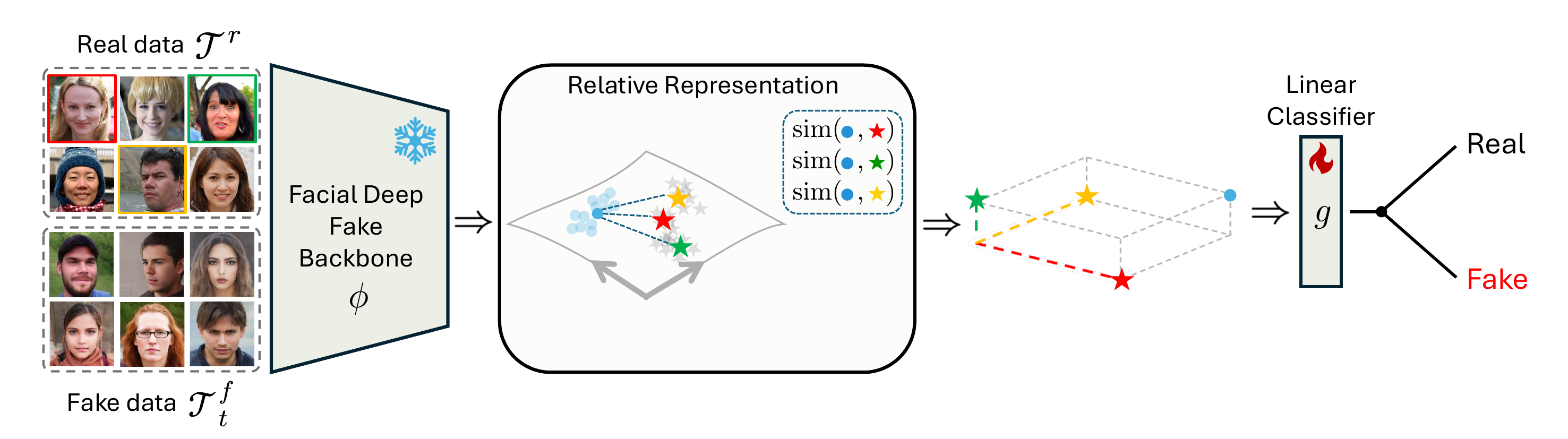}
\caption{Our proposed \method. A frozen backbone extracts a normalized embedding from the input face, which is compared via cosine similarity with a fixed set of real anchors (star markers). The resulting similarity vector forms a relative representation that a binary classifier uses to predict whether the input is real or fake. During continual learning, only the classifier is updated, while the backbone and anchors remain fixed. At each training step $t$, fake data $\mathcal{T}^f_t$ are used, whereas the real set $\mathcal{T}^r$ remains unchanged.}
\label{fig:arch}
\end{figure}

We propose \method, a continual facial deepfake detection approach based on real-anchored relative representations.
Starting from an initial detector trained on the first binary task $\mathcal{T}^{r} \cup \mathcal{T}^{f}_{1}$, \method reuses its feature backbone as a fixed image encoder for the subsequent continual sequence.
This corresponds to the practical scenario in which an existing detector is already available for an initial fake source, and the goal is to update it as new synthetic sources are observed.

In \method, the classifier is not trained directly on the absolute coordinates of the backbone feature vector.
Instead, each image is represented by measuring the similarity between its backbone embedding and a subset of real training images, used as anchors.
The anchor images are selected once from the fixed real set $\mathcal{T}^{r}$.
Since both the anchor set and the backbone remain unchanged after the initial task, the anchors occupy fixed positions in the backbone feature space throughout the continual sequence.
Thus, samples from all incremental steps are encoded with respect to the same real-image reference set, independently of the generator observed at each step.

This design is motivated by the asymmetry of the continual deepfake detection problem.
The fake distribution changes whenever a new generator is introduced, whereas the real images provide a persistent reference for comparing all samples.
For this reason, \method does not characterize fake images by their similarity to a specific previously observed generator.
Rather, it describes each image according to its relation with fixed real anchors.
This reduces the dependence of the classifier on generator-specific feature directions and keeps the representation used for continual updates consistent across learning steps.

Fig.~\ref{fig:arch} illustrates the proposed approach.
Given an input image, the frozen backbone extracts a feature embedding, which is mapped into a vector of cosine similarities with respect to the real anchors.
The resulting relative representation is used to train the binary classifier, which is the only component updated during the continual sequence.

\subsection{Real-Anchored Relative Representation}
\label{subsec:relative_mapping}

Let $\phi$ be the feature backbone of an initial facial deepfake detector trained on $\mathcal{T}_1 = \mathcal{T}^{r} \cup \mathcal{T}^{f}_{1}$.
Given an input image $x$, we define its normalized backbone embedding as
\begin{equation}
\mathbf{z}(x)=\frac{\phi(x)}{\|\phi(x)\|_2} \in \mathbb{R}^{d}.
\end{equation}
After the initial training stage, $\phi$ is frozen and reused for all subsequent continual updates.
This ensures that samples from all synthetic sources are encoded in the same backbone feature space.

Instead of classifying images directly from the absolute backbone coordinates $\mathbf{z}(x)$,
\method represents each image through its similarities to real anchors.
The anchors are obtained by uniformly sampling, once before the continual sequence starts, a subset of $K$ real images from the fixed real training set $\mathcal{T}^{r}$, i.e., $\{x^{r}_{k}\}_{k=1}^{K} \subset \mathcal{T}^{r}$.
Their normalized backbone embeddings are then given by
\begin{equation}
\mathbf{a}_k = \mathbf{z}(x^{r}_{k}),
\qquad k=1,\dots,K .
\end{equation}
\REV{Alternative, clustering-based anchor-selection strategies are compared in Sec. \ref{sec:ablations}.}
Because the selected anchor images come from the fixed real set $\mathcal{T}^{r}$ and the backbone $\phi$ is frozen after the initial task, their embeddings do not drift during the continual sequence.
The anchor set therefore defines a stable real-image reference frame against which all later samples are compared.

For an input image $x$, the real-anchored relative representation is defined as
\begin{equation}
\label{eq:relative_representation_transformation}
\mathbf{r}(x) =
\left[
\mathbf{z}(x)^{\top}\mathbf{a}_1,
\mathbf{z}(x)^{\top}\mathbf{a}_2,
\dots,
\mathbf{z}(x)^{\top}\mathbf{a}_K
\right]
\in \mathbb{R}^{K}.
\end{equation}
Since both $\mathbf{z}(x)$ and the anchor embeddings are $\ell_2$-normalized, each coordinate of $\mathbf{r}(x)$ is the cosine similarity between the input image and one real anchor.
Thus, the representation is defined by relations to fixed real-image references rather than by the absolute coordinates of the backbone feature space.

The anchors are selected only from $\mathcal{T}^{r}$ and never from fake samples.
This avoids tying the representation to synthetic artifacts observed at a specific incremental step.
By anchoring all samples to the same real reference set, fake domains introduced at different steps are compared within a common representation space.
This is especially useful in the rehearsal-free setting, where previous fake samples are unavailable during later updates.

\subsection{Continual Classifier Update}
\label{subsec:continual_update}

The relative representation $\mathbf{r}(x)$ is passed to a binary classifier, defined as $D_t(x)=\sigma(g_t(\mathbf{r}(x)))$, where $\sigma(\cdot)$ is the sigmoid function and $g_t$ is the linear head (see Fig.~\ref{fig:arch}).
At each incremental step $t$, the classifier is trained on the current dataset $\mathcal{T}_t$ using binary cross-entropy.
For $t>1$, training starts from the classifier parameters learned at the previous step, while both the backbone $\phi$ and the anchor embeddings $\{\mathbf{a}_k\}_{k=1}^{K}$ remain fixed.

This update rule separates what is allowed to change from what must remain fixed.
The classifier adapts to the fake generator observed at the current step, while the input representation remains anchored to the same real-image references used in all previous steps.
Consequently, \method can incorporate new fake domains without redefining the feature space on which previous decisions were learned.

Keeping the representation fixed prevents representation-level drift, but does not formally exclude forgetting in the classifier, since fake samples from previous steps are not included in the current loss. In \method, every update is performed using the same real set $\mathcal{T}^{r}$ and the same real-anchored representation. Thus, each newly observed fake source is learned against the same real distribution and within an unchanged feature space. Moreover, the classifier is initialized from the parameters learned at the previous step, rather than being reinitialized, thereby preserving continuity across incremental updates. The fixed relative representation and sequential classifier initialization therefore provide complementary mechanisms for reducing forgetting, without constituting a formal guarantee against it. \REV{In other words, representation-level forgetting, i.e., a change in how previously observed samples are encoded, is excluded by construction, since the backbone and the anchors never change, whereas classifier-level forgetting, i.e., a change of the decision function on unchanged inputs, is reduced but not eliminated.} Their individual contributions are evaluated through the classifier-reinitialization
ablation in Sec.~\ref{sec:ablations}.

\section{Experiments}
\label{sec:experiments}

We evaluate \method along two complementary axes: controlled continual adaptation to recent high-quality synthetic face generators (Sec. \ref{sec:results_hqfd}) and robustness under established heterogeneous continual fake-media protocols (Sec. \ref{sec:results_cddb}).
The first evaluation targets the deployment scenario formalized in Sec.~\ref{sec:problem_formulation}, where the real facial distribution remains fixed while new fake sources are introduced sequentially.
The second evaluation uses CDDB~\citep{li2023continual}, which complements the controlled facial setting with a broader collection of fake sources, manipulation pipelines, and sequence lengths adopted in recent continual deepfake-detection work~\citep{tassone2024continuous}.

\subsection{Compared methods}
\label{sec:compared_methods}

We compare \method with continual-learning baselines selected to reflect the main strategies explored in continual deepfake detection.
Naive fine-tuning provides the reference case in which the detector is sequentially updated without any forgetting-mitigation mechanism. We refer to it as Baseline in our experiments.
We include Knowledge Distillation (KD) and Elastic Weight Consolidation (EWC), following their use in continual fake-media adaptation pipelines~\citep{tassone2024continuous}.
We also consider Feature Distillation (FD), motivated by distillation-based continual representation learning for fake-media detection~\citep{kim2021cored}.
In addition, we evaluate iCaRL~\citep{rebuffi2017icarl}, following its use in incremental GAN-image detection~\citep{marra2019incremental}, together with UCIR~\citep{hou2019learning} and DER++~\citep{buzzega2020dark}, which represent widely used continual-learning baselines also recently considered in~\citep{fontana2025revisiting}.
We also include Joint and Cumulative training as empirical upper-bound
references. At step $t$, both use the fixed real set and all fake domains
observed so far. Joint is trained from scratch, whereas Cumulative is
initialized from the previous step. Unlike the other methods, both retain
previous fake samples.

Several of these methods were originally introduced for class-incremental or rehearsal-based learning.
To make the comparison consistent with the rehearsal-free protocol of Sec.~\ref{sec:problem_formulation}, we do not store or replay fake samples from previous domains, i.e., all distillation or regularization terms are computed only on the samples available at the current step.

\subsection{Evaluation metrics}
\label{sec:evaluation_metrics}

We use the Area Under the ROC Curve (ROC-AUC) as the main detection metric.
For each experiment, we build a performance matrix $A \in \mathbb{R}^{T \times T}$, where $A_{i,j}$ denotes the ROC-AUC or the balanced accuracy on test task $j$ after training up to task $i$.

To summarize the matrix $A$, we report Continual AUC (C-AUC), Backward Transfer AUC (BWT-AUC), and Forward Transfer AUC (FWT-AUC).
C-AUC and FWT-AUC follow the continual deepfake-detection evaluation of~\citet{fontana2025revisiting}, while BWT-AUC is obtained by applying the standard backward-transfer measure of~\citet{lopez2017gradient} to the AUC matrix.

At task $i$, C-AUC measures the average performance on the domains observed so far:
\begin{equation}
\label{eq:c_auc}
\mathrm{C\text{-}AUC}_{i}
=
\frac{1}{i}
\sum_{j=1}^{i} A_{i,j}.
\end{equation}
The final C-AUC corresponds to $\mathrm{C\text{-}AUC}_{T}$.

BWT-AUC measures the change in performance on previously observed domains after completing the full sequence:
\begin{equation}
\label{eq:bwt_auc}
\mathrm{BWT\text{-}AUC}
=
\frac{1}{T-1}
\sum_{j=1}^{T-1}
\left(A_{T,j} - A_{j,j}\right).
\end{equation}
Negative values indicate forgetting, while values closer to zero indicate better retention.

FWT-AUC measures the ability to generalize to a future domain before it is observed during training:
\begin{equation}
\label{eq:fwt_auc}
\mathrm{FWT\text{-}AUC}
=
\frac{1}{T-1}
\sum_{j=2}^{T}
\left(A_{j-1,j} - b_j\right),
\end{equation}
where $b_j$ denotes the baseline ROC-AUC on task $j$ before continual training.
Positive values indicate better transfer to unseen domains, while negative values indicate worse transfer.
To complement ROC-AUC with a threshold-dependent measure, we also report Balanced Accuracy (ACC), computed at the fixed decision threshold of $0.5$ as the average of the true-positive and true-negative rates. ACC assigns equal importance to the real and fake classes and is therefore suitable for the
potentially imbalanced CDDB protocols. Let $A_{i,j}$ denote the ACC on test task $j$ after training up to task $i$. Continual Balanced Accuracy (C-ACC), Backward Transfer Balanced Accuracy (BWT-ACC), and Forward Transfer Balanced Accuracy (FWT-ACC) are computed as in Eq.~\ref{eq:c_auc}, Eq. \ref{eq:bwt_auc}, and Eq.~\ref{eq:fwt_auc}, replacing the AUC values and baseline with their ACC counterparts.

\subsection{Implementation details}
\label{sec:implementation_details}

All experiments are implemented in PyTorch~\citep{paszke2019pytorch} and run on a single NVIDIA RTX PRO 5000 Blackwell GPU with 48GB of memory.
We use a ResNet-50~\citep{he2016deep} as frozen feature extractor throughout each continual sequence.
For \method, we sample $K$ real anchors from the real training set, compute their embeddings once, and keep them fixed for all subsequent updates.
Unless otherwise stated, we use $K=10{,}000$ anchors, a linear classifier on top of the relative representation, and train for 5 epochs per task using Adam with learning rate $10^{-3}$ and batch size 512.
Alternative choices for the number of anchors and classifier head are analyzed in Sec.~\ref{sec:ablations}. We train the model using binary cross-entropy loss and use the standard threshold of $0.5$ during inference.

The classifier is trained sequentially without reinitializing its weights between tasks.
All methods follow the same optimization protocol, except when a method requires an additional regularization coefficient.

\subsection{Results on the High-Quality Facial Deepfake Dataset (HQFD)}
\label{sec:results_hqfd}

\paragraph{Dataset setting}
We introduce the High-Quality Facial Deepfake Dataset (HQFD), a controlled benchmark designed to evaluate continual adaptation to high-quality fully synthetic facial images.
Real images are taken from FFHQ~\citep{ffhqdataset}, which contains $70,000$ high-quality $1024 \times 1024$ facial images.
Synthetic images are collected from six facial domains generated by representative high-fidelity GAN and diffusion models: StyleGAN (SG)~\citep{karras2019style}, StyleGAN2 (SG2)~\citep{karras2020analyzing}, StyleGAN3 (SG3)~\citep{karras2021alias}, StyleGAN-XL (SG-XL)~\citep{sauer2022stylegan}, Stable Diffusion v1.4 (SDv1.4), and Stable Diffusion v2.1 (SDv2.1).
The Stable Diffusion samples are taken from SFHQ~\citep{david_beniaguev_2022_SFHQ}, while the StyleGAN-family samples are generated with truncation parameter $\psi=0.5$.
Each real or synthetic domain is split into $50,000$ training images, $10,000$ validation images, and $10,000$ test images.
All fake facial images have a resolution of $1024 \times 1024$.

We evaluate four task orders on HQFD.
The \emph{chronological order} follows the approximate evolution of the considered generators: StyleGAN, StyleGAN2, SDv1.4, StyleGAN3, StyleGAN-XL, and SDv2.1.
The \emph{GAN-first} order is StyleGAN, StyleGAN2, StyleGAN3, StyleGAN-XL, SDv1.4, and SDv2.1.
The \emph{diffusion-first} order is SDv1.4, SDv2.1, StyleGAN, StyleGAN2, StyleGAN3, and StyleGAN-XL.
The \emph{random} order is StyleGAN2, SDv1.4, StyleGAN-XL, StyleGAN3, SDv2.1, and StyleGAN.
These sequences evaluate complementary aspects of continual adaptation: chronological progression, generator-family ordering, and robustness to non-structured deployment orders.

\begin{figure*}[t]
    \centering
    \begin{subfigure}[t]{\textwidth}
    \centering
    \includegraphics[width=0.9\textwidth]{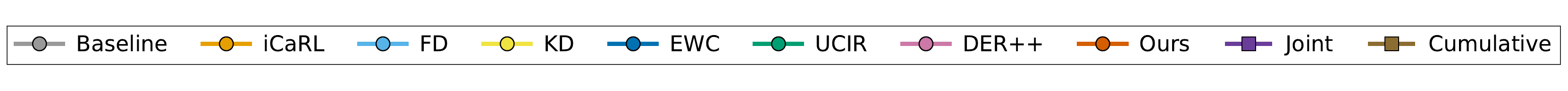}
    \end{subfigure}
    \begin{subfigure}[t]{0.24\textwidth}
        \centering
        \includegraphics[width=\linewidth]{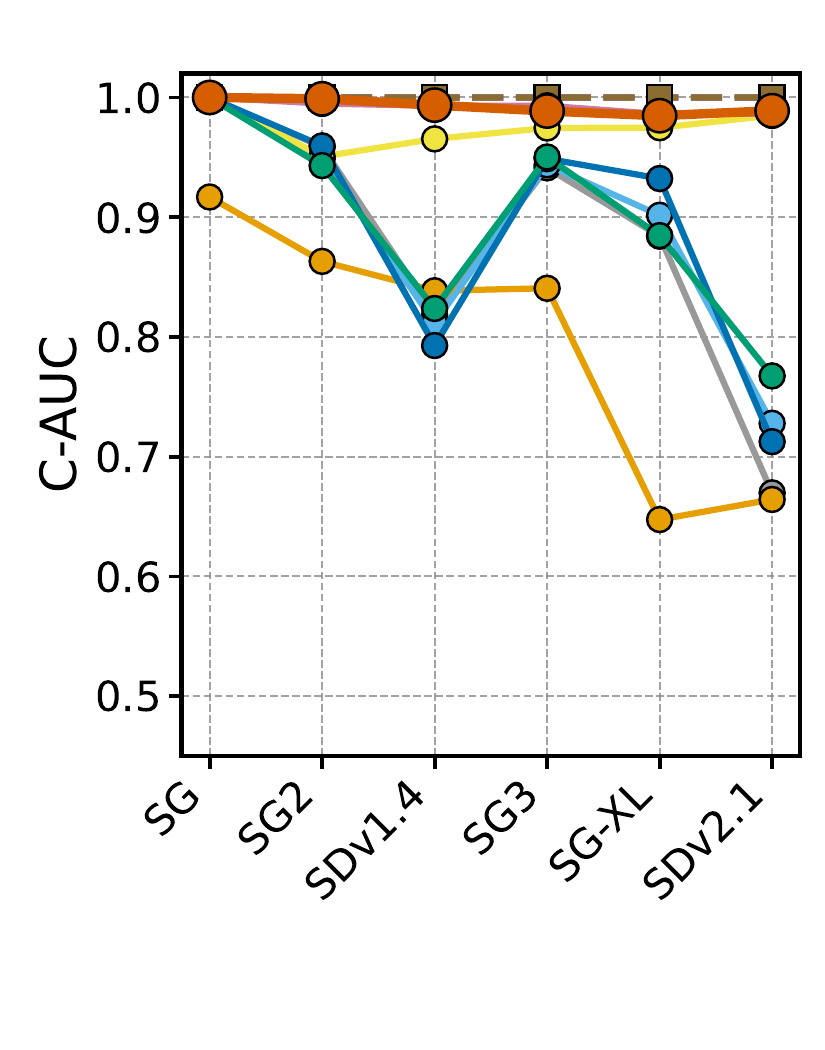}
        \vspace{-1.1cm}
        \caption{Chronological order}
        \label{fig:seq_a_auc}
    \end{subfigure}
    \hfill
    \begin{subfigure}[t]{0.24\textwidth}
        \centering
        \includegraphics[width=\linewidth]{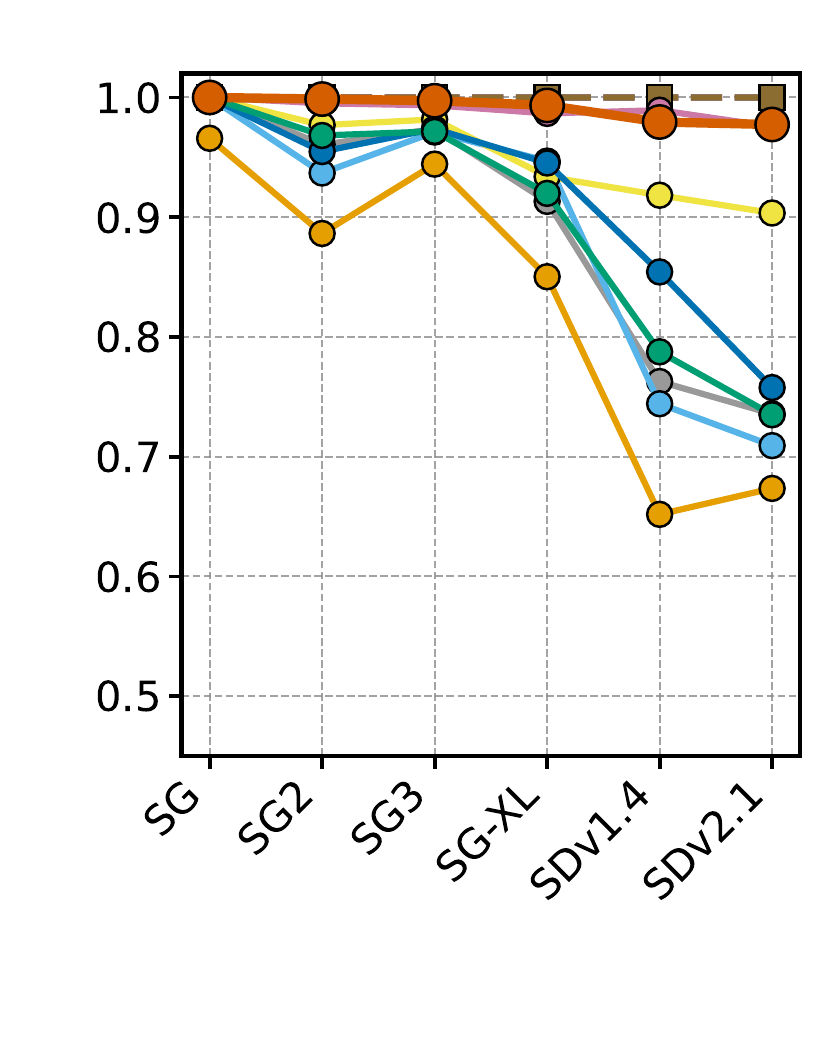}
        \vspace{-1.1cm}
        \caption{GAN first}
        \label{fig:seq_b_auc}
    \end{subfigure}
    \hfill
    \begin{subfigure}[t]{0.24\textwidth}
        \centering
        \includegraphics[width=\linewidth]{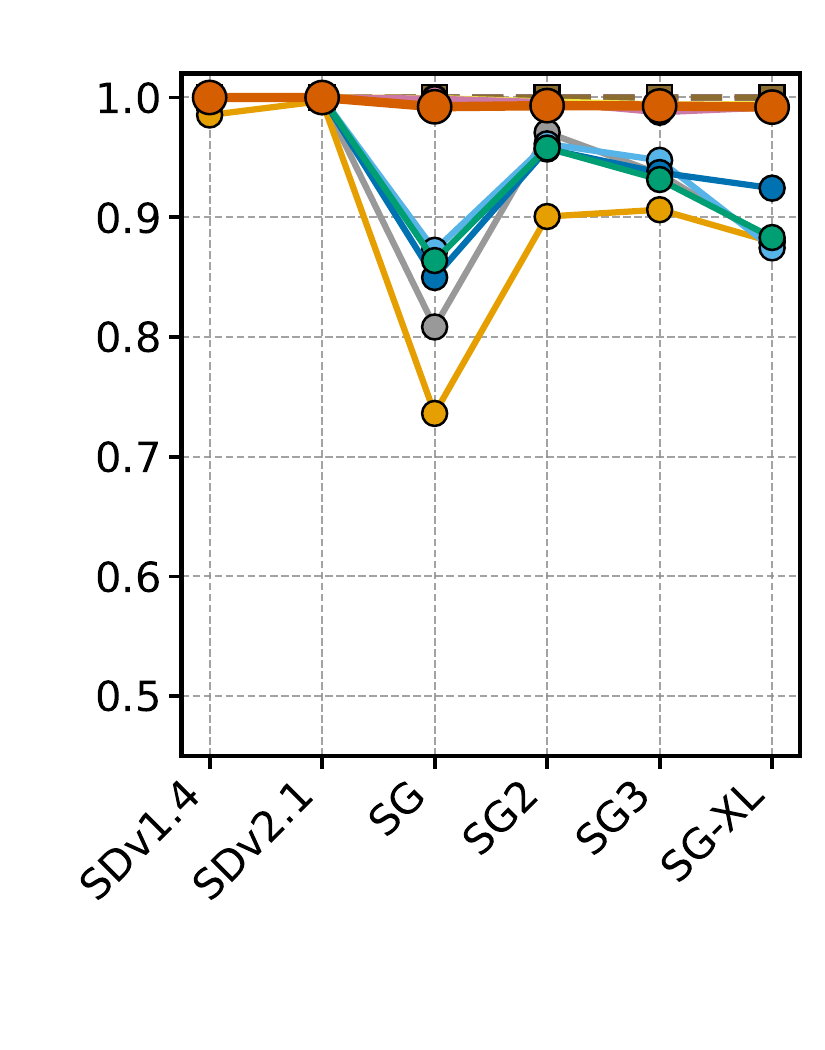}
        \vspace{-1.1cm}
        \caption{Diffusion first}
        \label{fig:seq_c_auc}
    \end{subfigure}
    \hfill
    \begin{subfigure}[t]{0.24\textwidth}
        \centering
        \includegraphics[width=\linewidth]{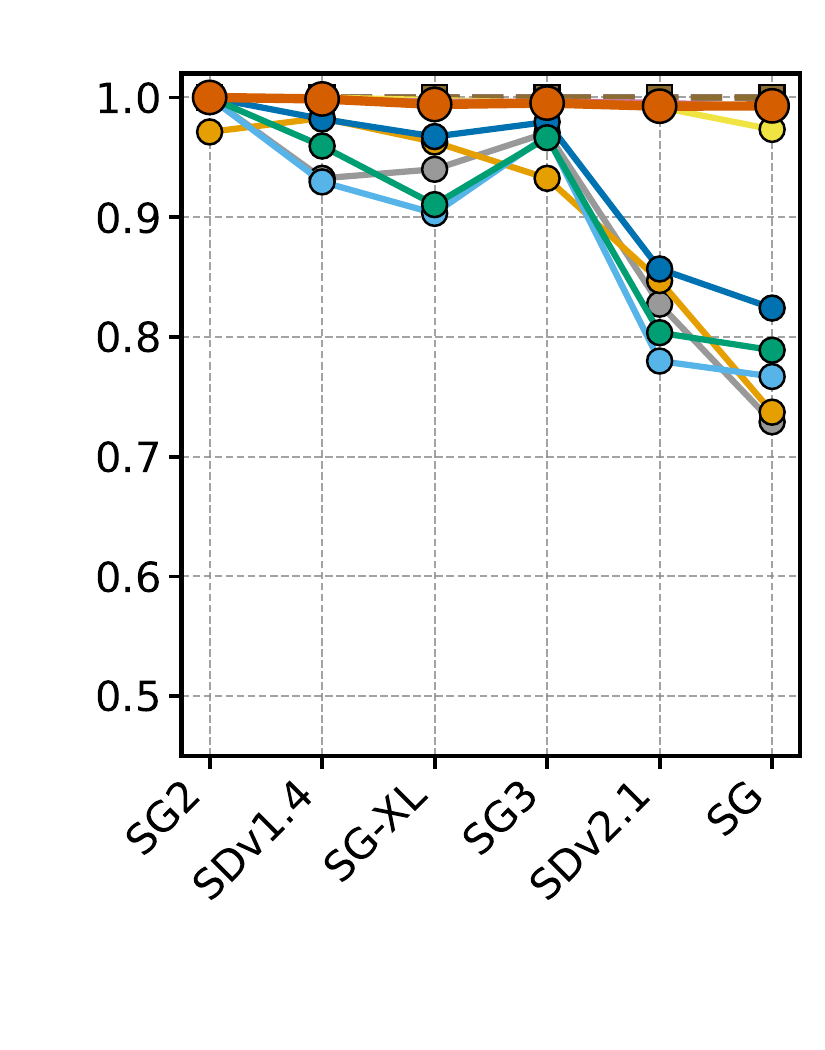}
        \vspace{-1cm}
        \caption{Random order}
        \label{fig:seq_d_auc}
    \end{subfigure}

    \caption{
    Continual AUC for each HQFD protocol. Each plot reports $\mathrm{C\text{-}AUC}_{i}$ on the current and past fake domains as training progresses through a different generator order. Higher values indicate better real-vs-fake discrimination while preserving performance on past generators.}
    \label{fig:ffhq_forgetting_curve}
\end{figure*}

\begin{table*}[t]
\centering
\caption{
AUC-based continual-learning results on HQFD.
We report final Continual AUC (C-AUC), Backward Transfer AUC (BWT-AUC), and Forward Transfer AUC (FWT-AUC).
Higher C-AUC and FWT-AUC are better.
For BWT-AUC, larger values indicate less forgetting, while negative values indicate degradation on old domains.
Best per column is highlighted in bold, second-best is underlined.}
\label{tab:ffhq}
\small
\setlength{\tabcolsep}{4pt}
\renewcommand{\arraystretch}{1.05}
\resizebox{\textwidth}{!}{%
\begin{tabular}{lcccccccccccc}
\toprule
 & \multicolumn{3}{c}{Chronological order} & \multicolumn{3}{c}{GAN first} & \multicolumn{3}{c}{Diffusion first} & \multicolumn{3}{c}{Random order} \\
\cmidrule(lr){2-4} \cmidrule(lr){5-7} \cmidrule(lr){8-10} \cmidrule(lr){11-13}
Method & C-AUC & BWT-AUC & FWT-AUC & C-AUC & BWT-AUC & FWT-AUC & C-AUC & BWT-AUC & FWT-AUC & C-AUC & BWT-AUC & FWT-AUC \\
\midrule
Joint    & 1.000 & -0.000 & -0.014 & 1.000 & -0.000 & -0.008 & 1.000 & -0.000 & -0.117 & 1.000 & -0.000 & -0.041 \\
Cumulative & 1.000 & -0.000 & -0.074 & 1.000 & -0.000 & -0.034 & 1.000 & -0.000 & -0.181 & 1.000 & 0.000 & -0.046 \\
\midrule
Baseline & 0.670 & -0.396 & -0.151 & 0.736 & -0.317 & -0.054 & 0.880 & -0.144 & -0.149 & 0.729 & -0.325 & -0.204 \\
iCaRL    & 0.664 & -0.382 & -0.316 & 0.673 & -0.376 & -0.185 & 0.879 & -0.126 & -0.187 & 0.737 & -0.290 & -0.292 \\
FD       & 0.728 & -0.327 & -0.146 & 0.709 & -0.349 & -0.047 & 0.874 & -0.151 & -0.115 & 0.767 & -0.280 & -0.232 \\
KD       & 0.985 & -0.018 & -0.062 & 0.903 & -0.116 & -0.142 & \textbf{0.994} & \underline{-0.007} & -0.162 & 0.973 & -0.032 & -0.039 \\
EWC      & 0.713 & -0.345 & -0.152 & 0.758 & -0.291 & -0.033 & 0.924 & -0.091 & -0.134 & 0.824 & -0.211 & -0.166 \\
UCIR     & 0.767 & -0.279 & \underline{0.246} & 0.735 & -0.318 & \underline{0.385} & 0.883 & -0.140 & \underline{0.225} & 0.789 & -0.253 & \textbf{0.501} \\
DER++    & \underline{0.986} & \underline{-0.016} & -0.044 & \underline{0.976} & \underline{-0.029} & -0.099 & 0.992 & -0.010 & -0.124 & \underline{0.992} & \underline{-0.010} & -0.108 \\
\textbf{\method}  & \textbf{0.989} & \textbf{-0.009} & \textbf{0.433} & \textbf{0.977} & \textbf{-0.023} & \textbf{0.447} & \underline{0.992} & \textbf{-0.005} & \textbf{0.463} & \textbf{0.993} & \textbf{-0.006} & \underline{0.465} \\
\bottomrule
\end{tabular}}
\end{table*}
\begin{table*}[t]
\centering
\caption{
Balanced Accuracy-based (ACC) continual-learning results on HQFD.
We report the final Continual Accuracy (C-ACC), Backward Transfer (BWT-ACC), and Forward Transfer (FWT-ACC).
Higher C-ACC and FWT-ACC are better.
For BWT-ACC, values closer to zero indicate less forgetting, while negative values indicate degradation on old domains.
Best per column is highlighted in bold, second-best is underlined.
}
\label{tab:ffhq_acc}
\small
\setlength{\tabcolsep}{4pt}
\renewcommand{\arraystretch}{1.05}
\resizebox{\textwidth}{!}{%
\begin{tabular}{lcccccccccccc}
\toprule
 & \multicolumn{3}{c}{Chronological order} & \multicolumn{3}{c}{GAN first} & \multicolumn{3}{c}{Diffusion first} & \multicolumn{3}{c}{Random order} \\
\cmidrule(lr){2-4} \cmidrule(lr){5-7} \cmidrule(lr){8-10} \cmidrule(lr){11-13}
Method & C-ACC & BWT-ACC & FWT-ACC & C-ACC & BWT-ACC & FWT-ACC & C-ACC & BWT-ACC & FWT-ACC & C-ACC & BWT-ACC & FWT-ACC \\
\midrule
Joint    & 0.996 & -0.001 & 0.180 & 0.997 & -0.001 & 0.212 & 0.997 & -0.001 & -0.055 & 0.997 & 0.000 & 0.018 \\
Cumulative & 0.998 & -0.000 & 0.139 & 0.997 & -0.001 & 0.150 & 0.997 & -0.001 & -0.066 & 0.997 & -0.001 & -0.007 \\
\midrule
Baseline & 0.666 & -0.400 & 0.004 & 0.667 & -0.399 & 0.120 & 0.606 & -0.472 & -0.070 & 0.588 & -0.493 & -0.191 \\
iCaRL    & 0.664 & -0.382 & 0.027 & 0.673 & -0.376 & \underline{0.178} & 0.879 & -0.126 & 0.023 & 0.737 & -0.290 & -0.056 \\
FD       & 0.667 & -0.398 & 0.008 & 0.667 & -0.399 & 0.088 & 0.592 & -0.488 & -0.045 & 0.603 & -0.475 & -0.178 \\
KD       & 0.541 & -0.125 & -0.034 & 0.666 & \underline{-0.021} & -0.029 & 0.615 & -0.116 & -0.119 & 0.503 & -0.205 & -0.180 \\
EWC      & 0.666 & -0.399 & 0.003 & 0.669 & -0.395 & 0.139 & 0.677 & -0.387 & -0.046 & 0.601 & -0.477 & -0.165 \\
UCIR     & 0.666 & -0.399 & 0.041 & 0.667 & -0.399 & 0.146 & 0.672 & -0.392 & \textbf{0.153} & 0.588 & -0.493 & \textbf{0.220} \\
DER++    & \underline{0.959} & \underline{-0.043} & \underline{0.148} & \underline{0.950} & -0.056 & 0.120 & \textbf{0.955} & \underline{-0.052} & -0.069 & \textbf{0.971} & \underline{-0.033} & -0.089 \\
\method & \textbf{0.959} & \textbf{-0.013} & \textbf{0.274} & \textbf{0.955} & \textbf{-0.012} & \textbf{0.280} & \underline{0.951} & \textbf{-0.010} & \underline{0.104} & \underline{0.960} & \textbf{-0.015} & \underline{0.093} \\
\bottomrule
\end{tabular}}
\end{table*}

\begin{figure*}[t]
    \begin{subfigure}[t]{0.32\textwidth}
        \centering
        \includegraphics[width=\linewidth]{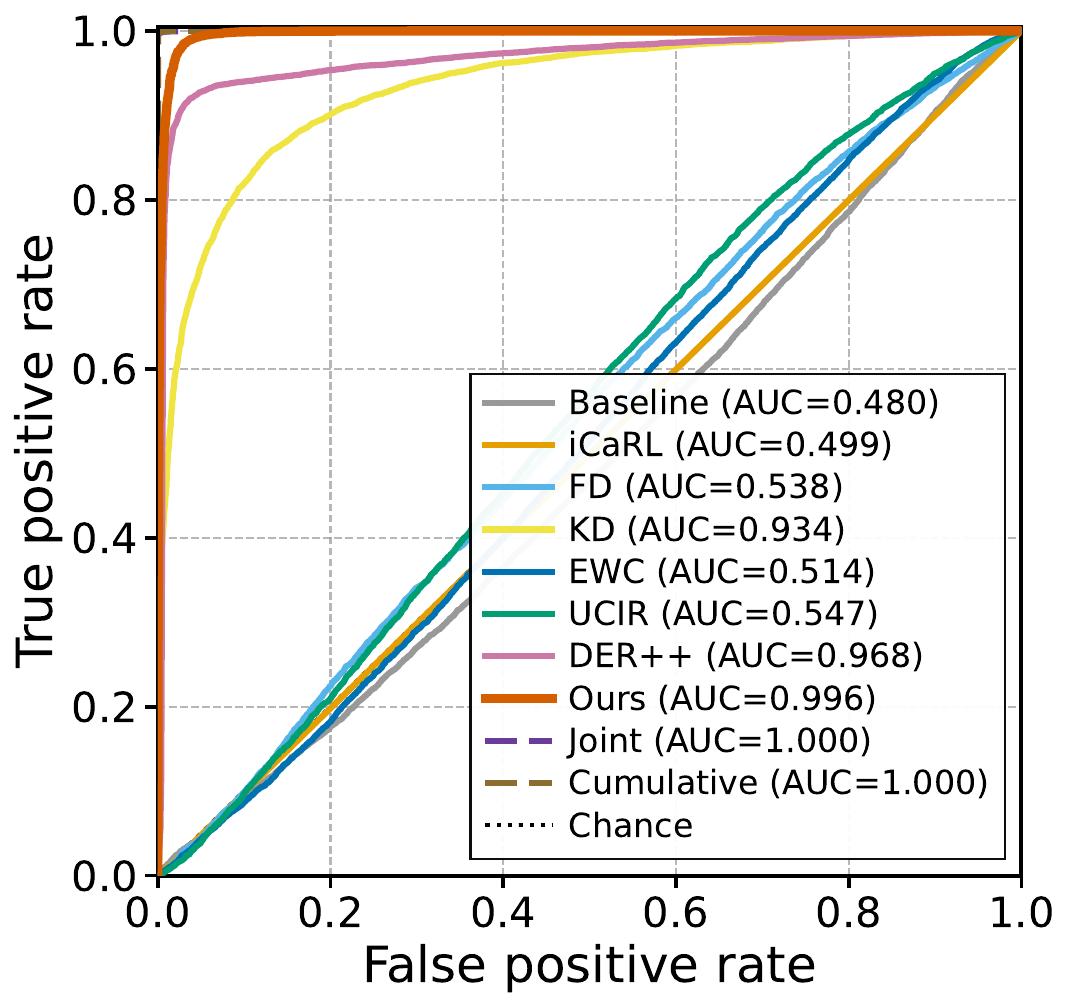}
        \caption{StyleGAN}
    \end{subfigure}
    \hfill
    \begin{subfigure}[t]{0.32\textwidth}
        \centering
        \includegraphics[width=\linewidth]{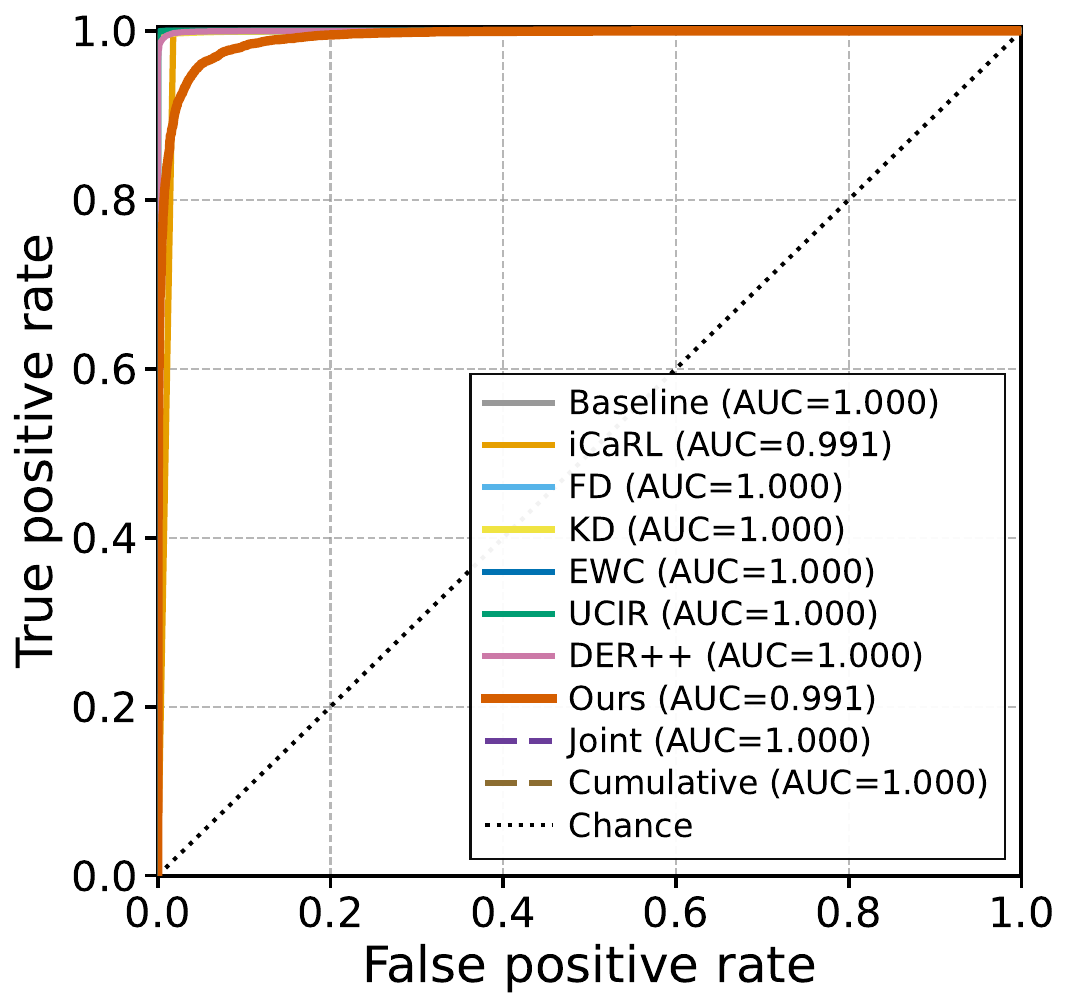}
        \caption{Stable Diffusion v1.4}
    \end{subfigure}
    \hfill
    \begin{subfigure}[t]{0.32\textwidth}
        \centering
        \includegraphics[width=\linewidth]{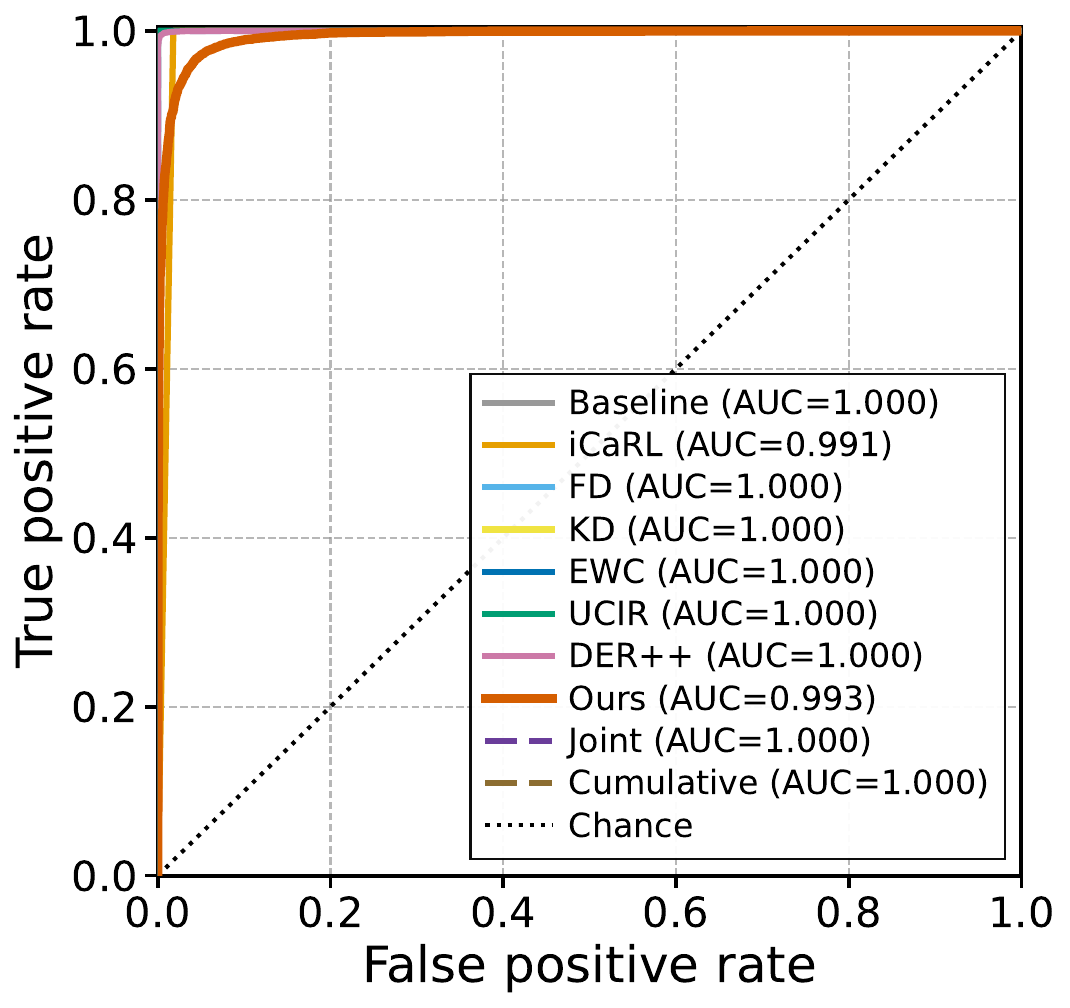}
        \caption{Stable Diffusion v2.1}
    \end{subfigure}
    \caption{
    ROC curves on the chronological order of HQFD.
    All methods are evaluated after the final update on $\mathcal{T}_T$ (Stable Diffusion v2.1).
    Each plot reports real-vs-fake discrimination on one test domain, including a subset of past generators (StyleGAN and SDv1.4) and the final generator (SDv2.1).
    }
    \label{fig:ffhq_seqa_roc_curve}
\end{figure*}

\paragraph{Results}
Fig.~\ref{fig:ffhq_forgetting_curve} reports $\mathrm{C\text{-}AUC}_{i}$ along the continual sequence, Tab.~\ref{tab:ffhq} summarizes the final $\mathrm{C\text{-}AUC}$, $\mathrm{BWT\text{-}AUC}$, and $\mathrm{FWT\text{-}AUC}$ and Tab. \ref{tab:ffhq_acc} the final $\mathrm{C\text{-}ACC}$, $\mathrm{BWT\text{-}ACC}$, and $\mathrm{FWT\text{-}ACC}$ on HQFD.
Detailed matrices of the performance obtained across all the steps are provided in~\ref{app:ffhq_matrices}.

\method is the most consistent method across the evaluated protocols.
It achieves the best final $\mathrm{C\text{-}AUC}$ in three out of four sequences and remains second-best in the diffusion-first order (0.992 vs 0.994).
More importantly, it obtains the best $\mathrm{BWT\text{-}AUC}$ in every configuration, with values close to zero, showing that the detector preserves performance on previously observed generators.
This suggests reduced forgetting during model updates and demonstrates stable performance across different generator families, including GANs and Stable Diffusion models. Such a property is particularly valuable as new generators continue to emerge over time.
This behavior is also visible in Fig.~\ref{fig:ffhq_forgetting_curve}: \method remains stable as new GAN and diffusion domains are introduced, whereas most competing methods exhibit stronger degradation.
Among the baselines, KD and DER++ are the closest competitors in terms of final performance, but they are generally less consistent across orders, especially in backward and forward transfer.

\method also achieves best or second-best $\mathrm{FWT\text{-}AUC}$ across the evaluated orders, suggesting that real-anchored relative representations provide useful discrimination on generators before they are explicitly observed.
Overall, the results indicate a favorable stability--plasticity trade-off: the fixed real-anchored representation limits representation drift during sequential updates while preserving strong final detection performance. The balanced-accuracy results confirm the trend observed with AUC. \method achieves the best BWT-ACC in all four learning orders and the best or second-best final C-ACC, while maintaining strong forward transfer.

\REV{\paragraph{Analysis of forward transfer}
Since FWT-AUC (Eq.~\ref{eq:fwt_auc}) is computed with respect to the AUC $b_j$ of each method before continual training, it also depends on the initial classifier, which for \method is newly initialized ($b_j$ at chance level). We therefore also consider the AUC on the next domain before training on it, $A_{j-1,j}$, which does not depend on $b_j$. Averaged over $j$, \method obtains 0.933, 0.947, 0.962, and 0.965 on the chronological, GAN-first, diffusion-first, and random orders, respectively, whereas the best competing continual-learning method reaches 0.830, 0.874, 0.815, and 0.932 (\ref{app:ffhq_matrices}). We attribute this advantage to the real-anchored representation: since every coordinate of $\mathbf{r}(x)$ measures the similarity to a real face, the classifier learns how far an image lies from the real reference set, a direction that is largely shared across generators. The fluctuations of forward transfer follow the generator families: the average AUC of \method on the next domain is 0.969 when it belongs to the same family (StyleGAN-based or diffusion-based) as the previous one, and 0.931 otherwise.}

Joint and Cumulative training achieve near-saturated performance across all orders, showing that the HQFD domains can be effectively separated when previous fake samples remain available. The gap with these upper-bound references therefore quantifies the difficulty introduced by rehearsal-free sequential adaptation, which \method largely reduces.

Fig.~\ref{fig:ffhq_seqa_roc_curve} further illustrates this behavior in the chronological order.
After the final update, \method preserves high ROC performance on past generators while remaining competitive on the current SDv2.1 domain, confirming that the method does not simply overfit the last task.

\subsection{Results on Continual Deepfake Detection Benchmark (CDDB)}
\label{sec:results_cddb}

\paragraph{Dataset setting}
We further evaluate on CDDB~\citep{li2023continual}, an established continual deepfake-detection benchmark containing heterogeneous fake sources, including GAN-based generators, non-GAN synthesis pipelines, manipulated videos, and datasets with unknown or mixed origins.
Following prior continual deepfake-detection protocols~\citep{tassone2024continuous}, we consider four settings: Easy, Hard, Long, and Grouped Long.

The \textit{CDDB-Easy} protocol contains seven fake domains: GauGAN, BigGAN, CycleGAN, IMLE, FaceForensics++, CRN, and WildDeepfake.
The \textit{CDDB-Hard} protocol contains five more heterogeneous domains: GauGAN, BigGAN, WildDeepfake, WhichFaceReal (WFIR), and SAN.
The \textit{CDDB-Long} protocol contains twelve domains: GauGAN, BigGAN, CycleGAN, IMLE, FaceForensics++, CRN, WildDeepfake, Glow, StarGAN, StyleGAN, WFIR, and SAN.
Finally, \textit{CDDB-GroupedLong} groups the Long sequence into four macro-tasks:
T1: \{\text{GauGAN}, \text{BigGAN}, \text{CycleGAN}\},
T2: \{\text{IMLE}, \text{FaceForensics++}, \text{CRN}\},
T3: \{\text{WildDeepfake}, \text{Glow}, \text{StarGAN}\}, and
T4: \{\text{StyleGAN}, \text{WFIR}, \text{SAN}\}.

Since CDDB is not natively organized around a single fixed real set, we instantiate the setting of Eq.~\eqref{eq:continual_training_set} by constructing, for each protocol, a fixed real training set from the real images associated with all its domains.
This real set is available from the beginning of the sequence for all methods.
Fake samples remain incremental, while validation and test images are never used for training or anchor selection.
For Grouped Long, each macro-task is treated as one continual task, and its ROC-AUC is computed on the union of the corresponding fake test samples paired with the associated real test data.

\begin{table*}[t]
\centering
\caption{
AUC-based continual-learning results on the CDDB benchmark.
We report final Continual AUC (C-AUC), Backward Transfer AUC (BWT-AUC), and Forward Transfer AUC (FWT-AUC).
Higher C-AUC and FWT-AUC are better.
For BWT-AUC, values closer to zero indicate less forgetting, while negative values indicate degradation on old domains.
Best per column is highlighted in bold, second-best is underlined.}
\label{tab:cddb}
\small
\setlength{\tabcolsep}{4pt}
\renewcommand{\arraystretch}{1.05}
\resizebox{\textwidth}{!}{%
\begin{tabular}{lcccccccccccc}
\toprule
 & \multicolumn{3}{c}{CDDB-Easy (7 generators)} & \multicolumn{3}{c}{CDDB-Hard (5 generators)} & \multicolumn{3}{c}{CDDB-Long (12 generators)} & \multicolumn{3}{c}{CDDB-GroupedLong (4 tasks)} \\
\cmidrule(lr){2-4} \cmidrule(lr){5-7} \cmidrule(lr){8-10} \cmidrule(lr){11-13}
Method & C-AUC & BWT-AUC & FWT-AUC & C-AUC & BWT-AUC & FWT-AUC & C-AUC & BWT-AUC & FWT-AUC & C-AUC & BWT-AUC & FWT-AUC \\
\midrule
Joint    & 0.983 & -0.008 & -0.134 & 0.957 & 0.005 & -0.221 & 0.926 & -0.052 & -0.160 & 0.949 & -0.042 & -0.224 \\
Cumulative & 0.954 & -0.045 & -0.106 & 0.942 & -0.019 & -0.318 & 0.967 & -0.009 & -0.175 & 0.970 & -0.023 & -0.306 \\
\midrule
Baseline & 0.653 & -0.396 & -0.218 & 0.595 & -0.467 & -0.312 & 0.534 & -0.496 & -0.210 & 0.704 & -0.388 & -0.199 \\
iCaRL    & 0.613 & -0.383 & -0.257 & 0.641 & \underline{-0.226} & -0.316 & 0.548 & -0.425 & -0.242 & 0.766 & \underline{-0.141} & -0.258 \\
FD       & 0.624 & -0.429 & -0.220 & 0.598 & -0.466 & -0.233 & 0.496 & -0.537 & -0.250 & 0.755 & -0.322 & -0.206 \\
KD       & 0.692 & -0.345 & -0.316 & \underline{0.776} & \textbf{-0.187} & -0.281 & 0.526 & -0.425 & -0.410 & \underline{0.869} & -0.161 & -0.311 \\
EWC      & 0.683 & -0.359 & -0.250 & 0.627 & -0.436 & -0.219 & 0.388 & -0.650 & -0.232 & 0.769 & -0.303 & -0.264 \\
UCIR     & 0.598 & -0.458 & \textbf{0.308} & 0.562 & -0.513 & \underline{-0.132} & 0.549 & -0.470 & \underline{0.074} & 0.848 & -0.194 & \underline{-0.057} \\
DER++    & \underline{0.852} & \underline{-0.165} & -0.231 & 0.699 & -0.276 & -0.238 & \underline{0.662} & \underline{-0.308} & -0.252 & 0.804 & -0.240 & -0.429 \\
\textbf{\method}  & \textbf{0.854} & \textbf{-0.148} & \underline{0.143} & \textbf{0.782} & -0.232 & \textbf{0.286} & \textbf{0.719} & \textbf{-0.281} & \textbf{0.193} & \textbf{0.907} & \textbf{-0.101} & \textbf{0.292} \\
\bottomrule
\end{tabular}}
\end{table*}
\begin{table*}[t]
\centering
\caption{
Balanced Accuracy-based (ACC) continual-learning results on the CDDB benchmark.
We report the final Continual Accuracy (C-ACC), Backward Transfer (BWT-ACC), and Forward Transfer (FWT-ACC).
Higher C-ACC and FWT-ACC are better.
For BWT-ACC, values closer to zero indicate less forgetting, while negative values indicate degradation on old domains.
Best per column is highlighted in bold, second-best is underlined.
}
\label{tab:cddb_acc}
\small
\setlength{\tabcolsep}{4pt}
\renewcommand{\arraystretch}{1.05}
\resizebox{\textwidth}{!}{%
\begin{tabular}{lcccccccccccc}
\toprule
 & \multicolumn{3}{c}{CDDB-Easy (7 generators)} & \multicolumn{3}{c}{CDDB-Hard (5 generators)} & \multicolumn{3}{c}{CDDB-Long (12 generators)} & \multicolumn{3}{c}{CDDB-GroupedLong (4 grouped tasks)} \\
\cmidrule(lr){2-4} \cmidrule(lr){5-7} \cmidrule(lr){8-10} \cmidrule(lr){11-13}
Method & C-ACC & BWT-ACC & FWT-ACC & C-ACC & BWT-ACC & FWT-ACC & C-ACC & BWT-ACC & FWT-ACC & C-ACC & BWT-ACC & FWT-ACC \\
\midrule
Joint    & 0.927 & 0.009 & 0.072 & 0.868 & 0.015 & -0.025 & 0.812 & -0.126 & 0.045 & 0.852 & -0.065 & -0.112 \\
Cumulative & 0.840 & -0.116 & 0.021 & 0.819 & -0.011 & -0.025 & 0.893 & -0.024 & 0.006 & 0.907 & -0.032 & -0.102 \\
\midrule
Baseline & 0.549 & -0.449 & -0.082 & 0.518 & -0.390 & -0.007 & 0.501 & -0.437 & -0.044 & 0.604 & -0.464 & -0.116 \\
iCaRL    & 0.613 & -0.383 & 0.023 & \underline{0.641} & -0.226 & -0.071 & \underline{0.548} & -0.425 & \underline{-0.000} & \underline{0.766} & \underline{-0.141} & \underline{-0.046} \\
FD       & 0.526 & -0.490 & -0.079 & 0.523 & -0.370 & -0.030 & 0.503 & -0.442 & -0.049 & 0.623 & -0.456 & -0.108 \\
KD       & 0.532 & \underline{-0.089} & -0.087 & 0.517 & \underline{-0.174} & \underline{0.006} & 0.510 & \underline{-0.102} & -0.046 & 0.500 & -0.248 & -0.062 \\
EWC      & 0.557 & -0.433 & -0.074 & 0.521 & -0.396 & -0.012 & 0.543 & -0.432 & -0.047 & 0.608 & -0.457 & -0.049 \\
UCIR     & 0.545 & -0.425 & \textbf{0.129} & 0.527 & -0.326 & -0.135 & 0.510 & -0.408 & -0.030 & 0.674 & -0.371 & \textbf{-0.015} \\
DER++    & \underline{0.679} & -0.275 & -0.088 & 0.521 & -0.248 & -0.003 & 0.509 & -0.374 & -0.036 & 0.698 & -0.300 & -0.118 \\
\method & \textbf{0.761} & \textbf{-0.041} & \underline{0.062} & \textbf{0.660} & \textbf{-0.022} & \textbf{0.010} & \textbf{0.646} & \textbf{-0.035} & \textbf{0.034} & \textbf{0.776} & \textbf{-0.023} & -0.061 \\
\bottomrule
\end{tabular}}
\end{table*}

\begin{figure*}[t]
    \centering
    \includegraphics[width=0.9\textwidth]{imgs/forgetting/cauc_legend.pdf}

    \begin{subfigure}[t]{0.24\textwidth}
        \centering
        \includegraphics[width=\linewidth]{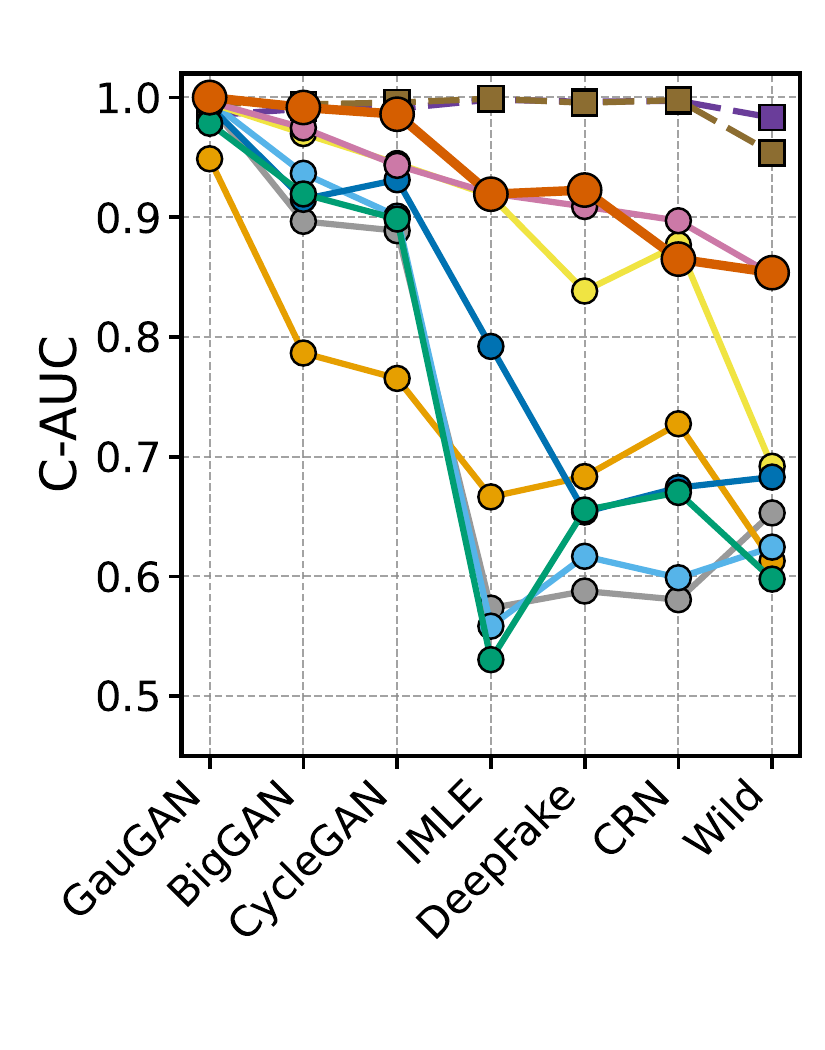}
        \vspace{-0.7cm}
        \caption{CDDB-Easy}
        \label{fig:easy_auc}
    \end{subfigure}
    \begin{subfigure}[t]{0.24\textwidth}
        \centering
        \includegraphics[width=\linewidth]{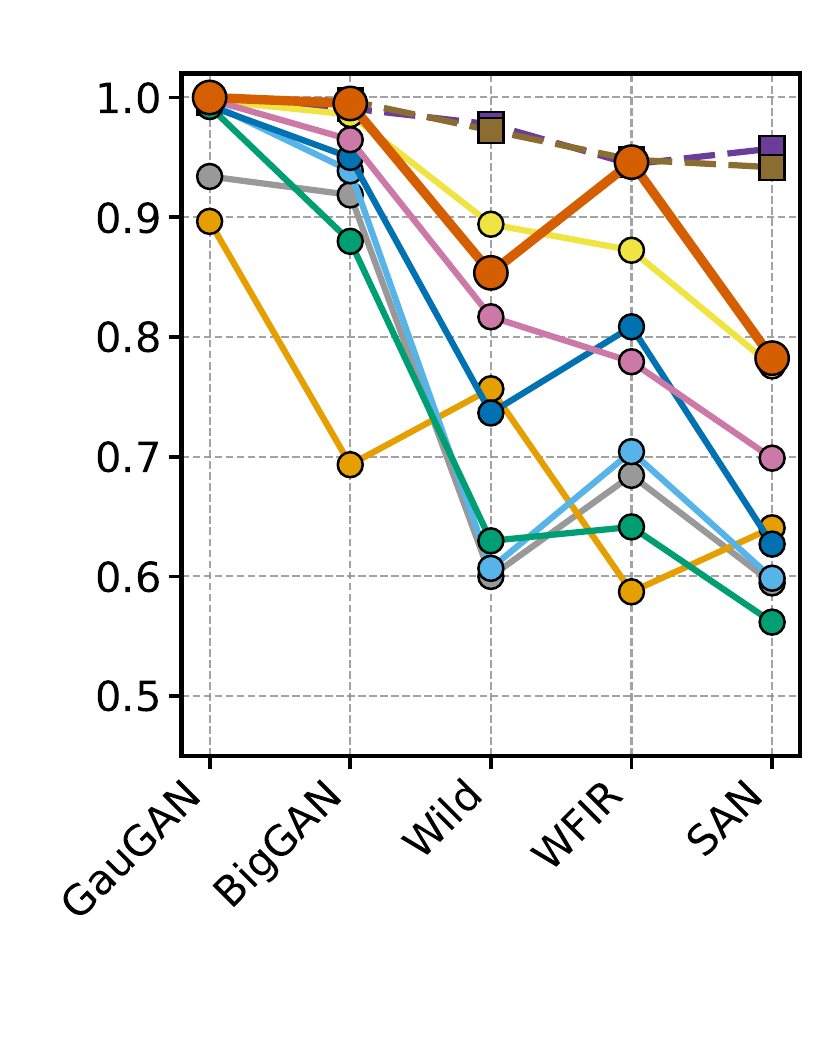}
        \vspace{-0.8cm}
        \caption{CDDB-Hard}
        \label{fig:hard_auc}
    \end{subfigure}
    \begin{subfigure}[t]{0.24\textwidth}
        \centering
        \includegraphics[width=\linewidth]{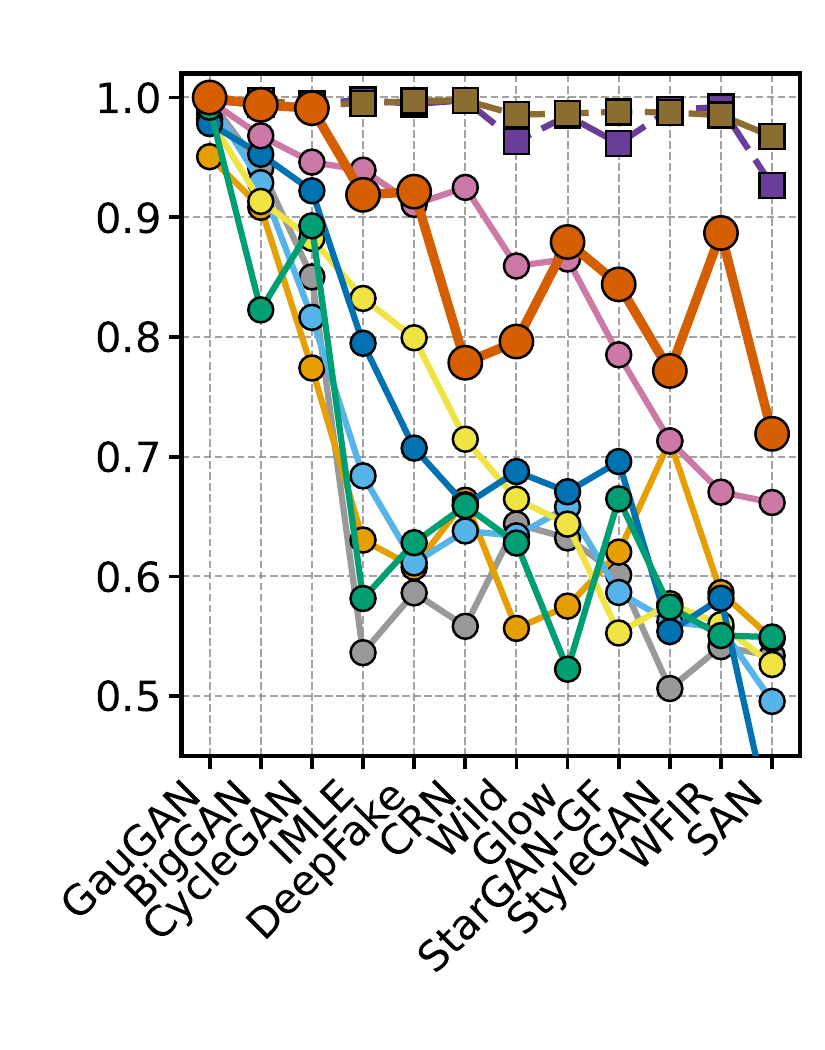}
        \vspace{-0.8cm}
        \caption{CDDB-Long}
        \label{fig:long_auc}
    \end{subfigure}
    \begin{subfigure}[t]{0.24\textwidth}
        \centering
        \includegraphics[width=\linewidth]{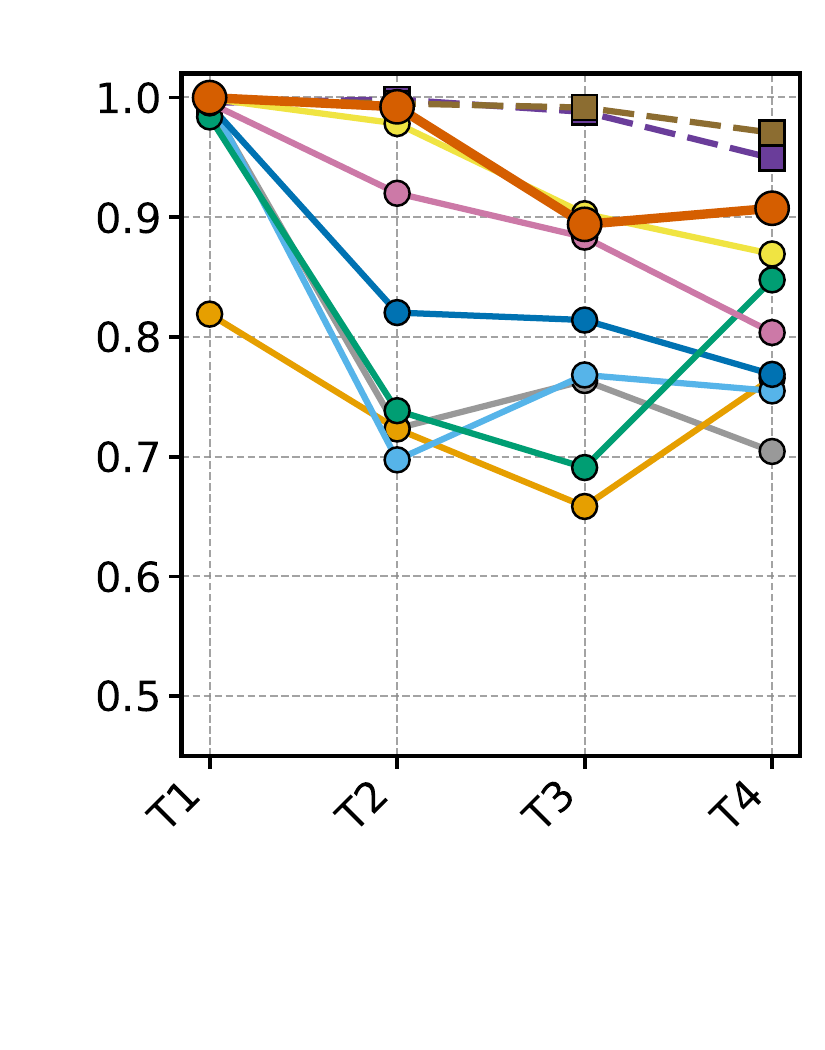}
        \vspace{-0.8cm}
        \caption{CDDB-GroupedLong}
        \label{fig:groupedlong_auc}
    \end{subfigure}

    \caption{
    Continual AUC on each CDDB protocol.
    Each panel reports $\mathrm{C\text{-}AUC}_{i}$ over the past and current fake domains as training progresses through a different generator order.
    Higher values indicate better real-vs-fake discrimination while retaining performance on previously observed generators.
    }
    \label{fig:cddb_forgetting_curve}
\end{figure*}

\begin{figure*}[t]
    \begin{subfigure}[t]{0.32\textwidth}
        \centering
        \includegraphics[width=\linewidth]{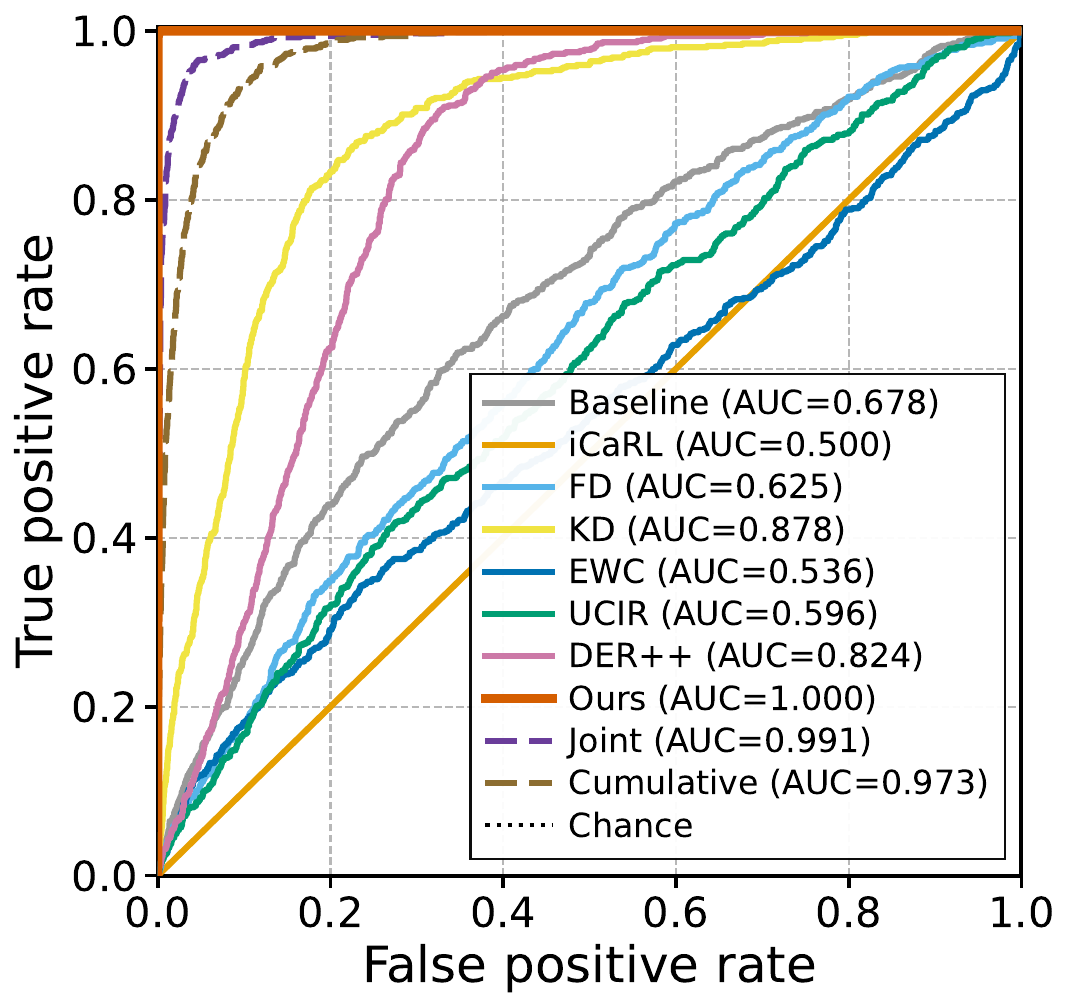}
        \caption{GauGAN}
    \end{subfigure}
    \hfill
    \begin{subfigure}[t]{0.32\textwidth}
        \centering
        \includegraphics[width=\linewidth]{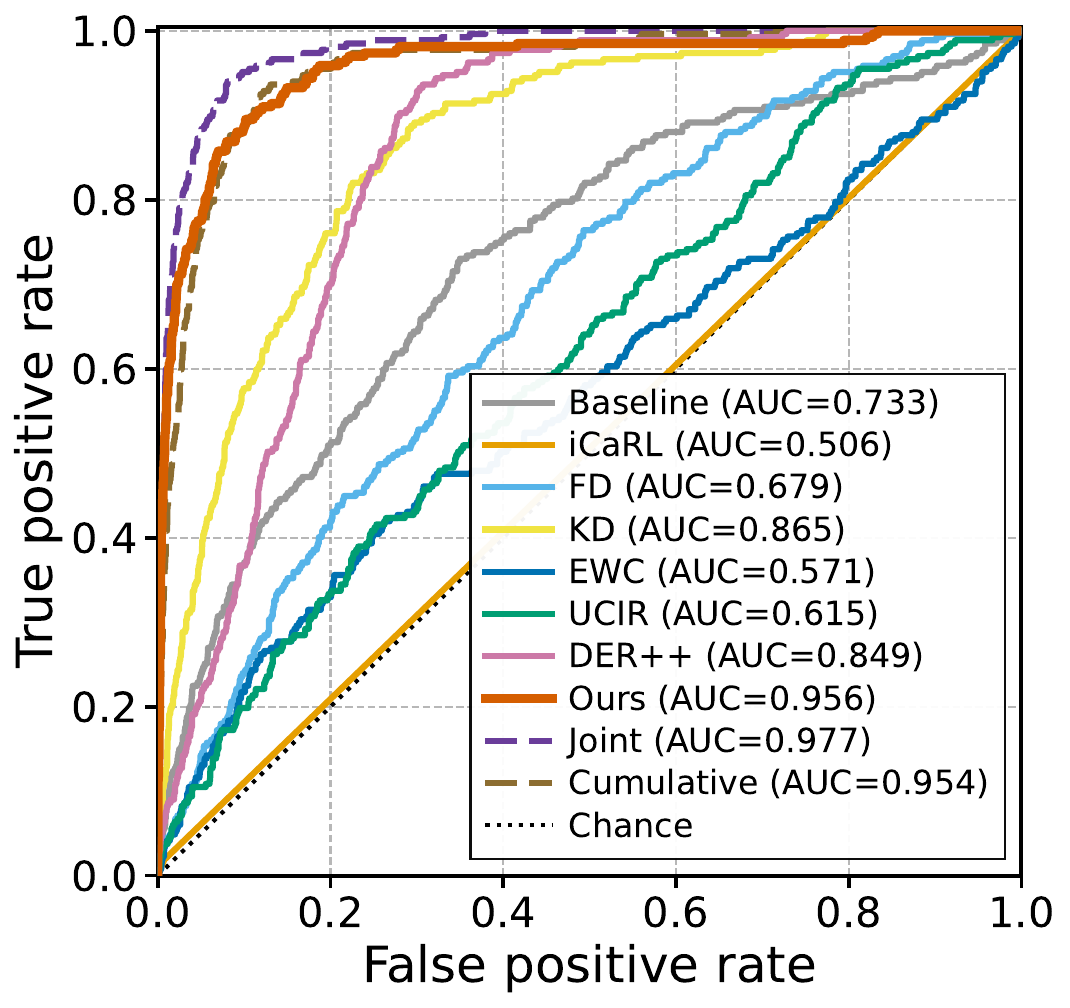}
        \caption{BigGAN}
    \end{subfigure}
    \hfill
    \begin{subfigure}[t]{0.32\textwidth}
        \centering
        \includegraphics[width=\linewidth]{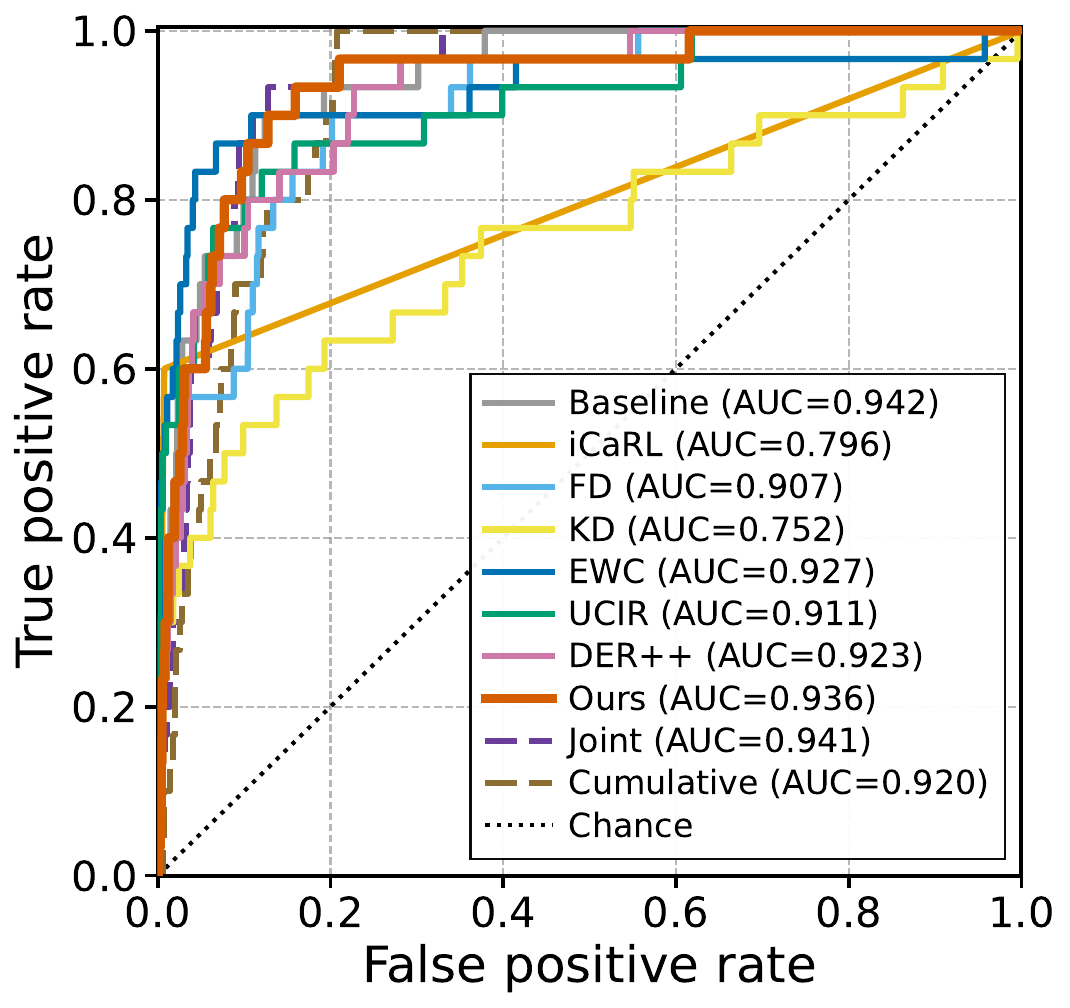}
        \caption{SAN}
    \end{subfigure}
    \caption{
    ROC curves on the CDDB-Hard protocol.
    All methods are evaluated after the final update on $\mathcal{T}_T$ (SAN).
    Each plot reports real-vs-fake discrimination on one test domain, including a subset of past generators (GauGAN and BigGAN) and the final generator (SAN).
    }
    \label{fig:cddb_hard_roc_curve}
\end{figure*}

\paragraph{Results}
Tab.~\ref{tab:cddb} reports $\mathrm{C\text{-}AUC}$, $\mathrm{BWT\text{-}AUC}$, and $\mathrm{FWT\text{-}AUC}$ and Tab. \ref{tab:cddb_acc} the final $\mathrm{C\text{-}ACC}$, $\mathrm{BWT\text{-}ACC}$, and $\mathrm{FWT\text{-}ACC}$ on the CDDB Easy, Hard, Long, and Grouped Long protocols, while Fig.~\ref{fig:cddb_forgetting_curve} shows the evolution of $\mathrm{C\text{-}AUC}_{i}$ along each sequence.
Detailed continual evaluation matrices are provided in~\ref{app:cddb_matrices}.

CDDB is substantially more heterogeneous than the high-quality facial benchmark, since it includes diverse fake-media sources rather than a controlled set of fully synthetic face generators.
Moreover, CDDB incorporates manipulated fake images from datasets such as FaceForensics++ and WildDeepfake, as well as images generated by older GAN-based models, including GauGAN, CycleGAN, and BigGAN.
Despite this harder setting, \method achieves the best final $\mathrm{C\text{-}AUC}$ in all four protocols.
The advantage is particularly clear in the Long and Grouped Long settings, where the larger number and diversity of domains make forgetting more severe for most baselines.

In terms of retention, \method obtains the best $\mathrm{BWT\text{-}AUC}$ on Easy, Long, and Grouped Long, and remains competitive on Hard.
It also achieves the best $\mathrm{FWT\text{-}AUC}$ on Hard, Long, and Grouped Long, showing that the real-anchored representation supports transfer to unseen fake sources even under heterogeneous domain shifts.
\REV{On CDDB-Easy, the AUC on the next domain before training on it drops sharply when this domain contains face-manipulation artifacts unrelated to the previously observed generators, such as FaceForensics++ after IMLE (0.119) and WildDeepfake after CRN (0.126), which explains the lower FWT-AUC of \method on this protocol.}
Among the baselines, KD and DER++ remain strong competitors in some protocols, but their behavior is less consistent across retention and forward-transfer metrics.
The lower performance of the Joint and Cumulative references on CDDB further confirms the greater heterogeneity of this benchmark. Nevertheless, \method substantially narrows the gap with these data-retaining references while remaining rehearsal-free.

Overall, the CDDB results confirm the trend observed on the high-quality facial benchmark.
\method provides strong final performance, limited forgetting, and robust transfer across heterogeneous fake-media streams, while keeping continual adaptation limited to the classifier head.\method achieves the best C-ACC and BWT-ACC in all four protocols, together with the best FWT-ACC on the Hard and Long sequences. The larger separation from the data-retaining references further highlights the difficulty of rehearsal-free adaptation under the more heterogeneous CDDB domains.

Fig.~\ref{fig:cddb_hard_roc_curve} further illustrates this behavior on the CDDB-Hard protocol after the final update on $\mathcal{T}_T$.
\method preserves strong ROC performance on earlier domains such as GauGAN and BigGAN and remains effective on the final SAN domain.
The aggregate results show that \method provides the most reliable overall behavior across the full CDDB-Hard sequence, achieving the highest average AUC performance over the test protocol.

\subsection{Ablation studies}
\label{sec:ablations}

\begin{table*}[t]
\centering
\caption{\REV{Ablation of the relative representation (RR) and of the sequential classifier initialization (Seq.~init.) on the four HQFD orders and on CDDB-Easy and CDDB-Hard. Disabling RR means training the classifier directly on backbone features; disabling Seq.~init. means reinitializing the classifier at every step. The backbone is frozen in all settings. Marker $^\star$ indicates the default setting of \method (values as in Tab.~\ref{tab:ffhq} and Tab.~\ref{tab:cddb}). Best per column in bold.}}
\label{tab:ablation_representation_initialization}
\scriptsize
\setlength{\tabcolsep}{3pt}
\begin{subtable}[t]{\linewidth}
\centering
\caption{\REV{HQFD.}}
\label{tab:ablation_representation_initialization_hqfd}
\revcolor
\begin{tabular}{cccccccccc}
\toprule
 & & \multicolumn{2}{c}{Chronological} & \multicolumn{2}{c}{GAN first} & \multicolumn{2}{c}{Diffusion first} & \multicolumn{2}{c}{Random} \\
\cmidrule(lr){3-4} \cmidrule(lr){5-6} \cmidrule(lr){7-8} \cmidrule(lr){9-10}
RR & Seq.~init. & C-AUC & BWT-AUC & C-AUC & BWT-AUC & C-AUC & BWT-AUC & C-AUC & BWT-AUC \\
\midrule
\xmark & \xmark & 0.956 & -0.053 & 0.948 & -0.062 & 0.951 & -0.058 & 0.980 & -0.023 \\
\cmark & \xmark & 0.947 & -0.058 & 0.957 & -0.045 & 0.973 & -0.025 & 0.983 & -0.016 \\
\xmark & \cmark & 0.964 & -0.043 & 0.958 & -0.050 & 0.957 & -0.051 & 0.984 & -0.019 \\
\cmark\textsuperscript{$\star$} & \cmark & \textbf{0.989} & \textbf{-0.009} & \textbf{0.977} & \textbf{-0.023} & \textbf{0.992} & \textbf{-0.005} & \textbf{0.993} & \textbf{-0.006} \\
\bottomrule
\end{tabular}
\end{subtable}

\vspace{0.6em}

\begin{subtable}[t]{\linewidth}
\centering
\caption{\REV{CDDB.}}
\label{tab:ablation_representation_initialization_cddb}
\revcolor
\begin{tabular}{cccccc}
\toprule
 & & \multicolumn{2}{c}{CDDB-Easy} & \multicolumn{2}{c}{CDDB-Hard} \\
\cmidrule(lr){3-4} \cmidrule(lr){5-6}
RR & Seq.~init. & C-AUC & BWT-AUC & C-AUC & BWT-AUC \\
\midrule
\xmark & \xmark & 0.754 & -0.278 & 0.471 & -0.648 \\
\cmark & \xmark & 0.796 & -0.215 & 0.581 & -0.460 \\
\xmark & \cmark & 0.818 & -0.202 & 0.549 & -0.544 \\
\cmark\textsuperscript{$\star$} & \cmark & \textbf{0.854} & \textbf{-0.148} & \textbf{0.782} & \textbf{-0.232} \\
\bottomrule
\end{tabular}
\end{subtable}
\end{table*}
\begin{table}[t]
\centering
\caption{\REV{Ablation of the classification head and of the anchor-selection strategy on the GAN-first order of HQFD ($K=10{,}000$ anchors). Marker $^\star$ indicates the default setting of \method (values as in Tab.~\ref{tab:ffhq}). In (b), $C$ is the number of $k$-means clusters; all clustering-based strategies select the same number of anchors per cluster.}}
\label{tab:ablation_head_anchor}
\footnotesize
\setlength{\tabcolsep}{3pt}
\begin{subtable}[t]{\linewidth}
\centering
\caption{\REV{Classification head.}}
\label{tab:ablation_classifier_head}
\revcolor
\begin{tabular}{l|c|c|c}
\toprule
Head & C-AUC & BWT-AUC & FWT-AUC \\
\midrule
Linear$^\star$ & \textbf{0.977} & \textbf{-0.023} & 0.447 \\
MLP & 0.971 & -0.028 & \textbf{0.450} \\
\bottomrule
\end{tabular}
\end{subtable}

\medskip
\begin{subtable}[t]{\linewidth}
\centering
\caption{\REV{Anchor selection.}}
\label{tab:ablation_anchor_selection}
\revcolor
\resizebox{\linewidth}{!}{%
\begin{tabular}{l|c|c|c|c}
\toprule
Selection & $C$ & C-AUC & BWT-AUC & FWT-AUC \\
\midrule
Random$^\star$ & -- & \textbf{0.977} & \textbf{-0.023} & 0.447 \\
K-means (centroid) & 10 / 5 / 3 & 0.972 / 0.969 / 0.970 & -0.028 / -0.031 / -0.030 & 0.451 / 0.451 / 0.452 \\
K-means (stratified) & 10 & 0.973 & -0.028 & 0.456 \\
Cluster boundary (edge) & 10 / 5 / 3 & 0.973 / 0.972 / 0.968 & -0.028 / -0.028 / -0.033 & 0.457 / 0.456 / 0.457 \\
Cluster periphery & 10 & 0.970 & -0.032 & \textbf{0.460} \\
\bottomrule
\end{tabular}}
\end{subtable}
\end{table}

\begin{figure*}[t]
\centering
\includegraphics[width=\textwidth]{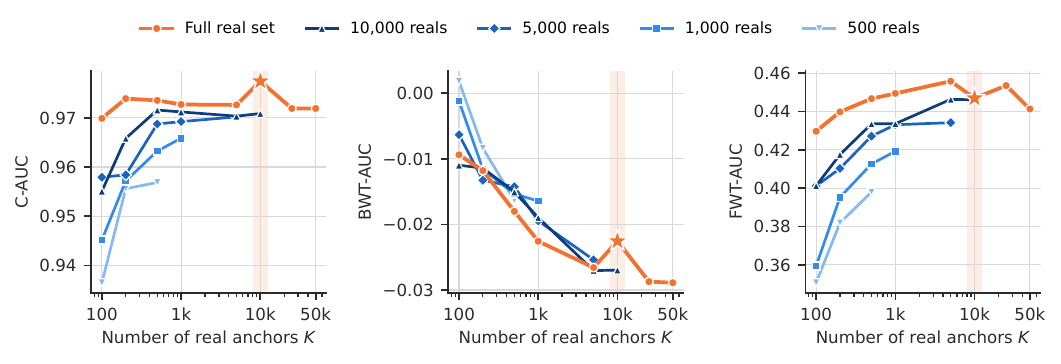}
\caption{\REV{Ablation study on the number of real anchors $K$ and on the number of available real training images on the GAN-first order of HQFD. The orange curve uses the full real training set; blue curves restrict the real training set, from which the anchors are also sampled, to 10,000, 5,000, 1,000, and 500 images, with $K$ not exceeding the number of available real images. Fake training data and test sets are unchanged. The star indicates the default setting $K=10{,}000$.}}
\label{fig:ablation_number_anchors}
\end{figure*}

Tab.~\ref{tab:ablation_representation_initialization} separates the contributions of the relative representation and sequential classifier initialization\REV{ on all four HQFD orders and on CDDB-Easy and CDDB-Hard}. In the ``Seq. init.'' column, \cmark\ indicates that the classifier from the previous step is reused, whereas \xmark\ indicates classifier reinitialization. \REV{The complete \method configuration achieves the best C-AUC and BWT-AUC in all six settings. Sequential initialization improves C-AUC in every setting, and relative representations improve over backbone features in all settings when the classifier is carried over.} The two components therefore provide complementary benefits for retention.

\REV{The remaining ablations are performed on the GAN-first order of HQFD.} Fig.~\ref{fig:ablation_number_anchors} shows that $K=10{,}000$ achieves the best C-AUC \REV{ with the full real set (orange curve)}. Smaller anchor sets may limit the relative representation, while larger sets add similarity dimensions without improving retention. \REV{The blue curves, which reduce the number of available real images, are discussed in Sec.~\ref{sec:limitation_future_work}.}

\REV{Tab.~\ref{tab:ablation_anchor_selection} compares the default uniform random sampling of the anchors with clustering-based strategies. After clustering the backbone embeddings of the real training images with $k$-means ($C\in\{3,5,10\}$ clusters), we select the same number of anchors from each cluster, taking the samples closest to the centroid (\emph{K-means (centroid)}), uniform samples within the cluster (\emph{K-means (stratified)}), the samples with the smallest margin between the distances to the two closest centroids (\emph{cluster boundary}, i.e., edge sampling), or the samples farthest from the centroid (\emph{cluster periphery}). None of these strategies improves over random sampling in terms of C-AUC and BWT-AUC, indicating that \method does not require a curated anchor set.}

Finally, the linear head outperforms a two-layer MLP with hidden dimension 256 and ReLU activation in terms of C-AUC and BWT-AUC \REV{(Tab.~\ref{tab:ablation_classifier_head})}, indicating that additional classifier capacity is unnecessary for retention in the rehearsal-free setting.

\subsection{\REV{Computational cost}}
\label{sec:complexity}

\begin{table}[t]
\centering
\caption{\REV{Model size and computational cost. Inference parameters and GFLOPs refer to one $224\times224$ image; latency is measured at batch size 1 and throughput at batch size 64 on an NVIDIA RTX PRO 5000 Blackwell GPU (FP32). Trainable parameters are those updated at each continual step; extra memory is the additional state kept during training to mitigate forgetting (previous-model copy, importance weights, stored logits, or anchor embeddings); no method stores previous real or fake images.}}
\label{tab:complexity}
\scriptsize
\setlength{\tabcolsep}{3pt}
\revcolor
\resizebox{\linewidth}{!}{%
\begin{tabular}{lcccccc}
\toprule
Method & Params (M) & Trainable (M) & Extra mem. (MB) & GFLOPs & Latency (ms) & Throughput (img/s) \\
\midrule
Baseline & 23.51 & 23.512 & 0 & 8.17 & 1.68 & 3171 \\
iCaRL & 23.51 & 23.512 & 90 & 8.17 & 1.69 & 3185 \\
FD & 23.51 & 23.512 & 90 & 8.17 & 1.68 & 3187 \\
KD & 23.51 & 23.512 & 90 & 8.17 & 1.68 & 3187 \\
EWC & 23.51 & 23.512 & 179 & 8.17 & 1.70 & 3187 \\
UCIR & 23.51 & 23.512 & 90 & 8.17 & 1.69 & 3182 \\
DER++ & 23.51 & 23.512 & 287 & 8.17 & 1.68 & 3184 \\
\method & 23.53 & 0.020 & 78 & 8.22 & 1.97 & 3118 \\
\bottomrule
\end{tabular}}
\end{table}

\REV{Tab.~\ref{tab:complexity} reports the model size and the inference cost of all compared methods. Since all methods share the same ResNet-50 backbone, their inference cost is nearly identical: \method only adds the product between the image embedding and the $K$ anchor embeddings, which increases the computation by 0.5\% and the latency at batch size 1 by 0.3\,ms. The lightweight property of \method therefore refers to the continual update: at each step, \method trains 0.02\,M parameters, i.e., less than 0.1\% of the 23.5\,M parameters updated by the other methods, and none of the methods stores previous real or fake images.}

\section{Limitations and Future Directions}
\label{sec:limitation_future_work}
While \method achieves robust performance across facial deepfake generators under diverse continual learning tasks, it has some limitations. The proposed approach relies on a fixed anchor set that defines a feature space in $\mathbb{R}^K$, where $K$ denotes the number of real anchor images retained throughout the update steps. As shown in the ablation study (Fig.~\ref{fig:ablation_number_anchors}), \REV{the choice of $K$ affects the performance of the method}. When $K$ is excessively large, the feature space becomes overparameterized, causing many real samples to collapse toward the anchor representations and reducing the discriminative capacity of the learned embedding. Conversely, when $K$ is too small, the anchor set fails to adequately represent the distribution of real images, limiting the ability of the classifier to effectively separate real and fake samples during continual updates. Moreover, because the proposed feature space is constructed from real anchors, the method requires a sufficiently large and representative set of real samples from the initial training stage. This assumption may not always hold for application domains where only limited real data are available, potentially restricting the applicability of the proposed framework.
\REV{To quantify this limitation, we reduce the real training set, from which the anchors are also sampled, while keeping the fake training data and all test sets unchanged (blue curves in Fig.~\ref{fig:ablation_number_anchors}). With 10,000 or 5,000 real images, \method remains within 0.01 C-AUC of the full-data default when at least 500 anchors are used, and the degradation becomes noticeable only with very few real images, down to 0.937 C-AUC with 500 real images and 100 anchors.}

\begin{figure*}[t]
\centering
\includegraphics[width=0.75\textwidth]{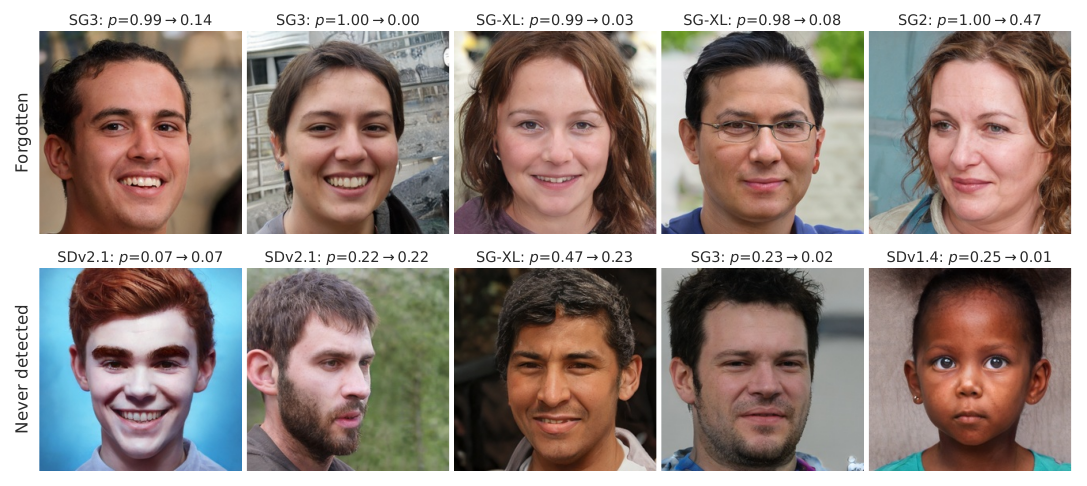}
\caption{\REV{Failure cases of \method on the chronological order of HQFD. Randomly selected forgotten (top) and never-detected (bottom) test fakes, with the probability $p$ of being fake right after their own domain is learned and at the end of the sequence (a fake is detected when $p>0.5$).}}
\label{fig:failure_cases}
\end{figure*}

\REV{\paragraph{Failure cases}
To better understand the residual errors of \method, Fig.~\ref{fig:failure_cases} shows test fakes of the chronological order of HQFD that are detected right after their own domain is learned but missed at the end of the sequence (\emph{forgotten}), and fakes that are never detected. Since the relative representation is fixed, forgotten fakes are lost because of subsequent classifier updates. In this order, forgetting mainly affects StyleGAN3 after the final SDv2.1 update (AUC from 0.993 to 0.971, Tab.~\ref{tab:seq_a_auc_method}), when the classifier adapts to a diffusion-based domain. A fake is detected when its probability of being fake exceeds the decision threshold of 0.5, whereas AUC only depends on how fake and real images are ranked: a fake can therefore cross the threshold even when the AUC on its domain changes only slightly, as for StyleGAN-XL (from 0.994 to 0.992). Never-detected fakes likely contain artifacts that are too subtle to be captured by the frozen backbone with respect to the real anchors. These observations suggest that residual forgetting in \method is mainly classifier-level, and motivate future work on constraining classifier updates in the regions of the relative space occupied by previously observed fake domains.}

These limitations motivate several directions for future research. First, we plan to investigate adaptive strategies for selecting the anchor set, thereby reducing the sensitivity of the method to the choice of $K$ and relaxing the requirement for a large initial set of real samples. We also intend to further evaluate the robustness of \method under common image degradations, including Gaussian blur and JPEG compression. In addition, its performance will be assessed across a broader range of generative models, including recent commercial systems, such as Adobe Firefly and Leonardo AI, as well as emerging diffusion-based models, including Stable Diffusion 3.5 and Flux.2 variants, and autoregressive generators, such as Hunyuan Image. Although \method is specifically designed for facial image analysis, extending the proposed framework to more diverse image categories and evaluating its generalization on larger and more heterogeneous datasets constitute promising research directions. Exploring alternative architectures and backbone networks may also provide further performance improvements and deeper insights into the effectiveness of the proposed relative representation. Finally, since the current framework is formulated as a binary real-vs-fake detector, future work will investigate extending \method to source attribution, enabling the identification of the generative model responsible for producing manipulated images. We also plan to adapt the proposed relative representation to continual video deepfake detection by incorporating temporal feature representations, thereby enabling direct video-level analysis rather than relying on independent frame-by-frame predictions.

\section{Conclusions}
\label{sec:conclusions}

In this paper, we proposed \method, a novel continual learning strategy for generalized facial deepfake detection. The approach exploits a relative representation based on a set of fixed anchors sampled from real training data, onto which input image features are mapped. This representation defines a stable detection domain on which a classifier is finetuned across training steps without relying on memory replay. We evaluated \method on HQFD, a high-quality facial benchmark introduced in this work that comprises realistic images generated by various StyleGAN and Stable Diffusion models. We further evaluated \method on the more heterogeneous CDDB dataset, which contains both AI-generated and manipulated facial images. Experimental results demonstrate improved generalization, reduced forgetting, and overall superior detection performance across multiple continual learning sequences compared with recent state-of-the-art continual learning methods.
Future work will investigate robustness to image perturbations, evaluate the framework on a broader range of generative models, and extend it beyond facial imagery by exploring alternative backbone architectures and feature extractors. We also plan to adapt the proposed framework to continual video deepfake detection and source attribution.

\section*{Data availability}
The HQFD dataset and the code are publicly available at \url{https://niccobiondi.github.io/projects/cfd-rr/}. CDDB is publicly available from its original authors~\citep{li2023continual}.

\ifanonymous\else
\section*{CRediT authorship contribution statement}
\textbf{Gianluca Giuliani:} Investigation, Writing -- original draft.
\textbf{Niccolò Biondi:} Conceptualization, Methodology, Software, Investigation, Formal analysis, Visualization, Writing -- original draft, Writing -- review \& editing.
\textbf{Andrea Ciamarra:} Conceptualization, Methodology, Investigation, Formal analysis, Visualization, Writing -- original draft, Writing -- review \& editing.
\textbf{Roberto Caldelli:} Conceptualization, Methodology, Supervision, Writing -- review \& editing.
\textbf{Alberto Del Bimbo:} Supervision, Writing -- review \& editing.

\fi

\section*{Declaration of competing interest}
The authors declare that they have no known competing financial interests or personal relationships that could have appeared to influence the work reported in this paper.

\ifanonymous\else
\section*{Acknowledgements}
This work was partially supported by the FIS project GUIDANCE (No. FIS2023-03251) funded by the Italian Ministry of University and Research (MUR), and by the AI4Debunk project (GA n. 101135757) funded by the EU Horizon Europe Programme.
\fi

\section*{Declaration of generative AI and AI-assisted technologies in the writing process}
During the preparation of this work, the authors used AI language models (Claude, Anthropic; GPT, OpenAI) for writing support. After using these tools, the authors reviewed and edited the content as needed and take full responsibility for the content of the publication.

\bibliographystyle{elsarticle-harv}
\bibliography{reference}

\begin{thebibliography}{58}
\expandafter\ifx\csname natexlab\endcsname\relax\def\natexlab#1{#1}\fi
\providecommand{\url}[1]{\texttt{#1}}
\providecommand{\href}[2]{#2}
\providecommand{\path}[1]{#1}
\providecommand{\DOIprefix}{doi:}
\providecommand{\ArXivprefix}{arXiv:}
\providecommand{\URLprefix}{URL: }
\providecommand{\Pubmedprefix}{pmid:}
\providecommand{\doi}[1]{\href{http://dx.doi.org/#1}{\path{#1}}}
\providecommand{\Pubmed}[1]{\href{pmid:#1}{\path{#1}}}
\providecommand{\bibinfo}[2]{#2}
\ifx\xfnm\relax \def\xfnm[#1]{\unskip,\space#1}\fi
\bibitem[{Affatato et~al.(2025)Affatato, Ciamarra, Cannas, Mandelli, Tondi,
  Caldelli, Bestagini et~al.}]{affatato20253d}
\bibinfo{author}{Affatato, G.}, \bibinfo{author}{Ciamarra, A.},
  \bibinfo{author}{Cannas, E.D.}, \bibinfo{author}{Mandelli, S.},
  \bibinfo{author}{Tondi, B.}, \bibinfo{author}{Caldelli, R.},
  \bibinfo{author}{Bestagini, P.}, et~al., \bibinfo{year}{2025}.
\newblock \bibinfo{title}{{3D} morphable models meet surface frames for
  generalizable and robust deepfake detection}, in:
  \bibinfo{booktitle}{European Signal Processing Conference (EUSIPCO)}, pp.
  \bibinfo{pages}{1223--1227}.
\bibitem[{Barni et~al.(2020)Barni, Kallas, Nowroozi and Tondi}]{barni2020cnn}
\bibinfo{author}{Barni, M.}, \bibinfo{author}{Kallas, K.},
  \bibinfo{author}{Nowroozi, E.}, \bibinfo{author}{Tondi, B.},
  \bibinfo{year}{2020}.
\newblock \bibinfo{title}{{CNN} detection of {GAN}-generated face images based
  on cross-band co-occurrences analysis}, in: \bibinfo{booktitle}{2020 IEEE
  International Workshop on Information Forensics and Security (WIFS)},
  \bibinfo{organization}{IEEE}. pp. \bibinfo{pages}{1--6}.
\bibitem[{Beniaguev(2022)}]{david_beniaguev_2022_SFHQ}
\bibinfo{author}{Beniaguev, D.}, \bibinfo{year}{2022}.
\newblock \bibinfo{title}{Synthetic {F}aces {H}igh {Q}uality ({SFHQ}) dataset}.
\newblock \URLprefix \url{https://github.com/SelfishGene/SFHQ-dataset},
  \DOIprefix\doi{10.34740/kaggle/dsv/4737549}. \bibinfo{note}{{A}ccessed: 3
  April 2026}.
\bibitem[{Berlincioni et~al.(2025)Berlincioni, Ciamarra, Pala, Caldelli and
  Del~Bimbo}]{berlincioni2025clip}
\bibinfo{author}{Berlincioni, L.}, \bibinfo{author}{Ciamarra, A.},
  \bibinfo{author}{Pala, P.}, \bibinfo{author}{Caldelli, R.},
  \bibinfo{author}{Del~Bimbo, A.}, \bibinfo{year}{2025}.
\newblock \bibinfo{title}{{CLIP} feature selection mechanism via sparse
  autoencoder for generalized deepfake detection}, in: \bibinfo{booktitle}{2025
  IEEE International Workshop on Information Forensics and Security (WIFS)},
  \bibinfo{organization}{IEEE}. pp. \bibinfo{pages}{55--60}.
\bibitem[{Buzzega et~al.(2020)Buzzega, Boschini, Porrello, Abati and
  Calderara}]{buzzega2020dark}
\bibinfo{author}{Buzzega, P.}, \bibinfo{author}{Boschini, M.},
  \bibinfo{author}{Porrello, A.}, \bibinfo{author}{Abati, D.},
  \bibinfo{author}{Calderara, S.}, \bibinfo{year}{2020}.
\newblock \bibinfo{title}{Dark experience for general continual learning: a
  strong, simple baseline}.
\newblock \bibinfo{journal}{Advances in neural information processing systems}
  \bibinfo{volume}{33}, \bibinfo{pages}{15920--15930}.
\bibitem[{Chai et~al.(2020)Chai, Bau, Lim and Isola}]{chai2020makes}
\bibinfo{author}{Chai, L.}, \bibinfo{author}{Bau, D.}, \bibinfo{author}{Lim,
  S.N.}, \bibinfo{author}{Isola, P.}, \bibinfo{year}{2020}.
\newblock \bibinfo{title}{What makes fake images detectable? {U}nderstanding
  properties that generalize}, in: \bibinfo{booktitle}{Computer Vision--ECCV
  2020: 16th European Conference, Glasgow, UK, August 23--28, 2020,
  Proceedings, Part XXVI 16}, \bibinfo{organization}{Springer}. pp.
  \bibinfo{pages}{103--120}.
\bibitem[{Ciamarra et~al.(2024a)Ciamarra, Caldelli, Becattini, Seidenari and
  Del~Bimbo}]{ciamarra2024deepfake}
\bibinfo{author}{Ciamarra, A.}, \bibinfo{author}{Caldelli, R.},
  \bibinfo{author}{Becattini, F.}, \bibinfo{author}{Seidenari, L.},
  \bibinfo{author}{Del~Bimbo, A.}, \bibinfo{year}{2024}a.
\newblock \bibinfo{title}{Deepfake detection by exploiting surface anomalies:
  the {S}urfake approach}, in: \bibinfo{booktitle}{Proceedings of the IEEE/CVF
  Winter Conference on Applications of Computer Vision}, pp.
  \bibinfo{pages}{1024--1033}.
\bibitem[{Ciamarra et~al.(2024b)Ciamarra, Caldelli and
  Del~Bimbo}]{ciamarra2024detecting}
\bibinfo{author}{Ciamarra, A.}, \bibinfo{author}{Caldelli, R.},
  \bibinfo{author}{Del~Bimbo, A.}, \bibinfo{year}{2024}b.
\newblock \bibinfo{title}{Detecting deepfakes through inconsistencies in local
  camera surface frames}, in: \bibinfo{booktitle}{2024 IEEE International
  Conference on Image Processing Challenges and Workshops (ICIPCW)},
  \bibinfo{organization}{IEEE}. pp. \bibinfo{pages}{4074--4080}.
\bibitem[{Cozzolino et~al.(2021)Cozzolino, Gragnaniello, Poggi and
  Verdoliva}]{cozzolino2021towards}
\bibinfo{author}{Cozzolino, D.}, \bibinfo{author}{Gragnaniello, D.},
  \bibinfo{author}{Poggi, G.}, \bibinfo{author}{Verdoliva, L.},
  \bibinfo{year}{2021}.
\newblock \bibinfo{title}{Towards universal {GAN} image detection}, in:
  \bibinfo{booktitle}{2021 International Conference on Visual Communications
  and Image Processing (VCIP)}, \bibinfo{organization}{IEEE}. pp.
  \bibinfo{pages}{1--5}.
\bibitem[{Cozzolino et~al.(2024)Cozzolino, Poggi, Corvi, Nie{\ss}ner and
  Verdoliva}]{cozzolino2024raising}
\bibinfo{author}{Cozzolino, D.}, \bibinfo{author}{Poggi, G.},
  \bibinfo{author}{Corvi, R.}, \bibinfo{author}{Nie{\ss}ner, M.},
  \bibinfo{author}{Verdoliva, L.}, \bibinfo{year}{2024}.
\newblock \bibinfo{title}{Raising the bar of {AI}-generated image detection
  with {CLIP}}, in: \bibinfo{booktitle}{Proceedings of the IEEE/CVF Conference
  on Computer Vision and Pattern Recognition}, pp. \bibinfo{pages}{4356--4366}.
\bibitem[{Fontana et~al.(2025)Fontana, Diko, Lanzino, Marini, Kaddar, Foresti
  and Cinque}]{fontana2025revisiting}
\bibinfo{author}{Fontana, F.}, \bibinfo{author}{Diko, A.},
  \bibinfo{author}{Lanzino, R.}, \bibinfo{author}{Marini, M.R.},
  \bibinfo{author}{Kaddar, B.}, \bibinfo{author}{Foresti, G.L.},
  \bibinfo{author}{Cinque, L.}, \bibinfo{year}{2025}.
\newblock \bibinfo{title}{Revisiting deepfake detection: Chronological
  continual learning and the limits of generalization}.
\newblock \bibinfo{journal}{arXiv preprint arXiv:2509.07993} .
\bibitem[{Frank et~al.(2020)Frank, Eisenhofer, Sch{\"o}nherr, Fischer, Kolossa
  and Holz}]{frank2020leveraging}
\bibinfo{author}{Frank, J.}, \bibinfo{author}{Eisenhofer, T.},
  \bibinfo{author}{Sch{\"o}nherr, L.}, \bibinfo{author}{Fischer, A.},
  \bibinfo{author}{Kolossa, D.}, \bibinfo{author}{Holz, T.},
  \bibinfo{year}{2020}.
\newblock \bibinfo{title}{Leveraging frequency analysis for deep fake image
  recognition}, in: \bibinfo{booktitle}{International conference on machine
  learning}, \bibinfo{organization}{PMLR}. pp. \bibinfo{pages}{3247--3258}.
\bibitem[{Goodfellow et~al.(2014)Goodfellow, Pouget-Abadie, Mirza, Xu,
  Warde-Farley, Ozair, Courville and Bengio}]{goodfellow2014generative}
\bibinfo{author}{Goodfellow, I.}, \bibinfo{author}{Pouget-Abadie, J.},
  \bibinfo{author}{Mirza, M.}, \bibinfo{author}{Xu, B.},
  \bibinfo{author}{Warde-Farley, D.}, \bibinfo{author}{Ozair, S.},
  \bibinfo{author}{Courville, A.}, \bibinfo{author}{Bengio, Y.},
  \bibinfo{year}{2014}.
\newblock \bibinfo{title}{Generative {A}dversarial {N}ets}.
\newblock \bibinfo{journal}{Advances in Neural Information Processing Systems}
  \bibinfo{volume}{27}.
\bibitem[{Gragnaniello et~al.(2021)Gragnaniello, Cozzolino, Marra, Poggi and
  Verdoliva}]{gragnaniello2021gan}
\bibinfo{author}{Gragnaniello, D.}, \bibinfo{author}{Cozzolino, D.},
  \bibinfo{author}{Marra, F.}, \bibinfo{author}{Poggi, G.},
  \bibinfo{author}{Verdoliva, L.}, \bibinfo{year}{2021}.
\newblock \bibinfo{title}{Are {GAN} generated images easy to detect? {A}
  critical analysis of the state-of-the-art}, in: \bibinfo{booktitle}{2021 IEEE
  International Conference on Multimedia and Expo (ICME)},
  \bibinfo{organization}{IEEE}. pp. \bibinfo{pages}{1--6}.
\bibitem[{Han et~al.(2025)Han, Li, Wang, Yuan, Zhang and Gao}]{han2025deepfake}
\bibinfo{author}{Han, S.}, \bibinfo{author}{Li, S.}, \bibinfo{author}{Wang,
  S.}, \bibinfo{author}{Yuan, L.}, \bibinfo{author}{Zhang, Y.},
  \bibinfo{author}{Gao, X.}, \bibinfo{year}{2025}.
\newblock \bibinfo{title}{Deepfake detection leveraging self-blended artifacts
  guided by facial embedding discrepancy}.
\newblock \bibinfo{journal}{IEEE Transactions on Circuits and Systems for Video
  Technology} .
\bibitem[{Hasanaath et~al.(2025)Hasanaath, Luqman, Katib and
  Anwar}]{hasanaath2025fsbi}
\bibinfo{author}{Hasanaath, A.A.}, \bibinfo{author}{Luqman, H.},
  \bibinfo{author}{Katib, R.}, \bibinfo{author}{Anwar, S.},
  \bibinfo{year}{2025}.
\newblock \bibinfo{title}{Fsbi: Deepfake detection with frequency enhanced
  self-blended images}.
\newblock \bibinfo{journal}{Image and Vision Computing} \bibinfo{volume}{154},
  \bibinfo{pages}{105418}.
\bibitem[{He et~al.(2016)He, Zhang, Ren and Sun}]{he2016deep}
\bibinfo{author}{He, K.}, \bibinfo{author}{Zhang, X.}, \bibinfo{author}{Ren,
  S.}, \bibinfo{author}{Sun, J.}, \bibinfo{year}{2016}.
\newblock \bibinfo{title}{Deep residual learning for image recognition}, in:
  \bibinfo{booktitle}{Proceedings of the IEEE conference on computer vision and
  pattern recognition}, pp. \bibinfo{pages}{770--778}.
\bibitem[{Hinton et~al.(2015)Hinton, Vinyals and Dean}]{hinton2015distilling}
\bibinfo{author}{Hinton, G.}, \bibinfo{author}{Vinyals, O.},
  \bibinfo{author}{Dean, J.}, \bibinfo{year}{2015}.
\newblock \bibinfo{title}{Distilling the knowledge in a neural network}.
\newblock \bibinfo{journal}{arXiv preprint arXiv:1503.02531} .
\bibitem[{Ho et~al.(2020)Ho, Jain and Abbeel}]{ho2020denoising}
\bibinfo{author}{Ho, J.}, \bibinfo{author}{Jain, A.}, \bibinfo{author}{Abbeel,
  P.}, \bibinfo{year}{2020}.
\newblock \bibinfo{title}{Denoising diffusion probabilistic models}.
\newblock \bibinfo{journal}{Advances in Neural Information Processing Systems}
  \bibinfo{volume}{33}, \bibinfo{pages}{6840--6851}.
\bibitem[{Hou et~al.(2019)Hou, Pan, Loy, Wang and Lin}]{hou2019learning}
\bibinfo{author}{Hou, S.}, \bibinfo{author}{Pan, X.}, \bibinfo{author}{Loy,
  C.C.}, \bibinfo{author}{Wang, Z.}, \bibinfo{author}{Lin, D.},
  \bibinfo{year}{2019}.
\newblock \bibinfo{title}{Learning a unified classifier incrementally via
  rebalancing}, in: \bibinfo{booktitle}{Proceedings of the IEEE/CVF conference
  on computer vision and pattern recognition}, pp. \bibinfo{pages}{831--839}.
\bibitem[{Jeong et~al.(2022)Jeong, Kim, Ro and Choi}]{jeong2022frepgan}
\bibinfo{author}{Jeong, Y.}, \bibinfo{author}{Kim, D.}, \bibinfo{author}{Ro,
  Y.}, \bibinfo{author}{Choi, J.}, \bibinfo{year}{2022}.
\newblock \bibinfo{title}{Frepgan: robust deepfake detection using
  frequency-level perturbations}, in: \bibinfo{booktitle}{Proceedings of the
  AAAI conference on artificial intelligence}, pp. \bibinfo{pages}{1060--1068}.
\bibitem[{Karras et~al.(2021)Karras, Aittala, Laine, H{\"a}rk{\"o}nen,
  Hellsten, Lehtinen and Aila}]{karras2021alias}
\bibinfo{author}{Karras, T.}, \bibinfo{author}{Aittala, M.},
  \bibinfo{author}{Laine, S.}, \bibinfo{author}{H{\"a}rk{\"o}nen, E.},
  \bibinfo{author}{Hellsten, J.}, \bibinfo{author}{Lehtinen, J.},
  \bibinfo{author}{Aila, T.}, \bibinfo{year}{2021}.
\newblock \bibinfo{title}{Alias-free generative adversarial networks}.
\newblock \bibinfo{journal}{Advances in neural information processing systems}
  \bibinfo{volume}{34}, \bibinfo{pages}{852--863}.
\bibitem[{Karras et~al.(2019)Karras, Laine and Aila}]{karras2019style}
\bibinfo{author}{Karras, T.}, \bibinfo{author}{Laine, S.},
  \bibinfo{author}{Aila, T.}, \bibinfo{year}{2019}.
\newblock \bibinfo{title}{A style-based generator architecture for generative
  adversarial networks}, in: \bibinfo{booktitle}{Proceedings of the IEEE/CVF
  conference on computer vision and pattern recognition}, pp.
  \bibinfo{pages}{4401--4410}.
\bibitem[{Karras et~al.(2020)Karras, Laine, Aittala, Hellsten, Lehtinen and
  Aila}]{karras2020analyzing}
\bibinfo{author}{Karras, T.}, \bibinfo{author}{Laine, S.},
  \bibinfo{author}{Aittala, M.}, \bibinfo{author}{Hellsten, J.},
  \bibinfo{author}{Lehtinen, J.}, \bibinfo{author}{Aila, T.},
  \bibinfo{year}{2020}.
\newblock \bibinfo{title}{Analyzing and improving the image quality of
  stylegan}, in: \bibinfo{booktitle}{Proceedings of the IEEE/CVF conference on
  computer vision and pattern recognition}, pp. \bibinfo{pages}{8110--8119}.
\bibitem[{Khalid et~al.(2026)Khalid, Haider, Hanif, Qaisar, Rashid and
  Al-Otaibi}]{khalid2026frocl}
\bibinfo{author}{Khalid, F.}, \bibinfo{author}{Haider, U.},
  \bibinfo{author}{Hanif, M.}, \bibinfo{author}{Qaisar, S.M.},
  \bibinfo{author}{Rashid, A.}, \bibinfo{author}{Al-Otaibi, Y.D.},
  \bibinfo{year}{2026}.
\newblock \bibinfo{title}{Frocl: Robust continual defense against deepfakes in
  facial identification systems}.
\newblock \bibinfo{journal}{IEEE Transactions on Consumer Electronics} .
\bibitem[{Khan and Khan(2025)}]{khan2025generative}
\bibinfo{author}{Khan, F.A.}, \bibinfo{author}{Khan, M.K.},
  \bibinfo{year}{2025}.
\newblock \bibinfo{title}{Generative ai and deepfake detection in biometric
  systems}.
\newblock \bibinfo{journal}{Cognitive Computation} \bibinfo{volume}{17}.
\bibitem[{Khan and Dai(2021)}]{khan2021video}
\bibinfo{author}{Khan, S.A.}, \bibinfo{author}{Dai, H.}, \bibinfo{year}{2021}.
\newblock \bibinfo{title}{Video transformer for deepfake detection with
  incremental learning}, in: \bibinfo{booktitle}{Proceedings of the 29th ACM
  international conference on multimedia}, pp. \bibinfo{pages}{1821--1828}.
\bibitem[{Kim et~al.(2021)Kim, Tariq and Woo}]{kim2021cored}
\bibinfo{author}{Kim, M.}, \bibinfo{author}{Tariq, S.}, \bibinfo{author}{Woo,
  S.S.}, \bibinfo{year}{2021}.
\newblock \bibinfo{title}{Cored: Generalizing fake media detection with
  continual representation using distillation}, in:
  \bibinfo{booktitle}{Proceedings of the 29th ACM International Conference on
  Multimedia}, pp. \bibinfo{pages}{337--346}.
\bibitem[{Kirkpatrick et~al.(2017)Kirkpatrick, Pascanu, Rabinowitz, Veness,
  Desjardins, Rusu, Milan, Quan, Ramalho, Grabska-Barwinska
  et~al.}]{kirkpatrick2017overcoming}
\bibinfo{author}{Kirkpatrick, J.}, \bibinfo{author}{Pascanu, R.},
  \bibinfo{author}{Rabinowitz, N.}, \bibinfo{author}{Veness, J.},
  \bibinfo{author}{Desjardins, G.}, \bibinfo{author}{Rusu, A.A.},
  \bibinfo{author}{Milan, K.}, \bibinfo{author}{Quan, J.},
  \bibinfo{author}{Ramalho, T.}, \bibinfo{author}{Grabska-Barwinska, A.},
  et~al., \bibinfo{year}{2017}.
\newblock \bibinfo{title}{Overcoming catastrophic forgetting in neural
  networks}.
\newblock \bibinfo{journal}{Proceedings of the national academy of sciences}
  \bibinfo{volume}{114}, \bibinfo{pages}{3521--3526}.
\bibitem[{Koutlis and Papadopoulos(2024)}]{koutlis2024leveraging}
\bibinfo{author}{Koutlis, C.}, \bibinfo{author}{Papadopoulos, S.},
  \bibinfo{year}{2024}.
\newblock \bibinfo{title}{Leveraging representations from intermediate
  encoder-blocks for synthetic image detection}, in:
  \bibinfo{booktitle}{European Conference on computer vision},
  \bibinfo{organization}{Springer}. pp. \bibinfo{pages}{394--411}.
\bibitem[{Laiti et~al.(2024)Laiti, Liberatori, De~Min and
  Ricci}]{laiti2024conditioned}
\bibinfo{author}{Laiti, F.}, \bibinfo{author}{Liberatori, B.},
  \bibinfo{author}{De~Min, T.}, \bibinfo{author}{Ricci, E.},
  \bibinfo{year}{2024}.
\newblock \bibinfo{title}{Conditioned prompt-optimization for continual
  deepfake detection}, in: \bibinfo{booktitle}{International Conference on
  Pattern Recognition}, \bibinfo{organization}{Springer}. pp.
  \bibinfo{pages}{64--79}.
\bibitem[{Li et~al.(2023)Li, Huang, Paudel, Wang, Shahbazi, Hong and
  Van~Gool}]{li2023continual}
\bibinfo{author}{Li, C.}, \bibinfo{author}{Huang, Z.}, \bibinfo{author}{Paudel,
  D.P.}, \bibinfo{author}{Wang, Y.}, \bibinfo{author}{Shahbazi, M.},
  \bibinfo{author}{Hong, X.}, \bibinfo{author}{Van~Gool, L.},
  \bibinfo{year}{2023}.
\newblock \bibinfo{title}{A continual deepfake detection benchmark: Dataset,
  methods, and essentials}, in: \bibinfo{booktitle}{Proceedings of the IEEE/CVF
  winter conference on applications of computer vision}, pp.
  \bibinfo{pages}{1339--1349}.
\bibitem[{Li et~al.(2025)Li, Ciamarra, Caldelli and Berretti}]{li2025clip}
\bibinfo{author}{Li, Q.}, \bibinfo{author}{Ciamarra, A.},
  \bibinfo{author}{Caldelli, R.}, \bibinfo{author}{Berretti, S.},
  \bibinfo{year}{2025}.
\newblock \bibinfo{title}{A {CLIP}-based approach for synthetic image detection
  under distribution shift} .
\bibitem[{Liu et~al.(2024)Liu, Xue, Liu and Liu}]{liu2024enhancing}
\bibinfo{author}{Liu, Q.}, \bibinfo{author}{Xue, Z.}, \bibinfo{author}{Liu,
  H.}, \bibinfo{author}{Liu, J.}, \bibinfo{year}{2024}.
\newblock \bibinfo{title}{Enhancing deepfake detection with diversified
  self-blending images and residuals}.
\newblock \bibinfo{journal}{IEEE Access} \bibinfo{volume}{12},
  \bibinfo{pages}{46109--46117}.
\bibitem[{Lopez-Paz and Ranzato(2017)}]{lopez2017gradient}
\bibinfo{author}{Lopez-Paz, D.}, \bibinfo{author}{Ranzato, M.},
  \bibinfo{year}{2017}.
\newblock \bibinfo{title}{Gradient episodic memory for continual learning}.
\newblock \bibinfo{journal}{Advances in neural information processing systems}
  \bibinfo{volume}{30}.
\bibitem[{Mandelli et~al.(2022)Mandelli, Bonettini, Bestagini and
  Tubaro}]{mandelli2022detecting}
\bibinfo{author}{Mandelli, S.}, \bibinfo{author}{Bonettini, N.},
  \bibinfo{author}{Bestagini, P.}, \bibinfo{author}{Tubaro, S.},
  \bibinfo{year}{2022}.
\newblock \bibinfo{title}{Detecting {GAN}-generated images by orthogonal
  training of multiple {CNN}s}, in: \bibinfo{booktitle}{2022 IEEE International
  Conference on Image Processing (ICIP)}, \bibinfo{organization}{IEEE}. pp.
  \bibinfo{pages}{3091--3095}.
\bibitem[{Marra et~al.(2019)Marra, Saltori, Boato and
  Verdoliva}]{marra2019incremental}
\bibinfo{author}{Marra, F.}, \bibinfo{author}{Saltori, C.},
  \bibinfo{author}{Boato, G.}, \bibinfo{author}{Verdoliva, L.},
  \bibinfo{year}{2019}.
\newblock \bibinfo{title}{Incremental learning for the detection and
  classification of gan-generated images}, in: \bibinfo{booktitle}{2019 IEEE
  international workshop on information forensics and security (WIFS)},
  \bibinfo{organization}{IEEE}. pp. \bibinfo{pages}{1--6}.
\bibitem[{McCloskey and Cohen(1989)}]{mccloskey1989catastrophic}
\bibinfo{author}{McCloskey, M.}, \bibinfo{author}{Cohen, N.J.},
  \bibinfo{year}{1989}.
\newblock \bibinfo{title}{Catastrophic interference in connectionist networks:
  The sequential learning problem}, in: \bibinfo{booktitle}{Psychology of
  learning and motivation}. \bibinfo{publisher}{Elsevier}.
  volume~\bibinfo{volume}{24}, pp. \bibinfo{pages}{109--165}.
\bibitem[{Mirsky and Lee(2021)}]{mirsky2021creation}
\bibinfo{author}{Mirsky, Y.}, \bibinfo{author}{Lee, W.}, \bibinfo{year}{2021}.
\newblock \bibinfo{title}{The creation and detection of deepfakes: A survey}.
\newblock \bibinfo{journal}{ACM computing surveys (CSUR)} \bibinfo{volume}{54},
  \bibinfo{pages}{1--41}.
\bibitem[{Moschella et~al.(2022)Moschella, Maiorca, Fumero, Norelli, Locatello
  and Rodol{\`a}}]{moschella2022relative}
\bibinfo{author}{Moschella, L.}, \bibinfo{author}{Maiorca, V.},
  \bibinfo{author}{Fumero, M.}, \bibinfo{author}{Norelli, A.},
  \bibinfo{author}{Locatello, F.}, \bibinfo{author}{Rodol{\`a}, E.},
  \bibinfo{year}{2022}.
\newblock \bibinfo{title}{Relative representations enable zero-shot latent
  space communication}.
\newblock \bibinfo{journal}{arXiv preprint arXiv:2209.15430} .
\bibitem[{Nicolas et~al.(2024)Nicolas, Chiaroni, Ziko, Ahmad, Desrosiers and
  Dolz}]{nicolas2024mopclip}
\bibinfo{author}{Nicolas, J.}, \bibinfo{author}{Chiaroni, F.},
  \bibinfo{author}{Ziko, I.}, \bibinfo{author}{Ahmad, O.},
  \bibinfo{author}{Desrosiers, C.}, \bibinfo{author}{Dolz, J.},
  \bibinfo{year}{2024}.
\newblock \bibinfo{title}{Mop-clip: A mixture of prompt-tuned clip models for
  domain incremental learning}, in: \bibinfo{booktitle}{Proceedings of the
  IEEE/CVF Winter Conference on Applications of Computer Vision (WACV)}, pp.
  \bibinfo{pages}{1762--1772}.
\bibitem[{{NVIDIA Research Projects}()}]{ffhqdataset}
\bibinfo{author}{{NVIDIA Research Projects}}, .
\newblock \bibinfo{title}{{Flickr-Faces-HQ dataset (FFHQ)}}.
\newblock \bibinfo{howpublished}{\url{https://github.com/NVlabs/ffhq-dataset}}.
\newblock \bibinfo{note}{Accessed: 3 April 2026}.
\bibitem[{Ojha et~al.(2023)Ojha, Li and Lee}]{ojha2023towards}
\bibinfo{author}{Ojha, U.}, \bibinfo{author}{Li, Y.}, \bibinfo{author}{Lee,
  Y.J.}, \bibinfo{year}{2023}.
\newblock \bibinfo{title}{Towards universal fake image detectors that
  generalize across generative models}, in: \bibinfo{booktitle}{Proceedings of
  the IEEE/CVF Conference on Computer Vision and Pattern Recognition}, pp.
  \bibinfo{pages}{24480--24489}.
\bibitem[{Pan et~al.(2023)Pan, Yin, Wei, Lin, Ba, Liu, Wang, Cavallaro and
  Ren}]{pan2023dfil}
\bibinfo{author}{Pan, K.}, \bibinfo{author}{Yin, Y.}, \bibinfo{author}{Wei,
  Y.}, \bibinfo{author}{Lin, F.}, \bibinfo{author}{Ba, Z.},
  \bibinfo{author}{Liu, Z.}, \bibinfo{author}{Wang, Z.},
  \bibinfo{author}{Cavallaro, L.}, \bibinfo{author}{Ren, K.},
  \bibinfo{year}{2023}.
\newblock \bibinfo{title}{Dfil: Deepfake incremental learning by exploiting
  domain-invariant forgery clues}, in: \bibinfo{booktitle}{Proceedings of the
  31st ACM International Conference on Multimedia}, pp.
  \bibinfo{pages}{8035--8046}.
\bibitem[{Paszke et~al.(2019)Paszke, Gross, Massa, Lerer, Bradbury, Chanan,
  Killeen, Lin, Gimelshein, Antiga et~al.}]{paszke2019pytorch}
\bibinfo{author}{Paszke, A.}, \bibinfo{author}{Gross, S.},
  \bibinfo{author}{Massa, F.}, \bibinfo{author}{Lerer, A.},
  \bibinfo{author}{Bradbury, J.}, \bibinfo{author}{Chanan, G.},
  \bibinfo{author}{Killeen, T.}, \bibinfo{author}{Lin, Z.},
  \bibinfo{author}{Gimelshein, N.}, \bibinfo{author}{Antiga, L.}, et~al.,
  \bibinfo{year}{2019}.
\newblock \bibinfo{title}{Pytorch: An imperative style, high-performance deep
  learning library}.
\newblock \bibinfo{journal}{Advances in neural information processing systems}
  \bibinfo{volume}{32}.
\bibitem[{Pei et~al.(2024)Pei, Zhang, Hu, Zhang, Wang, Wu, Zhai, Yang and
  Tao}]{pei2024deepfake}
\bibinfo{author}{Pei, G.}, \bibinfo{author}{Zhang, J.}, \bibinfo{author}{Hu,
  M.}, \bibinfo{author}{Zhang, Z.}, \bibinfo{author}{Wang, C.},
  \bibinfo{author}{Wu, Y.}, \bibinfo{author}{Zhai, G.}, \bibinfo{author}{Yang,
  J.}, \bibinfo{author}{Tao, D.}, \bibinfo{year}{2024}.
\newblock \bibinfo{title}{Deepfake generation and detection: A benchmark and
  survey}.
\newblock \bibinfo{journal}{ACM Computing Surveys} .
\bibitem[{Qiao et~al.(2023)Qiao, Chen, Zhou, Shi, Shao, Shen and
  Luo}]{qiao2023csc}
\bibinfo{author}{Qiao, T.}, \bibinfo{author}{Chen, Y.}, \bibinfo{author}{Zhou,
  X.}, \bibinfo{author}{Shi, R.}, \bibinfo{author}{Shao, H.},
  \bibinfo{author}{Shen, K.}, \bibinfo{author}{Luo, X.}, \bibinfo{year}{2023}.
\newblock \bibinfo{title}{Csc-net: Cross-color spatial co-occurrence matrix
  network for detecting synthesized fake images}.
\newblock \bibinfo{journal}{IEEE Transactions on Cognitive and Developmental
  Systems} \bibinfo{volume}{16}, \bibinfo{pages}{369--379}.
\bibitem[{Rebuffi et~al.(2017)Rebuffi, Kolesnikov, Sperl and
  Lampert}]{rebuffi2017icarl}
\bibinfo{author}{Rebuffi, S.A.}, \bibinfo{author}{Kolesnikov, A.},
  \bibinfo{author}{Sperl, G.}, \bibinfo{author}{Lampert, C.H.},
  \bibinfo{year}{2017}.
\newblock \bibinfo{title}{icarl: Incremental classifier and representation
  learning}, in: \bibinfo{booktitle}{Proceedings of the IEEE conference on
  Computer Vision and Pattern Recognition}, pp. \bibinfo{pages}{2001--2010}.
\bibitem[{Rombach et~al.(2022)Rombach, Blattmann, Lorenz, Esser and
  Ommer}]{rombach2022high}
\bibinfo{author}{Rombach, R.}, \bibinfo{author}{Blattmann, A.},
  \bibinfo{author}{Lorenz, D.}, \bibinfo{author}{Esser, P.},
  \bibinfo{author}{Ommer, B.}, \bibinfo{year}{2022}.
\newblock \bibinfo{title}{High-resolution image synthesis with latent diffusion
  models}, in: \bibinfo{booktitle}{Proceedings of the IEEE/CVF conference on
  computer vision and pattern recognition}, pp. \bibinfo{pages}{10684--10695}.
\bibitem[{Sauer et~al.(2022)Sauer, Schwarz and Geiger}]{sauer2022stylegan}
\bibinfo{author}{Sauer, A.}, \bibinfo{author}{Schwarz, K.},
  \bibinfo{author}{Geiger, A.}, \bibinfo{year}{2022}.
\newblock \bibinfo{title}{Stylegan-xl: Scaling stylegan to large diverse
  datasets}, in: \bibinfo{booktitle}{ACM SIGGRAPH 2022 conference proceedings},
  pp. \bibinfo{pages}{1--10}.
\bibitem[{Shiohara and Yamasaki(2022)}]{shiohara2022detecting}
\bibinfo{author}{Shiohara, K.}, \bibinfo{author}{Yamasaki, T.},
  \bibinfo{year}{2022}.
\newblock \bibinfo{title}{Detecting deepfakes with self-blended images}, in:
  \bibinfo{booktitle}{Proceedings of the IEEE/CVF conference on computer vision
  and pattern recognition}, pp. \bibinfo{pages}{18720--18729}.
\bibitem[{Tan et~al.(2023)Tan, Zhao, Wei, Gu and Wei}]{tan2023learning}
\bibinfo{author}{Tan, C.}, \bibinfo{author}{Zhao, Y.}, \bibinfo{author}{Wei,
  S.}, \bibinfo{author}{Gu, G.}, \bibinfo{author}{Wei, Y.},
  \bibinfo{year}{2023}.
\newblock \bibinfo{title}{Learning on gradients: Generalized artifacts
  representation for {GAN}-generated images detection}, in:
  \bibinfo{booktitle}{Proceedings of the IEEE/CVF Conference on Computer Vision
  and Pattern Recognition}, pp. \bibinfo{pages}{12105--12114}.
\bibitem[{Tassone et~al.(2024)Tassone, Maiano and
  Amerini}]{tassone2024continuous}
\bibinfo{author}{Tassone, F.}, \bibinfo{author}{Maiano, L.},
  \bibinfo{author}{Amerini, I.}, \bibinfo{year}{2024}.
\newblock \bibinfo{title}{Continuous fake media detection: adapting deepfake
  detectors to new generative techniques}.
\newblock \bibinfo{journal}{Computer Vision and Image Understanding}
  \bibinfo{volume}{249}, \bibinfo{pages}{104143}.
\bibitem[{Tolosana et~al.(2020)Tolosana, Vera-Rodriguez, Fierrez, Morales and
  Ortega-Garcia}]{tolosana2020deepfakes}
\bibinfo{author}{Tolosana, R.}, \bibinfo{author}{Vera-Rodriguez, R.},
  \bibinfo{author}{Fierrez, J.}, \bibinfo{author}{Morales, A.},
  \bibinfo{author}{Ortega-Garcia, J.}, \bibinfo{year}{2020}.
\newblock \bibinfo{title}{Deepfakes and beyond: A survey of face manipulation
  and fake detection}.
\newblock \bibinfo{journal}{Information fusion} \bibinfo{volume}{64},
  \bibinfo{pages}{131--148}.
\bibitem[{Verdoliva(2020)}]{verdoliva2020media}
\bibinfo{author}{Verdoliva, L.}, \bibinfo{year}{2020}.
\newblock \bibinfo{title}{Media forensics and deepfakes: an overview}.
\newblock \bibinfo{journal}{IEEE journal of selected topics in signal
  processing} \bibinfo{volume}{14}, \bibinfo{pages}{910--932}.
\bibitem[{Wang et~al.(2020)Wang, Wang, Zhang, Owens and Efros}]{wang2020cnn}
\bibinfo{author}{Wang, S.Y.}, \bibinfo{author}{Wang, O.},
  \bibinfo{author}{Zhang, R.}, \bibinfo{author}{Owens, A.},
  \bibinfo{author}{Efros, A.A.}, \bibinfo{year}{2020}.
\newblock \bibinfo{title}{{CNN}-generated images are surprisingly easy to
  spot... for now}, in: \bibinfo{booktitle}{Proceedings of the IEEE/CVF
  Conference on Computer Vision and Pattern Recognition}, pp.
  \bibinfo{pages}{8695--8704}.
\bibitem[{Wang et~al.(2022)Wang, Huang and Hong}]{wang2022s}
\bibinfo{author}{Wang, Y.}, \bibinfo{author}{Huang, Z.}, \bibinfo{author}{Hong,
  X.}, \bibinfo{year}{2022}.
\newblock \bibinfo{title}{S-prompts learning with pre-trained transformers: An
  occam’s razor for domain incremental learning}.
\newblock \bibinfo{journal}{Advances in Neural Information Processing Systems}
  \bibinfo{volume}{35}, \bibinfo{pages}{5682--5695}.
\bibitem[{Zhang et~al.(2019)Zhang, Karaman and Chang}]{zhang2019detecting}
\bibinfo{author}{Zhang, X.}, \bibinfo{author}{Karaman, S.},
  \bibinfo{author}{Chang, S.F.}, \bibinfo{year}{2019}.
\newblock \bibinfo{title}{Detecting and simulating artifacts in {GAN} fake
  images}, in: \bibinfo{booktitle}{2019 IEEE international workshop on
  information forensics and security (WIFS)}, \bibinfo{organization}{IEEE}. pp.
  \bibinfo{pages}{1--6}.

\end{thebibliography}

\appendix

\section{Detailed Performance on HQFD}
\label{app:ffhq_matrices}

We report the detailed continual evaluation matrices for the High-Quality Facial Deepfake (HQFD) dataset  under the four task orders considered in Sec.~\ref{sec:results_hqfd}.
These matrices complement the condensed results in Tab.~\ref{tab:ffhq} by showing the performance of each method on every test domain after each incremental update.

\begin{table*}[p]
\centering
\caption{
\textbf{HQFD, Chronological order.}
Rows indicate the last observed training domain and columns indicate the test domain.
Below each matrix we report final Continual AUC (C-AUC), Backward Transfer AUC (BWT-AUC), and Forward Transfer AUC (FWT-AUC).
Higher C-AUC and FWT-AUC are better.
For BWT-AUC, larger values indicate less forgetting, while negative values indicate degradation on previously observed domains.
}
\label{tab:seq_a_auc_results_by_method}

\begin{subtable}[t]{0.48\textwidth}
\centering
\caption{Baseline}
\label{tab:seq_a_auc_baseline}
\resizebox{\linewidth}{!}{%
\begin{tabular}{l|cccccc}
\toprule
\diagbox[width=5.5em, height=2em, trim=l]{\textbf{Train}}{\textbf{Test}} & SG1 & SG2 & SDv1.4 & SG3 & SG-XL & SDv2.1 \\
\midrule
SG1      & 1.000 & 0.533 & 0.674 & 0.449 & 0.439 & 0.671 \\
SG2      & 0.917 & 1.000 & 0.940 & 0.966 & 0.738 & 0.932 \\
SDv1.4   & 0.633 & 0.821 & 1.000 & 0.612 & 0.561 & 1.000 \\
SG3      & 0.887 & 0.980 & 0.897 & 1.000 & 0.803 & 0.853 \\
SG-XL    & 0.696 & 0.922 & 0.879 & 0.925 & 1.000 & 0.729 \\
SDv2.1   & 0.480 & 0.566 & 1.000 & 0.434 & 0.539 & 1.000 \\
\midrule
\multicolumn{7}{c}{\textbf{C-AUC:} 0.6698 \quad \textbf{BWT-AUC:} -0.3963 \quad \textbf{FWT-AUC:} -0.1514} \\
\bottomrule
\end{tabular}}
\end{subtable}
\hfill
\begin{subtable}[t]{0.48\textwidth}
\centering
\caption{iCaRL}
\label{tab:seq_a_auc_icarl}
\resizebox{\linewidth}{!}{%
\begin{tabular}{l|cccccc}
\toprule
\diagbox[width=5.5em, height=2em, trim=l]{\textbf{Train}}{\textbf{Test}} & SG1 & SG2 & SDv1.4 & SG3 & SG-XL & SDv2.1 \\
\midrule
SG1      & 0.917 & 0.500 & 0.500 & 0.500 & 0.500 & 0.500 \\
SG2      & 0.729 & 0.997 & 0.695 & 0.766 & 0.535 & 0.654 \\
SDv1.4   & 0.614 & 0.908 & 0.994 & 0.542 & 0.503 & 0.993 \\
SG3      & 0.675 & 0.901 & 0.789 & 0.997 & 0.535 & 0.732 \\
SG-XL    & 0.518 & 0.563 & 0.535 & 0.622 & 0.999 & 0.528 \\
SDv2.1   & 0.499 & 0.515 & 0.991 & 0.494 & 0.496 & 0.991 \\
\midrule
\multicolumn{7}{c}{\textbf{C-AUC:} 0.6643 \quad \textbf{BWT-AUC:} -0.3820 \quad \textbf{FWT-AUC:} -0.3157} \\
\bottomrule
\end{tabular}}
\end{subtable}

\vspace{0.8em}

\begin{subtable}[t]{0.48\textwidth}
\centering
\caption{FD}
\label{tab:seq_a_auc_fd}
\resizebox{\linewidth}{!}{%
\begin{tabular}{l|cccccc}
\toprule
\diagbox[width=5.5em, height=2em, trim=l]{\textbf{Train}}{\textbf{Test}} & SG1 & SG2 & SDv1.4 & SG3 & SG-XL & SDv2.1 \\
\midrule
SG1      & 1.000 & 0.460 & 0.505 & 0.399 & 0.378 & 0.557 \\
SG2      & 0.898 & 1.000 & 0.964 & 0.981 & 0.878 & 0.920 \\
SDv1.4   & 0.636 & 0.799 & 1.000 & 0.627 & 0.624 & 1.000 \\
SG3      & 0.825 & 0.987 & 0.964 & 1.000 & 0.860 & 0.840 \\
SG-XL    & 0.766 & 0.937 & 0.867 & 0.938 & 1.000 & 0.736 \\
SDv2.1   & 0.538 & 0.684 & 1.000 & 0.553 & 0.592 & 1.000 \\
\midrule
\multicolumn{7}{c}{\textbf{C-AUC:} 0.7279 \quad \textbf{BWT-AUC:} -0.3265 \quad \textbf{FWT-AUC:} -0.1462} \\
\bottomrule
\end{tabular}}
\end{subtable}
\hfill
\begin{subtable}[t]{0.48\textwidth}
\centering
\caption{KD}
\label{tab:seq_a_auc_kd}
\resizebox{\linewidth}{!}{%
\begin{tabular}{l|cccccc}
\toprule
\diagbox[width=5.5em, height=2em, trim=l]{\textbf{Train}}{\textbf{Test}} & SG1 & SG2 & SDv1.4 & SG3 & SG-XL & SDv2.1 \\
\midrule
SG1      & 1.000 & 0.475 & 0.499 & 0.378 & 0.356 & 0.548 \\
SG2      & 0.902 & 1.000 & 0.858 & 0.954 & 0.601 & 0.905 \\
SDv1.4   & 0.897 & 0.999 & 1.000 & 0.916 & 0.602 & 0.998 \\
SG3      & 0.940 & 0.999 & 0.960 & 0.999 & 0.910 & 0.913 \\
SG-XL    & 0.933 & 0.999 & 0.941 & 1.000 & 1.000 & 0.897 \\
SDv2.1   & 0.934 & 0.999 & 1.000 & 1.000 & 0.978 & 1.000 \\
\midrule
\multicolumn{7}{c}{\textbf{C-AUC:} 0.9849 \quad \textbf{BWT-AUC:} -0.0179 \quad \textbf{FWT-AUC:} -0.0616} \\
\bottomrule
\end{tabular}}
\end{subtable}

\vspace{0.8em}

\begin{subtable}[t]{0.48\textwidth}
\centering
\caption{EWC}
\label{tab:seq_a_auc_ewc}
\resizebox{\linewidth}{!}{%
\begin{tabular}{l|cccccc}
\toprule
\diagbox[width=5.5em, height=2em, trim=l]{\textbf{Train}}{\textbf{Test}} & SG1 & SG2 & SDv1.4 & SG3 & SG-XL & SDv2.1 \\
\midrule
SG1      & 1.000 & 0.519 & 0.679 & 0.459 & 0.411 & 0.579 \\
SG2      & 0.919 & 1.000 & 0.938 & 0.974 & 0.808 & 0.936 \\
SDv1.4   & 0.552 & 0.827 & 1.000 & 0.547 & 0.462 & 1.000 \\
SG3      & 0.870 & 0.995 & 0.930 & 1.000 & 0.767 & 0.917 \\
SG-XL    & 0.780 & 0.965 & 0.928 & 0.989 & 1.000 & 0.844 \\
SDv2.1   & 0.514 & 0.633 & 1.000 & 0.568 & 0.560 & 1.000 \\
\midrule
\multicolumn{7}{c}{\textbf{C-AUC:} 0.7125 \quad \textbf{BWT-AUC:} -0.3450 \quad \textbf{FWT-AUC:} -0.1520} \\
\bottomrule
\end{tabular}}
\end{subtable}
\hfill
\begin{subtable}[t]{0.48\textwidth}
\centering
\caption{UCIR}
\label{tab:seq_a_auc_ucir}
\resizebox{\linewidth}{!}{%
\begin{tabular}{l|cccccc}
\toprule
\diagbox[width=5.5em, height=2em, trim=l]{\textbf{Train}}{\textbf{Test}} & SG1 & SG2 & SDv1.4 & SG3 & SG-XL & SDv2.1 \\
\midrule
SG1      & 1.000 & 0.505 & 0.474 & 0.510 & 0.503 & 0.518 \\
SG2      & 0.886 & 1.000 & 0.945 & 0.971 & 0.839 & 0.921 \\
SDv1.4   & 0.625 & 0.847 & 1.000 & 0.689 & 0.642 & 1.000 \\
SG3      & 0.880 & 0.989 & 0.932 & 1.000 & 0.870 & 0.848 \\
SG-XL    & 0.730 & 0.929 & 0.818 & 0.947 & 1.000 & 0.731 \\
SDv2.1   & 0.547 & 0.751 & 1.000 & 0.649 & 0.658 & 1.000 \\
\midrule
\multicolumn{7}{c}{\textbf{C-AUC:} 0.7674 \quad \textbf{BWT-AUC:} -0.2791 \quad \textbf{FWT-AUC:} 0.2462} \\
\bottomrule
\end{tabular}}
\end{subtable}

\vspace{0.8em}

\begin{subtable}[t]{0.48\textwidth}
\centering
\caption{DER++}
\label{tab:seq_a_auc_derpp}
\resizebox{\linewidth}{!}{%
\begin{tabular}{l|cccccc}
\toprule
\diagbox[width=5.5em, height=2em, trim=l]{\textbf{Train}}{\textbf{Test}} & SG1 & SG2 & SDv1.4 & SG3 & SG-XL & SDv2.1 \\
\midrule
SG1      & 1.000 & 0.633 & 0.626 & 0.577 & 0.539 & 0.603 \\
SG2      & 0.990 & 1.000 & 0.893 & 0.988 & 0.851 & 0.902 \\
SDv1.4   & 0.986 & 0.993 & 1.000 & 0.884 & 0.704 & 0.998 \\
SG3      & 0.980 & 0.997 & 0.995 & 0.999 & 0.803 & 0.968 \\
SG-XL    & 0.963 & 0.990 & 0.985 & 0.992 & 1.000 & 0.937 \\
SDv2.1   & 0.968 & 0.984 & 1.000 & 0.974 & 0.993 & 1.000 \\
\midrule
\multicolumn{7}{c}{\textbf{C-AUC:} 0.9864 \quad \textbf{BWT-AUC:} -0.0160 \quad \textbf{FWT-AUC:} -0.0437} \\
\bottomrule
\end{tabular}}
\end{subtable}
\hfill
\begin{subtable}[t]{0.48\textwidth}
\centering
\caption{\method}
\label{tab:seq_a_auc_method}
\resizebox{\linewidth}{!}{%
\begin{tabular}{l|cccccc}
\toprule
\diagbox[width=5.5em, height=2em, trim=l]{\textbf{Train}}{\textbf{Test}} & SG1 & SG2 & SDv1.4 & SG3 & SG-XL & SDv2.1 \\
\midrule
SG1      & 1.000 & 0.898 & 0.887 & 0.573 & 0.527 & 0.862 \\
SG2      & 1.000 & 0.998 & 0.951 & 0.983 & 0.961 & 0.928 \\
SDv1.4   & 0.996 & 0.989 & 0.996 & 0.927 & 0.891 & 0.967 \\
SG3      & 0.998 & 0.997 & 0.962 & 0.996 & 0.981 & 0.930 \\
SG-XL    & 0.996 & 0.996 & 0.945 & 0.993 & 0.994 & 0.909 \\
SDv2.1   & 0.996 & 0.990 & 0.991 & 0.971 & 0.992 & 0.993 \\
\midrule
\multicolumn{7}{c}{\textbf{C-AUC:} 0.9889 \quad \textbf{BWT-AUC:} -0.0088 \quad \textbf{FWT-AUC:} 0.4332} \\
\bottomrule
\end{tabular}}
\end{subtable}

\end{table*}

\begin{table*}[p]
\centering
\caption{
\textbf{HQFD, GAN first.}
Rows indicate the last observed training domain and columns indicate the test domain.
Below each matrix we report final Continual AUC (C-AUC), Backward Transfer AUC (BWT-AUC), and Forward Transfer AUC (FWT-AUC).
Higher C-AUC and FWT-AUC are better.
For BWT-AUC, larger values indicate less forgetting, while negative values indicate degradation on previously observed domains.
}
\label{tab:seq_b_auc_results_by_method}

\begin{subtable}[t]{0.48\textwidth}
\centering
\caption{Baseline}
\label{tab:seq_b_auc_baseline}
\resizebox{\linewidth}{!}{%
\begin{tabular}{l|cccccc}
\toprule
\diagbox[width=5.5em, height=2em, trim=l]{\textbf{Train}}{\textbf{Test}} & SG1 & SG2 & SG3 & SG-XL & SDv1.4 & SDv2.1 \\
\midrule
SG1      & 1.000 & 0.530 & 0.460 & 0.383 & 0.651 & 0.635 \\
SG2      & 0.921 & 1.000 & 0.982 & 0.826 & 0.950 & 0.913 \\
SG3      & 0.924 & 0.998 & 1.000 & 0.844 & 0.879 & 0.824 \\
SG-XL    & 0.752 & 0.947 & 0.954 & 1.000 & 0.864 & 0.770 \\
SDv1.4   & 0.590 & 0.819 & 0.669 & 0.736 & 1.000 & 1.000 \\
SDv2.1   & 0.571 & 0.667 & 0.542 & 0.634 & 1.000 & 1.000 \\
\midrule
\multicolumn{7}{c}{\textbf{C-AUC:} 0.7357 \quad \textbf{BWT-AUC:} -0.3171 \quad \textbf{FWT-AUC:} -0.0535} \\
\bottomrule
\end{tabular}}
\end{subtable}
\hfill
\begin{subtable}[t]{0.48\textwidth}
\centering
\caption{iCaRL}
\label{tab:seq_b_auc_icarl}
\resizebox{\linewidth}{!}{%
\begin{tabular}{l|cccccc}
\toprule
\diagbox[width=5.5em, height=2em, trim=l]{\textbf{Train}}{\textbf{Test}} & SG1 & SG2 & SG3 & SG-XL & SDv1.4 & SDv2.1 \\
\midrule
SG1      & 0.966 & 0.500 & 0.500 & 0.500 & 0.500 & 0.500 \\
SG2      & 0.790 & 0.983 & 0.879 & 0.590 & 0.794 & 0.810 \\
SG3      & 0.858 & 0.987 & 0.988 & 0.626 & 0.676 & 0.696 \\
SG-XL    & 0.625 & 0.901 & 0.877 & 0.998 & 0.551 & 0.570 \\
SDv1.4   & 0.514 & 0.691 & 0.540 & 0.518 & 0.997 & 0.996 \\
SDv2.1   & 0.507 & 0.565 & 0.499 & 0.496 & 0.987 & 0.987 \\
\midrule
\multicolumn{7}{c}{\textbf{C-AUC:} 0.6735 \quad \textbf{BWT-AUC:} -0.3756 \quad \textbf{FWT-AUC:} -0.1852} \\
\bottomrule
\end{tabular}}
\end{subtable}

\vspace{0.8em}

\begin{subtable}[t]{0.48\textwidth}
\centering
\caption{FD}
\label{tab:seq_b_auc_fd}
\resizebox{\linewidth}{!}{%
\begin{tabular}{l|cccccc}
\toprule
\diagbox[width=5.5em, height=2em, trim=l]{\textbf{Train}}{\textbf{Test}} & SG1 & SG2 & SG3 & SG-XL & SDv1.4 & SDv2.1 \\
\midrule
SG1      & 1.000 & 0.550 & 0.496 & 0.436 & 0.632 & 0.616 \\
SG2      & 0.874 & 1.000 & 0.959 & 0.863 & 0.959 & 0.902 \\
SG3      & 0.915 & 0.998 & 1.000 & 0.895 & 0.909 & 0.809 \\
SG-XL    & 0.829 & 0.979 & 0.979 & 1.000 & 0.841 & 0.757 \\
SDv1.4   & 0.616 & 0.758 & 0.655 & 0.692 & 1.000 & 1.000 \\
SDv2.1   & 0.513 & 0.652 & 0.517 & 0.573 & 1.000 & 1.000 \\
\midrule
\multicolumn{7}{c}{\textbf{C-AUC:} 0.7092 \quad \textbf{BWT-AUC:} -0.3489 \quad \textbf{FWT-AUC:} -0.0473} \\
\bottomrule
\end{tabular}}
\end{subtable}
\hfill
\begin{subtable}[t]{0.48\textwidth}
\centering
\caption{KD}
\label{tab:seq_b_auc_kd}
\resizebox{\linewidth}{!}{%
\begin{tabular}{l|cccccc}
\toprule
\diagbox[width=5.5em, height=2em, trim=l]{\textbf{Train}}{\textbf{Test}} & SG1 & SG2 & SG3 & SG-XL & SDv1.4 & SDv2.1 \\
\midrule
SG1      & 1.000 & 0.627 & 0.534 & 0.472 & 0.464 & 0.587 \\
SG2      & 0.954 & 1.000 & 0.906 & 0.654 & 0.858 & 0.878 \\
SG3      & 0.946 & 0.999 & 1.000 & 0.641 & 0.769 & 0.825 \\
SG-XL    & 0.896 & 0.930 & 0.911 & 1.000 & 0.594 & 0.711 \\
SDv1.4   & 0.896 & 0.913 & 0.803 & 0.979 & 1.000 & 0.999 \\
SDv2.1   & 0.882 & 0.873 & 0.740 & 0.926 & 1.000 & 1.000 \\
\midrule
\multicolumn{7}{c}{\textbf{C-AUC:} 0.9035 \quad \textbf{BWT-AUC:} -0.1157 \quad \textbf{FWT-AUC:} -0.1416} \\
\bottomrule
\end{tabular}}
\end{subtable}

\vspace{0.8em}

\begin{subtable}[t]{0.48\textwidth}
\centering
\caption{EWC}
\label{tab:seq_b_auc_ewc}
\resizebox{\linewidth}{!}{%
\begin{tabular}{l|cccccc}
\toprule
\diagbox[width=5.5em, height=2em, trim=l]{\textbf{Train}}{\textbf{Test}} & SG1 & SG2 & SG3 & SG-XL & SDv1.4 & SDv2.1 \\
\midrule
SG1      & 1.000 & 0.520 & 0.458 & 0.420 & 0.586 & 0.514 \\
SG2      & 0.910 & 1.000 & 0.975 & 0.886 & 0.952 & 0.919 \\
SG3      & 0.923 & 0.998 & 1.000 & 0.901 & 0.942 & 0.862 \\
SG-XL    & 0.822 & 0.975 & 0.984 & 1.000 & 0.912 & 0.798 \\
SDv1.4   & 0.682 & 0.880 & 0.786 & 0.922 & 1.000 & 0.999 \\
SDv2.1   & 0.573 & 0.746 & 0.588 & 0.638 & 1.000 & 1.000 \\
\midrule
\multicolumn{7}{c}{\textbf{C-AUC:} 0.7577 \quad \textbf{BWT-AUC:} -0.2908 \quad \textbf{FWT-AUC:} -0.0332} \\
\bottomrule
\end{tabular}}
\end{subtable}
\hfill
\begin{subtable}[t]{0.48\textwidth}
\centering
\caption{UCIR}
\label{tab:seq_b_auc_ucir}
\resizebox{\linewidth}{!}{%
\begin{tabular}{l|cccccc}
\toprule
\diagbox[width=5.5em, height=2em, trim=l]{\textbf{Train}}{\textbf{Test}} & SG1 & SG2 & SG3 & SG-XL & SDv1.4 & SDv2.1 \\
\midrule
SG1      & 1.000 & 0.686 & 0.637 & 0.446 & 0.597 & 0.614 \\
SG2      & 0.937 & 1.000 & 0.982 & 0.849 & 0.959 & 0.917 \\
SG3      & 0.917 & 0.998 & 1.000 & 0.849 & 0.876 & 0.829 \\
SG-XL    & 0.782 & 0.946 & 0.952 & 1.000 & 0.854 & 0.721 \\
SDv1.4   & 0.604 & 0.838 & 0.754 & 0.743 & 1.000 & 0.998 \\
SDv2.1   & 0.528 & 0.686 & 0.585 & 0.610 & 1.000 & 1.000 \\
\midrule
\multicolumn{7}{c}{\textbf{C-AUC:} 0.7350 \quad \textbf{BWT-AUC:} -0.3180 \quad \textbf{FWT-AUC:} 0.3846} \\
\bottomrule
\end{tabular}}
\end{subtable}

\vspace{0.8em}

\begin{subtable}[t]{0.48\textwidth}
\centering
\caption{DER++}
\label{tab:seq_b_auc_derpp}
\resizebox{\linewidth}{!}{%
\begin{tabular}{l|cccccc}
\toprule
\diagbox[width=5.5em, height=2em, trim=l]{\textbf{Train}}{\textbf{Test}} & SG1 & SG2 & SG3 & SG-XL & SDv1.4 & SDv2.1 \\
\midrule
SG1      & 1.000 & 0.471 & 0.449 & 0.402 & 0.704 & 0.681 \\
SG2      & 0.990 & 1.000 & 0.935 & 0.769 & 0.868 & 0.867 \\
SG3      & 0.983 & 0.997 & 1.000 & 0.895 & 0.772 & 0.781 \\
SG-XL    & 0.966 & 0.987 & 0.993 & 1.000 & 0.685 & 0.698 \\
SDv1.4   & 0.972 & 0.988 & 0.991 & 0.996 & 1.000 & 0.995 \\
SDv2.1   & 0.950 & 0.964 & 0.957 & 0.985 & 0.999 & 1.000 \\
\midrule
\multicolumn{7}{c}{\textbf{C-AUC:} 0.9757 \quad \textbf{BWT-AUC:} -0.0289 \quad \textbf{FWT-AUC:} -0.0987} \\
\bottomrule
\end{tabular}}
\end{subtable}
\hfill
\begin{subtable}[t]{0.48\textwidth}
\centering
\caption{\method}
\label{tab:seq_b_auc_method}
\resizebox{\linewidth}{!}{%
\begin{tabular}{l|cccccc}
\toprule
\diagbox[width=5.5em, height=2em, trim=l]{\textbf{Train}}{\textbf{Test}} & SG1 & SG2 & SG3 & SG-XL & SDv1.4 & SDv2.1 \\
\midrule
SG1      & 1.000 & 0.888 & 0.551 & 0.512 & 0.889 & 0.864 \\
SG2      & 0.999 & 0.998 & 0.985 & 0.961 & 0.947 & 0.920 \\
SG3      & 0.999 & 0.998 & 0.995 & 0.979 & 0.946 & 0.909 \\
SG-XL    & 0.993 & 0.995 & 0.992 & 0.993 & 0.923 & 0.875 \\
SDv1.4   & 0.988 & 0.989 & 0.949 & 0.975 & 0.997 & 0.960 \\
SDv2.1   & 0.996 & 0.988 & 0.931 & 0.963 & 0.993 & 0.994 \\
\midrule
\multicolumn{7}{c}{\textbf{C-AUC:} 0.9774 \quad \textbf{BWT-AUC:} -0.0226 \quad \textbf{FWT-AUC:} 0.4469} \\
\bottomrule
\end{tabular}}
\end{subtable}

\end{table*}

\begin{table*}[p]
\centering
\caption{
\textbf{HQFD, Diffusion first.}
Rows indicate the last observed training domain and columns indicate the test domain.
Below each matrix we report final Continual AUC (C-AUC), Backward Transfer AUC (BWT-AUC), and Forward Transfer AUC (FWT-AUC).
Higher C-AUC and FWT-AUC are better.
For BWT-AUC, larger values indicate less forgetting, while negative values indicate degradation on previously observed domains.
}
\label{tab:seq_c_auc_results_by_method}

\begin{subtable}[t]{0.48\textwidth}
\centering
\caption{Baseline}
\label{tab:seq_c_auc_baseline}
\resizebox{\linewidth}{!}{%
\begin{tabular}{l|cccccc}
\toprule
\diagbox[width=5.5em, height=2em, trim=l]{\textbf{Train}}{\textbf{Test}} & SDv1.4 & SDv2.1 & SG1 & SG2 & SG3 & SG-XL \\
\midrule
SDv1.4   & 1.000 & 1.000 & 0.548 & 0.663 & 0.556 & 0.559 \\
SDv2.1   & 1.000 & 1.000 & 0.553 & 0.559 & 0.428 & 0.396 \\
SG1      & 0.704 & 0.721 & 1.000 & 0.510 & 0.430 & 0.365 \\
SG2      & 0.980 & 0.947 & 0.956 & 1.000 & 0.980 & 0.841 \\
SG3      & 0.910 & 0.846 & 0.927 & 0.998 & 1.000 & 0.845 \\
SG-XL    & 0.829 & 0.772 & 0.782 & 0.954 & 0.942 & 1.000 \\
\midrule
\multicolumn{7}{c}{\textbf{C-AUC:} 0.8799 \quad \textbf{BWT-AUC:} -0.1441 \quad \textbf{FWT-AUC:} -0.1489} \\
\bottomrule
\end{tabular}}
\end{subtable}
\hfill
\begin{subtable}[t]{0.48\textwidth}
\centering
\caption{iCaRL}
\label{tab:seq_c_auc_icarl}
\resizebox{\linewidth}{!}{%
\begin{tabular}{l|cccccc}
\toprule
\diagbox[width=5.5em, height=2em, trim=l]{\textbf{Train}}{\textbf{Test}} & SDv1.4 & SDv2.1 & SG1 & SG2 & SG3 & SG-XL \\
\midrule
SDv1.4   & 0.985 & 0.926 & 0.500 & 0.500 & 0.500 & 0.500 \\
SDv2.1   & 0.997 & 0.997 & 0.500 & 0.500 & 0.500 & 0.500 \\
SG1      & 0.586 & 0.631 & 0.991 & 0.528 & 0.500 & 0.500 \\
SG2      & 0.863 & 0.859 & 0.911 & 0.969 & 0.951 & 0.755 \\
SG3      & 0.865 & 0.820 & 0.906 & 0.970 & 0.970 & 0.793 \\
SG-XL    & 0.781 & 0.703 & 0.821 & 0.988 & 0.990 & 0.993 \\
\midrule
\multicolumn{7}{c}{\textbf{C-AUC:} 0.8793 \quad \textbf{BWT-AUC:} -0.1258 \quad \textbf{FWT-AUC:} -0.1867} \\
\bottomrule
\end{tabular}}
\end{subtable}

\vspace{0.8em}

\begin{subtable}[t]{0.48\textwidth}
\centering
\caption{FD}
\label{tab:seq_c_auc_fd}
\resizebox{\linewidth}{!}{%
\begin{tabular}{l|cccccc}
\toprule
\diagbox[width=5.5em, height=2em, trim=l]{\textbf{Train}}{\textbf{Test}} & SDv1.4 & SDv2.1 & SG1 & SG2 & SG3 & SG-XL \\
\midrule
SDv1.4   & 1.000 & 1.000 & 0.534 & 0.555 & 0.461 & 0.484 \\
SDv2.1   & 1.000 & 1.000 & 0.610 & 0.659 & 0.499 & 0.546 \\
SG1      & 0.826 & 0.791 & 1.000 & 0.581 & 0.496 & 0.448 \\
SG2      & 0.966 & 0.936 & 0.942 & 1.000 & 0.987 & 0.870 \\
SG3      & 0.940 & 0.874 & 0.925 & 0.998 & 1.000 & 0.895 \\
SG-XL    & 0.828 & 0.739 & 0.766 & 0.954 & 0.959 & 1.000 \\
\midrule
\multicolumn{7}{c}{\textbf{C-AUC:} 0.8744 \quad \textbf{BWT-AUC:} -0.1507 \quad \textbf{FWT-AUC:} -0.1150} \\
\bottomrule
\end{tabular}}
\end{subtable}
\hfill
\begin{subtable}[t]{0.48\textwidth}
\centering
\caption{KD}
\label{tab:seq_c_auc_kd}
\resizebox{\linewidth}{!}{%
\begin{tabular}{l|cccccc}
\toprule
\diagbox[width=5.5em, height=2em, trim=l]{\textbf{Train}}{\textbf{Test}} & SDv1.4 & SDv2.1 & SG1 & SG2 & SG3 & SG-XL \\
\midrule
SDv1.4   & 1.000 & 1.000 & 0.520 & 0.690 & 0.544 & 0.564 \\
SDv2.1   & 1.000 & 1.000 & 0.488 & 0.688 & 0.529 & 0.527 \\
SG1      & 1.000 & 0.999 & 1.000 & 0.686 & 0.545 & 0.534 \\
SG2      & 0.999 & 0.998 & 0.990 & 1.000 & 0.856 & 0.655 \\
SG3      & 0.997 & 0.993 & 0.982 & 0.999 & 0.999 & 0.807 \\
SG-XL    & 0.999 & 0.995 & 0.976 & 0.998 & 0.998 & 1.000 \\
\midrule
\multicolumn{7}{c}{\textbf{C-AUC:} 0.9943 \quad \textbf{BWT-AUC:} -0.0066 \quad \textbf{FWT-AUC:} -0.1623} \\
\bottomrule
\end{tabular}}
\end{subtable}

\vspace{0.8em}

\begin{subtable}[t]{0.48\textwidth}
\centering
\caption{EWC}
\label{tab:seq_c_auc_ewc}
\resizebox{\linewidth}{!}{%
\begin{tabular}{l|cccccc}
\toprule
\diagbox[width=5.5em, height=2em, trim=l]{\textbf{Train}}{\textbf{Test}} & SDv1.4 & SDv2.1 & SG1 & SG2 & SG3 & SG-XL \\
\midrule
SDv1.4   & 1.000 & 1.000 & 0.557 & 0.703 & 0.588 & 0.580 \\
SDv2.1   & 1.000 & 1.000 & 0.525 & 0.600 & 0.457 & 0.489 \\
SG1      & 0.801 & 0.748 & 1.000 & 0.564 & 0.471 & 0.498 \\
SG2      & 0.961 & 0.913 & 0.953 & 1.000 & 0.985 & 0.855 \\
SG3      & 0.910 & 0.852 & 0.926 & 0.999 & 1.000 & 0.889 \\
SG-XL    & 0.880 & 0.806 & 0.871 & 0.991 & 0.997 & 1.000 \\
\midrule
\multicolumn{7}{c}{\textbf{C-AUC:} 0.9242 \quad \textbf{BWT-AUC:} -0.0909 \quad \textbf{FWT-AUC:} -0.1337} \\
\bottomrule
\end{tabular}}
\end{subtable}
\hfill
\begin{subtable}[t]{0.48\textwidth}
\centering
\caption{UCIR}
\label{tab:seq_c_auc_ucir}
\resizebox{\linewidth}{!}{%
\begin{tabular}{l|cccccc}
\toprule
\diagbox[width=5.5em, height=2em, trim=l]{\textbf{Train}}{\textbf{Test}} & SDv1.4 & SDv2.1 & SG1 & SG2 & SG3 & SG-XL \\
\midrule
SDv1.4   & 1.000 & 1.000 & 0.564 & 0.683 & 0.580 & 0.574 \\
SDv2.1   & 1.000 & 1.000 & 0.508 & 0.563 & 0.467 & 0.507 \\
SG1      & 0.812 & 0.779 & 1.000 & 0.664 & 0.582 & 0.606 \\
SG2      & 0.940 & 0.931 & 0.960 & 1.000 & 0.989 & 0.862 \\
SG3      & 0.861 & 0.845 & 0.952 & 0.999 & 1.000 & 0.890 \\
SG-XL    & 0.777 & 0.723 & 0.850 & 0.970 & 0.977 & 1.000 \\
\midrule
\multicolumn{7}{c}{\textbf{C-AUC:} 0.8830 \quad \textbf{BWT-AUC:} -0.1404 \quad \textbf{FWT-AUC:} 0.2248} \\
\bottomrule
\end{tabular}}
\end{subtable}

\vspace{0.8em}

\begin{subtable}[t]{0.48\textwidth}
\centering
\caption{DER++}
\label{tab:seq_c_auc_derpp}
\resizebox{\linewidth}{!}{%
\begin{tabular}{l|cccccc}
\toprule
\diagbox[width=5.5em, height=2em, trim=l]{\textbf{Train}}{\textbf{Test}} & SDv1.4 & SDv2.1 & SG1 & SG2 & SG3 & SG-XL \\
\midrule
SDv1.4   & 1.000 & 1.000 & 0.604 & 0.753 & 0.675 & 0.636 \\
SDv2.1   & 1.000 & 1.000 & 0.561 & 0.676 & 0.563 & 0.554 \\
SG1      & 0.998 & 0.999 & 1.000 & 0.668 & 0.580 & 0.598 \\
SG2      & 0.996 & 0.994 & 0.993 & 1.000 & 0.956 & 0.800 \\
SG3      & 0.983 & 0.986 & 0.974 & 0.996 & 1.000 & 0.833 \\
SG-XL    & 0.988 & 0.990 & 0.981 & 0.994 & 0.997 & 1.000 \\
\midrule
\multicolumn{7}{c}{\textbf{C-AUC:} 0.9917 \quad \textbf{BWT-AUC:} -0.0098 \quad \textbf{FWT-AUC:} -0.1237} \\
\bottomrule
\end{tabular}}
\end{subtable}
\hfill
\begin{subtable}[t]{0.48\textwidth}
\centering
\caption{\method}
\label{tab:seq_c_auc_method}
\resizebox{\linewidth}{!}{%
\begin{tabular}{l|cccccc}
\toprule
\diagbox[width=5.5em, height=2em, trim=l]{\textbf{Train}}{\textbf{Test}} & SDv1.4 & SDv2.1 & SG1 & SG2 & SG3 & SG-XL \\
\midrule
SDv1.4   & 1.000 & 1.000 & 0.798 & 0.965 & 0.851 & 0.858 \\
SDv2.1   & 1.000 & 1.000 & 0.846 & 0.967 & 0.861 & 0.852 \\
SG1      & 0.997 & 0.992 & 0.987 & 0.993 & 0.977 & 0.962 \\
SG2      & 1.000 & 0.991 & 0.984 & 0.998 & 0.985 & 0.980 \\
SG3      & 0.995 & 0.995 & 0.983 & 0.996 & 0.996 & 0.988 \\
SG-XL    & 0.995 & 0.993 & 0.982 & 0.994 & 0.991 & 0.996 \\
\midrule
\multicolumn{7}{c}{\textbf{C-AUC:} 0.9919 \quad \textbf{BWT-AUC:} -0.0049 \quad \textbf{FWT-AUC:} 0.4625} \\
\bottomrule
\end{tabular}}
\end{subtable}

\end{table*}

\begin{table*}[p]
\centering
\caption{
\textbf{HQFD, Random order.}
Rows indicate the last observed training domain and columns indicate the test domain.
Below each matrix we report final Continual AUC (C-AUC), Backward Transfer AUC (BWT-AUC), and Forward Transfer AUC (FWT-AUC).
Higher C-AUC and FWT-AUC are better.
For BWT-AUC, larger values indicate less forgetting, while negative values indicate degradation on previously observed domains.
}
\label{tab:seq_d_auc_results_by_method}

\begin{subtable}[t]{0.48\textwidth}
\centering
\caption{Baseline}
\label{tab:seq_d_auc_baseline}
\resizebox{\linewidth}{!}{%
\begin{tabular}{l|cccccc}
\toprule
\diagbox[width=5.5em, height=2em, trim=l]{\textbf{Train}}{\textbf{Test}} & SG2 & SDv1.4 & SG-XL & SG3 & SDv2.1 & SG1 \\
\midrule
SG2      & 1.000 & 0.967 & 0.916 & 0.993 & 0.930 & 0.913 \\
SDv1.4   & 0.865 & 1.000 & 0.629 & 0.620 & 0.999 & 0.499 \\
SG-XL    & 0.926 & 0.894 & 1.000 & 0.848 & 0.800 & 0.727 \\
SG3      & 0.993 & 0.912 & 0.978 & 1.000 & 0.829 & 0.905 \\
SDv2.1   & 0.791 & 1.000 & 0.662 & 0.684 & 1.000 & 0.565 \\
SG1      & 0.642 & 0.840 & 0.499 & 0.526 & 0.867 & 1.000 \\
\midrule
\multicolumn{7}{c}{\textbf{C-AUC:} 0.7291 \quad \textbf{BWT-AUC:} -0.3251 \quad \textbf{FWT-AUC:} -0.2037} \\
\bottomrule
\end{tabular}}
\end{subtable}
\hfill
\begin{subtable}[t]{0.48\textwidth}
\centering
\caption{iCaRL}
\label{tab:seq_d_auc_icarl}
\resizebox{\linewidth}{!}{%
\begin{tabular}{l|cccccc}
\toprule
\diagbox[width=5.5em, height=2em, trim=l]{\textbf{Train}}{\textbf{Test}} & SG2 & SDv1.4 & SG-XL & SG3 & SDv2.1 & SG1 \\
\midrule
SG2      & 0.971 & 0.514 & 0.500 & 0.508 & 0.531 & 0.500 \\
SDv1.4   & 0.983 & 0.983 & 0.751 & 0.900 & 0.981 & 0.692 \\
SG-XL    & 0.990 & 0.904 & 0.995 & 0.827 & 0.786 & 0.652 \\
SG3      & 0.980 & 0.856 & 0.909 & 0.985 & 0.762 & 0.770 \\
SDv2.1   & 0.889 & 0.963 & 0.608 & 0.813 & 0.963 & 0.542 \\
SG1      & 0.584 & 0.902 & 0.494 & 0.522 & 0.945 & 0.976 \\
\midrule
\multicolumn{7}{c}{\textbf{C-AUC:} 0.7371 \quad \textbf{BWT-AUC:} -0.2898 \quad \textbf{FWT-AUC:} -0.2923} \\
\bottomrule
\end{tabular}}
\end{subtable}

\vspace{0.8em}

\begin{subtable}[t]{0.48\textwidth}
\centering
\caption{FD}
\label{tab:seq_d_auc_fd}
\resizebox{\linewidth}{!}{%
\begin{tabular}{l|cccccc}
\toprule
\diagbox[width=5.5em, height=2em, trim=l]{\textbf{Train}}{\textbf{Test}} & SG2 & SDv1.4 & SG-XL & SG3 & SDv2.1 & SG1 \\
\midrule
SG2      & 1.000 & 0.968 & 0.902 & 0.990 & 0.947 & 0.914 \\
SDv1.4   & 0.859 & 1.000 & 0.581 & 0.621 & 1.000 & 0.587 \\
SG-XL    & 0.833 & 0.876 & 1.000 & 0.724 & 0.760 & 0.693 \\
SG3      & 0.994 & 0.892 & 0.986 & 1.000 & 0.846 & 0.913 \\
SDv2.1   & 0.752 & 1.000 & 0.538 & 0.609 & 1.000 & 0.575 \\
SG1      & 0.673 & 0.900 & 0.552 & 0.569 & 0.907 & 1.000 \\
\midrule
\multicolumn{7}{c}{\textbf{C-AUC:} 0.7669 \quad \textbf{BWT-AUC:} -0.2797 \quad \textbf{FWT-AUC:} -0.2322} \\
\bottomrule
\end{tabular}}
\end{subtable}
\hfill
\begin{subtable}[t]{0.48\textwidth}
\centering
\caption{KD}
\label{tab:seq_d_auc_kd}
\resizebox{\linewidth}{!}{%
\begin{tabular}{l|cccccc}
\toprule
\diagbox[width=5.5em, height=2em, trim=l]{\textbf{Train}}{\textbf{Test}} & SG2 & SDv1.4 & SG-XL & SG3 & SDv2.1 & SG1 \\
\midrule
SG2      & 1.000 & 0.975 & 0.897 & 0.984 & 0.931 & 0.874 \\
SDv1.4   & 1.000 & 1.000 & 0.877 & 0.980 & 0.997 & 0.881 \\
SG-XL    & 1.000 & 0.994 & 1.000 & 0.980 & 0.953 & 0.872 \\
SG3      & 1.000 & 0.990 & 0.992 & 1.000 & 0.943 & 0.901 \\
SDv2.1   & 1.000 & 1.000 & 0.963 & 0.997 & 1.000 & 0.887 \\
SG1      & 0.998 & 0.987 & 0.930 & 0.976 & 0.949 & 1.000 \\
\midrule
\multicolumn{7}{c}{\textbf{C-AUC:} 0.9733 \quad \textbf{BWT-AUC:} -0.0320 \quad \textbf{FWT-AUC:} -0.0393} \\
\bottomrule
\end{tabular}}
\end{subtable}

\vspace{0.8em}

\begin{subtable}[t]{0.48\textwidth}
\centering
\caption{EWC}
\label{tab:seq_d_auc_ewc}
\resizebox{\linewidth}{!}{%
\begin{tabular}{l|cccccc}
\toprule
\diagbox[width=5.5em, height=2em, trim=l]{\textbf{Train}}{\textbf{Test}} & SG2 & SDv1.4 & SG-XL & SG3 & SDv2.1 & SG1 \\
\midrule
SG2      & 1.000 & 0.966 & 0.883 & 0.983 & 0.947 & 0.902 \\
SDv1.4   & 0.964 & 1.000 & 0.665 & 0.767 & 1.000 & 0.643 \\
SG-XL    & 0.965 & 0.937 & 1.000 & 0.907 & 0.883 & 0.739 \\
SG3      & 0.998 & 0.941 & 0.979 & 1.000 & 0.901 & 0.906 \\
SDv2.1   & 0.837 & 1.000 & 0.659 & 0.788 & 1.000 & 0.584 \\
SG1      & 0.804 & 0.890 & 0.644 & 0.699 & 0.906 & 1.000 \\
\midrule
\multicolumn{7}{c}{\textbf{C-AUC:} 0.8241 \quad \textbf{BWT-AUC:} -0.2111 \quad \textbf{FWT-AUC:} -0.1660} \\
\bottomrule
\end{tabular}}
\end{subtable}
\hfill
\begin{subtable}[t]{0.48\textwidth}
\centering
\caption{UCIR}
\label{tab:seq_d_auc_ucir}
\resizebox{\linewidth}{!}{%
\begin{tabular}{l|cccccc}
\toprule
\diagbox[width=5.5em, height=2em, trim=l]{\textbf{Train}}{\textbf{Test}} & SG2 & SDv1.4 & SG-XL & SG3 & SDv2.1 & SG1 \\
\midrule
SG2      & 1.000 & 0.937 & 0.918 & 0.985 & 0.920 & 0.900 \\
SDv1.4   & 0.919 & 1.000 & 0.720 & 0.747 & 1.000 & 0.700 \\
SG-XL    & 0.906 & 0.825 & 1.000 & 0.841 & 0.712 & 0.743 \\
SG3      & 0.994 & 0.886 & 0.986 & 1.000 & 0.813 & 0.926 \\
SDv2.1   & 0.783 & 1.000 & 0.611 & 0.624 & 1.000 & 0.593 \\
SG1      & 0.723 & 0.862 & 0.605 & 0.685 & 0.858 & 1.000 \\
\midrule
\multicolumn{7}{c}{\textbf{C-AUC:} 0.7889 \quad \textbf{BWT-AUC:} -0.2533 \quad \textbf{FWT-AUC:} 0.5007} \\
\bottomrule
\end{tabular}}
\end{subtable}

\vspace{0.8em}

\begin{subtable}[t]{0.48\textwidth}
\centering
\caption{DER++}
\label{tab:seq_d_auc_derpp}
\resizebox{\linewidth}{!}{%
\begin{tabular}{l|cccccc}
\toprule
\diagbox[width=5.5em, height=2em, trim=l]{\textbf{Train}}{\textbf{Test}} & SG2 & SDv1.4 & SG-XL & SG3 & SDv2.1 & SG1 \\
\midrule
SG2      & 1.000 & 0.977 & 0.902 & 0.960 & 0.901 & 0.845 \\
SDv1.4   & 0.997 & 1.000 & 0.777 & 0.855 & 0.997 & 0.737 \\
SG-XL    & 0.993 & 0.996 & 1.000 & 0.863 & 0.944 & 0.738 \\
SG3      & 0.998 & 0.989 & 0.999 & 1.000 & 0.905 & 0.878 \\
SDv2.1   & 0.992 & 1.000 & 0.994 & 0.992 & 1.000 & 0.794 \\
SG1      & 0.987 & 0.997 & 0.988 & 0.983 & 0.998 & 1.000 \\
\midrule
\multicolumn{7}{c}{\textbf{C-AUC:} 0.9920 \quad \textbf{BWT-AUC:} -0.0095 \quad \textbf{FWT-AUC:} -0.1081} \\
\bottomrule
\end{tabular}}
\end{subtable}
\hfill
\begin{subtable}[t]{0.48\textwidth}
\centering
\caption{\method}
\label{tab:seq_d_auc_method}
\resizebox{\linewidth}{!}{%
\begin{tabular}{l|cccccc}
\toprule
\diagbox[width=5.5em, height=2em, trim=l]{\textbf{Train}}{\textbf{Test}} & SG2 & SDv1.4 & SG-XL & SG3 & SDv2.1 & SG1 \\
\midrule
SG2      & 1.000 & 0.975 & 0.988 & 0.997 & 0.939 & 0.941 \\
SDv1.4   & 0.999 & 0.998 & 0.981 & 0.991 & 0.965 & 0.910 \\
SG-XL    & 1.000 & 0.983 & 0.999 & 0.999 & 0.933 & 0.951 \\
SG3      & 1.000 & 0.984 & 0.998 & 1.000 & 0.940 & 0.965 \\
SDv2.1   & 0.999 & 0.995 & 0.985 & 0.991 & 0.995 & 0.930 \\
SG1      & 1.000 & 0.982 & 0.995 & 0.999 & 0.986 & 0.996 \\
\midrule
\multicolumn{7}{c}{\textbf{C-AUC:} 0.9930 \quad \textbf{BWT-AUC:} -0.0060 \quad \textbf{FWT-AUC:} 0.4651} \\
\bottomrule
\end{tabular}}
\end{subtable}

\end{table*}

\section{Detailed Performance on CDDB}
\label{app:cddb_matrices}

We report the detailed continual evaluation matrices for CDDB-Easy and CDDB-Grouped Long.
These protocols provide readable task-by-task matrices and complement the condensed CDDB results reported in Tab.~\ref{tab:cddb}.
For CDDB-Long, the full matrices contain twelve training steps and twelve test domains for each method, making them too large for inclusion in the paper appendix.
We therefore report CDDB-Long in condensed form in Tab.~\ref{tab:cddb}; the full matrices can be provided as supplementary material or released with the code for completeness.

\begin{table*}[p]
\centering
\caption{
\textbf{CDDB-Easy.}
AUC-based continual-learning results on the seven-domain Easy protocol.
Rows indicate the last observed training domain and columns indicate the test domain. Below each matrix we report final Continual AUC (C-AUC), Backward Transfer AUC (BWT-AUC), and Forward Transfer AUC (FWT-AUC). Higher C-AUC and FWT-AUC are better. For BWT-AUC, values closer to zero indicate less forgetting, while negative values indicate degradation on previously observed domains. AUC is reported because the CDDB test sets are heavily skewed toward Real, which makes raw accuracy misleading.
}
\label{tab:cddb_easy_auc_results_by_method}

\begin{subtable}[t]{0.48\textwidth}
\centering
\caption{Baseline}
\label{tab:cddb_easy_auc_baseline}
\resizebox{\linewidth}{!}{%
\begin{tabular}{l|ccccccc}
\toprule
\diagbox[width=5.5em, height=2em, trim=l]{\textbf{Train}}{\textbf{Test}} & GauGAN & BigGAN & CycleGAN & IMLE & DF & CRN & Wild \\
\midrule
GauGAN   & 0.994 & 0.794 & 0.892 & 0.918 & 0.336 & 0.873 & 0.325 \\
BigGAN   & 0.801 & 0.992 & 0.803 & 0.699 & 0.223 & 0.735 & 0.258 \\
CycleGAN & 0.764 & 0.909 & 0.993 & 0.834 & 0.423 & 0.738 & 0.427 \\
IMLE     & 0.508 & 0.420 & 0.366 & 1.000 & 0.151 & 1.000 & 0.260 \\
DF       & 0.377 & 0.384 & 0.341 & 0.838 & 0.999 & 0.807 & 0.901 \\
CRN      & 0.367 & 0.290 & 0.245 & 0.999 & 0.582 & 1.000 & 0.610 \\
Wild     & 0.385 & 0.421 & 0.401 & 0.769 & 0.879 & 0.748 & 0.968 \\
\midrule
\multicolumn{8}{c}{\textbf{C-AUC:} 0.6530 \quad \textbf{BWT-AUC:} -0.3957 \quad \textbf{FWT-AUC:} -0.2182} \\
\bottomrule
\end{tabular}}
\end{subtable}
\hfill
\begin{subtable}[t]{0.48\textwidth}
\centering
\caption{iCaRL}
\label{tab:cddb_easy_auc_icarl}
\resizebox{\linewidth}{!}{%
\begin{tabular}{l|ccccccc}
\toprule
\diagbox[width=5.5em, height=2em, trim=l]{\textbf{Train}}{\textbf{Test}} & GauGAN & BigGAN & CycleGAN & IMLE & DF & CRN & Wild \\
\midrule
GauGAN   & 0.949 & 0.614 & 0.573 & 0.621 & 0.485 & 0.566 & 0.485 \\
BigGAN   & 0.774 & 0.799 & 0.760 & 0.788 & 0.333 & 0.784 & 0.377 \\
CycleGAN & 0.614 & 0.691 & 0.991 & 0.640 & 0.491 & 0.551 & 0.504 \\
IMLE     & 0.566 & 0.561 & 0.565 & 0.973 & 0.487 & 0.973 & 0.489 \\
DF       & 0.512 & 0.518 & 0.513 & 0.897 & 0.976 & 0.741 & 0.539 \\
CRN      & 0.503 & 0.505 & 0.498 & 0.992 & 0.871 & 0.996 & 0.500 \\
Wild     & 0.435 & 0.454 & 0.436 & 0.662 & 0.866 & 0.530 & 0.905 \\
\midrule
\multicolumn{8}{c}{\textbf{C-AUC:} 0.6129 \quad \textbf{BWT-AUC:} -0.3831 \quad \textbf{FWT-AUC:} -0.2566} \\
\bottomrule
\end{tabular}}
\end{subtable}

\vspace{0.8em}

\begin{subtable}[t]{0.48\textwidth}
\centering
\caption{FD}
\label{tab:cddb_easy_auc_fd}
\resizebox{\linewidth}{!}{%
\begin{tabular}{l|ccccccc}
\toprule
\diagbox[width=5.5em, height=2em, trim=l]{\textbf{Train}}{\textbf{Test}} & GauGAN & BigGAN & CycleGAN & IMLE & DF & CRN & Wild \\
\midrule
GauGAN   & 0.997 & 0.823 & 0.872 & 0.867 & 0.161 & 0.624 & 0.369 \\
BigGAN   & 0.875 & 0.998 & 0.817 & 0.911 & 0.131 & 0.920 & 0.312 \\
CycleGAN & 0.798 & 0.910 & 0.995 & 0.836 & 0.499 & 0.758 & 0.406 \\
IMLE     & 0.469 & 0.395 & 0.370 & 1.000 & 0.195 & 1.000 & 0.290 \\
DF       & 0.352 & 0.325 & 0.474 & 0.933 & 0.999 & 0.927 & 0.846 \\
CRN      & 0.445 & 0.426 & 0.329 & 0.998 & 0.395 & 1.000 & 0.381 \\
Wild     & 0.463 & 0.394 & 0.397 & 0.711 & 0.807 & 0.645 & 0.953 \\
\midrule
\multicolumn{8}{c}{\textbf{C-AUC:} 0.6244 \quad \textbf{BWT-AUC:} -0.4286 \quad \textbf{FWT-AUC:} -0.2197} \\
\bottomrule
\end{tabular}}
\end{subtable}
\hfill
\begin{subtable}[t]{0.48\textwidth}
\centering
\caption{KD}
\label{tab:cddb_easy_auc_kd}
\resizebox{\linewidth}{!}{%
\begin{tabular}{l|ccccccc}
\toprule
\diagbox[width=5.5em, height=2em, trim=l]{\textbf{Train}}{\textbf{Test}} & GauGAN & BigGAN & CycleGAN & IMLE & DF & CRN & Wild \\
\midrule
GauGAN   & 0.995 & 0.795 & 0.884 & 0.777 & 0.248 & 0.736 & 0.245 \\
BigGAN   & 0.961 & 0.979 & 0.932 & 0.712 & 0.187 & 0.720 & 0.217 \\
CycleGAN & 0.921 & 0.921 & 0.993 & 0.661 & 0.164 & 0.609 & 0.232 \\
IMLE     & 0.861 & 0.859 & 0.952 & 1.000 & 0.153 & 1.000 & 0.216 \\
DF       & 0.811 & 0.822 & 0.921 & 0.646 & 0.992 & 0.640 & 0.222 \\
CRN      & 0.802 & 0.800 & 0.906 & 1.000 & 0.754 & 1.000 & 0.227 \\
Wild     & 0.659 & 0.671 & 0.777 & 0.618 & 0.582 & 0.581 & 0.954 \\
\midrule
\multicolumn{8}{c}{\textbf{C-AUC:} 0.6920 \quad \textbf{BWT-AUC:} -0.3448 \quad \textbf{FWT-AUC:} -0.3161} \\
\bottomrule
\end{tabular}}
\end{subtable}

\vspace{0.8em}

\begin{subtable}[t]{0.48\textwidth}
\centering
\caption{EWC}
\label{tab:cddb_easy_auc_ewc}
\resizebox{\linewidth}{!}{%
\begin{tabular}{l|ccccccc}
\toprule
\diagbox[width=5.5em, height=2em, trim=l]{\textbf{Train}}{\textbf{Test}} & GauGAN & BigGAN & CycleGAN & IMLE & DF & CRN & Wild \\
\midrule
GauGAN   & 0.993 & 0.799 & 0.735 & 0.771 & 0.220 & 0.634 & 0.492 \\
BigGAN   & 0.850 & 0.980 & 0.827 & 0.899 & 0.472 & 0.855 & 0.452 \\
CycleGAN & 0.873 & 0.921 & 0.999 & 0.799 & 0.370 & 0.535 & 0.335 \\
IMLE     & 0.706 & 0.694 & 0.768 & 1.000 & 0.142 & 1.000 & 0.155 \\
DF       & 0.415 & 0.378 & 0.539 & 0.940 & 0.997 & 0.890 & 0.878 \\
CRN      & 0.491 & 0.474 & 0.418 & 1.000 & 0.661 & 1.000 & 0.368 \\
Wild     & 0.397 & 0.429 & 0.415 & 0.867 & 0.866 & 0.839 & 0.968 \\
\midrule
\multicolumn{8}{c}{\textbf{C-AUC:} 0.6829 \quad \textbf{BWT-AUC:} -0.3595 \quad \textbf{FWT-AUC:} -0.2497} \\
\bottomrule
\end{tabular}}
\end{subtable}
\hfill
\begin{subtable}[t]{0.48\textwidth}
\centering
\caption{UCIR}
\label{tab:cddb_easy_auc_ucir}
\resizebox{\linewidth}{!}{%
\begin{tabular}{l|ccccccc}
\toprule
\diagbox[width=5.5em, height=2em, trim=l]{\textbf{Train}}{\textbf{Test}} & GauGAN & BigGAN & CycleGAN & IMLE & DF & CRN & Wild \\
\midrule
GauGAN   & 0.978 & 0.758 & 0.821 & 0.767 & 0.449 & 0.671 & 0.431 \\
BigGAN   & 0.843 & 0.996 & 0.781 & 0.669 & 0.633 & 0.505 & 0.747 \\
CycleGAN & 0.777 & 0.919 & 0.998 & 0.736 & 0.551 & 0.751 & 0.435 \\
IMLE     & 0.437 & 0.350 & 0.334 & 1.000 & 0.309 & 1.000 & 0.419 \\
DF       & 0.433 & 0.444 & 0.510 & 0.892 & 0.998 & 0.899 & 0.831 \\
CRN      & 0.433 & 0.469 & 0.397 & 0.997 & 0.724 & 1.000 & 0.530 \\
Wild     & 0.388 & 0.421 & 0.389 & 0.616 & 0.873 & 0.535 & 0.962 \\
\midrule
\multicolumn{8}{c}{\textbf{C-AUC:} 0.5977 \quad \textbf{BWT-AUC:} -0.4581 \quad \textbf{FWT-AUC:} 0.3082} \\
\bottomrule
\end{tabular}}
\end{subtable}

\vspace{0.8em}

\begin{subtable}[t]{0.48\textwidth}
\centering
\caption{DER++}
\label{tab:cddb_easy_auc_derpp}
\resizebox{\linewidth}{!}{%
\begin{tabular}{l|ccccccc}
\toprule
\diagbox[width=5.5em, height=2em, trim=l]{\textbf{Train}}{\textbf{Test}} & GauGAN & BigGAN & CycleGAN & IMLE & DF & CRN & Wild \\
\midrule
GauGAN   & 0.996 & 0.905 & 0.928 & 0.517 & 0.366 & 0.382 & 0.392 \\
BigGAN   & 0.952 & 0.997 & 0.962 & 0.536 & 0.388 & 0.390 & 0.398 \\
CycleGAN & 0.910 & 0.921 & 0.999 & 0.487 & 0.402 & 0.349 & 0.378 \\
IMLE     & 0.884 & 0.875 & 0.921 & 1.000 & 0.376 & 1.000 & 0.342 \\
DF       & 0.859 & 0.858 & 0.889 & 0.943 & 0.996 & 0.763 & 0.474 \\
CRN      & 0.869 & 0.873 & 0.889 & 0.999 & 0.752 & 1.000 & 0.409 \\
Wild     & 0.709 & 0.724 & 0.732 & 0.955 & 0.910 & 0.966 & 0.967 \\
\midrule
\multicolumn{8}{c}{\textbf{C-AUC:} 0.8520 \quad \textbf{BWT-AUC:} -0.1651 \quad \textbf{FWT-AUC:} -0.2312} \\
\bottomrule
\end{tabular}}
\end{subtable}
\hfill
\begin{subtable}[t]{0.48\textwidth}
\centering
\caption{\method}
\label{tab:cddb_easy_auc_method}
\resizebox{\linewidth}{!}{%
\begin{tabular}{l|ccccccc}
\toprule
\diagbox[width=5.5em, height=2em, trim=l]{\textbf{Train}}{\textbf{Test}} & GauGAN & BigGAN & CycleGAN & IMLE & DF & CRN & Wild \\
\midrule
GauGAN   & 1.000 & 0.960 & 0.990 & 0.990 & 0.280 & 0.945 & 0.204 \\
BigGAN   & 1.000 & 0.983 & 0.978 & 0.990 & 0.158 & 0.952 & 0.122 \\
CycleGAN & 1.000 & 0.961 & 0.997 & 0.941 & 0.879 & 0.767 & 0.832 \\
IMLE     & 1.000 & 0.752 & 0.926 & 0.998 & 0.119 & 0.991 & 0.091 \\
DF       & 0.995 & 0.852 & 0.920 & 0.878 & 0.969 & 0.734 & 0.899 \\
CRN      & 0.963 & 0.706 & 0.806 & 0.999 & 0.718 & 0.999 & 0.126 \\
Wild     & 0.816 & 0.779 & 0.778 & 0.870 & 0.918 & 0.897 & 0.918 \\
\midrule
\multicolumn{8}{c}{\textbf{C-AUC:} 0.8537 \quad \textbf{BWT-AUC:} -0.1481 \quad \textbf{FWT-AUC:} 0.1429} \\
\bottomrule
\end{tabular}}
\end{subtable}

\end{table*}

\begin{table*}[p]
\centering
\caption{
\textbf{CDDB-Hard.}
AUC-based continual-learning results on the five-domain Hard protocol.
Rows indicate the last observed training domain and columns indicate the test domain. Below each matrix we report final Continual AUC (C-AUC), Backward Transfer AUC (BWT-AUC), and Forward Transfer AUC (FWT-AUC). Higher C-AUC and FWT-AUC are better. For BWT-AUC, values closer to zero indicate less forgetting, while negative values indicate degradation on previously observed domains. AUC is reported because the CDDB test sets are heavily skewed toward Real, which makes raw accuracy misleading.
}
\label{tab:cddb_hard_auc_results_by_method}

\begin{subtable}[t]{0.48\textwidth}
\centering
\caption{Baseline}
\label{tab:cddb_hard_auc_baseline}
\resizebox{\linewidth}{!}{%
\begin{tabular}{l|ccccc}
\toprule
\diagbox[width=5.5em, height=2em, trim=l]{\textbf{Train}}{\textbf{Test}} & GauGAN & BigGAN & Wild & WFIR & SAN \\
\midrule
GauGAN   & 0.934 & 0.705 & 0.305 & 0.196 & 0.563 \\
BigGAN   & 0.839 & 0.998 & 0.344 & 0.100 & 0.768 \\
Wild     & 0.372 & 0.462 & 0.967 & 0.164 & 0.447 \\
WFIR     & 0.560 & 0.582 & 0.596 & 0.999 & 0.634 \\
SAN      & 0.678 & 0.733 & 0.435 & 0.185 & 0.942 \\
\midrule
\multicolumn{6}{c}{\textbf{C-AUC:} 0.5946 \quad \textbf{BWT-AUC:} -0.4668 \quad \textbf{FWT-AUC:} -0.3122} \\
\bottomrule
\end{tabular}}
\end{subtable}
\hfill
\begin{subtable}[t]{0.48\textwidth}
\centering
\caption{iCaRL}
\label{tab:cddb_hard_auc_icarl}
\resizebox{\linewidth}{!}{%
\begin{tabular}{l|ccccc}
\toprule
\diagbox[width=5.5em, height=2em, trim=l]{\textbf{Train}}{\textbf{Test}} & GauGAN & BigGAN & Wild & WFIR & SAN \\
\midrule
GauGAN   & 0.897 & 0.680 & 0.399 & 0.405 & 0.447 \\
BigGAN   & 0.693 & 0.694 & 0.217 & 0.228 & 0.644 \\
Wild     & 0.649 & 0.748 & 0.874 & 0.383 & 0.545 \\
WFIR     & 0.500 & 0.500 & 0.501 & 0.847 & 0.500 \\
SAN      & 0.500 & 0.506 & 0.588 & 0.813 & 0.796 \\
\midrule
\multicolumn{6}{c}{\textbf{C-AUC:} 0.6406 \quad \textbf{BWT-AUC:} -0.2262 \quad \textbf{FWT-AUC:} -0.3159} \\
\bottomrule
\end{tabular}}
\end{subtable}

\vspace{0.8em}

\begin{subtable}[t]{0.48\textwidth}
\centering
\caption{FD}
\label{tab:cddb_hard_auc_fd}
\resizebox{\linewidth}{!}{%
\begin{tabular}{l|ccccc}
\toprule
\diagbox[width=5.5em, height=2em, trim=l]{\textbf{Train}}{\textbf{Test}} & GauGAN & BigGAN & Wild & WFIR & SAN \\
\midrule
GauGAN   & 0.995 & 0.892 & 0.393 & 0.251 & 0.615 \\
BigGAN   & 0.882 & 0.996 & 0.275 & 0.310 & 0.753 \\
Wild     & 0.431 & 0.417 & 0.972 & 0.503 & 0.469 \\
WFIR     & 0.529 & 0.490 & 0.812 & 0.986 & 0.481 \\
SAN      & 0.625 & 0.679 & 0.339 & 0.443 & 0.907 \\
\midrule
\multicolumn{6}{c}{\textbf{C-AUC:} 0.5985 \quad \textbf{BWT-AUC:} -0.4659 \quad \textbf{FWT-AUC:} -0.2334} \\
\bottomrule
\end{tabular}}
\end{subtable}
\hfill
\begin{subtable}[t]{0.48\textwidth}
\centering
\caption{KD}
\label{tab:cddb_hard_auc_kd}
\resizebox{\linewidth}{!}{%
\begin{tabular}{l|ccccc}
\toprule
\diagbox[width=5.5em, height=2em, trim=l]{\textbf{Train}}{\textbf{Test}} & GauGAN & BigGAN & Wild & WFIR & SAN \\
\midrule
GauGAN   & 0.998 & 0.886 & 0.275 & 0.132 & 0.600 \\
BigGAN   & 0.982 & 0.990 & 0.229 & 0.113 & 0.674 \\
Wild     & 0.892 & 0.881 & 0.908 & 0.052 & 0.652 \\
WFIR     & 0.915 & 0.896 & 0.699 & 0.980 & 0.665 \\
SAN      & 0.878 & 0.865 & 0.599 & 0.785 & 0.752 \\
\midrule
\multicolumn{6}{c}{\textbf{C-AUC:} 0.7758 \quad \textbf{BWT-AUC:} -0.1872 \quad \textbf{FWT-AUC:} -0.2811} \\
\bottomrule
\end{tabular}}
\end{subtable}

\vspace{0.8em}

\begin{subtable}[t]{0.48\textwidth}
\centering
\caption{EWC}
\label{tab:cddb_hard_auc_ewc}
\resizebox{\linewidth}{!}{%
\begin{tabular}{l|ccccc}
\toprule
\diagbox[width=5.5em, height=2em, trim=l]{\textbf{Train}}{\textbf{Test}} & GauGAN & BigGAN & Wild & WFIR & SAN \\
\midrule
GauGAN   & 0.993 & 0.728 & 0.124 & 0.156 & 0.566 \\
BigGAN   & 0.909 & 0.991 & 0.204 & 0.105 & 0.684 \\
Wild     & 0.560 & 0.682 & 0.968 & 0.441 & 0.600 \\
WFIR     & 0.664 & 0.759 & 0.813 & 0.999 & 0.754 \\
SAN      & 0.536 & 0.571 & 0.685 & 0.416 & 0.927 \\
\midrule
\multicolumn{6}{c}{\textbf{C-AUC:} 0.6270 \quad \textbf{BWT-AUC:} -0.4357 \quad \textbf{FWT-AUC:} -0.2190} \\
\bottomrule
\end{tabular}}
\end{subtable}
\hfill
\begin{subtable}[t]{0.48\textwidth}
\centering
\caption{UCIR}
\label{tab:cddb_hard_auc_ucir}
\resizebox{\linewidth}{!}{%
\begin{tabular}{l|ccccc}
\toprule
\diagbox[width=5.5em, height=2em, trim=l]{\textbf{Train}}{\textbf{Test}} & GauGAN & BigGAN & Wild & WFIR & SAN \\
\midrule
GauGAN   & 0.992 & 0.787 & 0.589 & 0.570 & 0.515 \\
BigGAN   & 0.768 & 0.991 & 0.544 & 0.544 & 0.694 \\
Wild     & 0.437 & 0.483 & 0.969 & 0.354 & 0.477 \\
WFIR     & 0.437 & 0.503 & 0.627 & 0.998 & 0.515 \\
SAN      & 0.596 & 0.615 & 0.233 & 0.453 & 0.911 \\
\midrule
\multicolumn{6}{c}{\textbf{C-AUC:} 0.5618 \quad \textbf{BWT-AUC:} -0.5133 \quad \textbf{FWT-AUC:} -0.1319} \\
\bottomrule
\end{tabular}}
\end{subtable}

\vspace{0.8em}

\begin{subtable}[t]{0.48\textwidth}
\centering
\caption{DER++}
\label{tab:cddb_hard_auc_derpp}
\resizebox{\linewidth}{!}{%
\begin{tabular}{l|ccccc}
\toprule
\diagbox[width=5.5em, height=2em, trim=l]{\textbf{Train}}{\textbf{Test}} & GauGAN & BigGAN & Wild & WFIR & SAN \\
\midrule
GauGAN   & 0.998 & 0.926 & 0.357 & 0.064 & 0.866 \\
BigGAN   & 0.947 & 0.983 & 0.328 & 0.052 & 0.884 \\
Wild     & 0.732 & 0.751 & 0.968 & 0.039 & 0.744 \\
WFIR     & 0.780 & 0.801 & 0.809 & 0.727 & 0.827 \\
SAN      & 0.824 & 0.849 & 0.596 & 0.301 & 0.923 \\
\midrule
\multicolumn{6}{c}{\textbf{C-AUC:} 0.6987 \quad \textbf{BWT-AUC:} -0.2763 \quad \textbf{FWT-AUC:} -0.2382} \\
\bottomrule
\end{tabular}}
\end{subtable}
\hfill
\begin{subtable}[t]{0.48\textwidth}
\centering
\caption{\method}
\label{tab:cddb_hard_auc_method}
\resizebox{\linewidth}{!}{%
\begin{tabular}{l|ccccc}
\toprule
\diagbox[width=5.5em, height=2em, trim=l]{\textbf{Train}}{\textbf{Test}} & GauGAN & BigGAN & Wild & WFIR & SAN \\
\midrule
GauGAN   & 1.000 & 0.919 & 0.098 & 0.102 & 0.741 \\
BigGAN   & 1.000 & 0.990 & 0.613 & 0.665 & 0.805 \\
Wild     & 0.857 & 0.783 & 0.920 & 0.809 & 0.707 \\
WFIR     & 1.000 & 0.951 & 0.838 & 0.996 & 0.802 \\
SAN      & 1.000 & 0.956 & 0.504 & 0.515 & 0.936 \\
\midrule
\multicolumn{6}{c}{\textbf{C-AUC:} 0.7823 \quad \textbf{BWT-AUC:} -0.2325 \quad \textbf{FWT-AUC:} 0.2857} \\
\bottomrule
\end{tabular}}
\end{subtable}

\end{table*}

\begin{table*}[p]
\centering
\caption{
\textbf{CDDB-GroupedLong.}
AUC-based continual-learning results on the four grouped tasks of the Grouped Long protocol.
Rows indicate the last observed training domain and columns indicate the test domain. Below each matrix we report final Continual AUC (C-AUC), Backward Transfer AUC (BWT-AUC), and Forward Transfer AUC (FWT-AUC). Higher C-AUC and FWT-AUC are better. For BWT-AUC, values closer to zero indicate less forgetting, while negative values indicate degradation on previously observed domains. AUC is reported because the CDDB test sets are heavily skewed toward Real, which makes raw accuracy misleading.
}
\label{tab:cddb_groupedlong_auc_results_by_method}

\begin{subtable}[t]{0.48\textwidth}
\centering
\caption{Baseline}
\label{tab:cddb_groupedlong_auc_baseline}
\resizebox{\linewidth}{!}{%
\begin{tabular}{l|cccc}
\toprule
\diagbox[width=5.5em, height=2em, trim=l]{\textbf{Train}}{\textbf{Test}} & T1 & T2 & T3 & T4 \\
\midrule
T1       & 0.995 & 0.791 & 0.747 & 0.689 \\
T2       & 0.447 & 1.000 & 0.608 & 0.471 \\
T3       & 0.582 & 0.714 & 0.994 & 0.504 \\
T4       & 0.799 & 0.548 & 0.478 & 0.992 \\
\midrule
\multicolumn{5}{c}{\textbf{C-AUC:} 0.7043 \quad \textbf{BWT-AUC:} -0.3879 \quad \textbf{FWT-AUC:} -0.1989} \\
\bottomrule
\end{tabular}}
\end{subtable}
\hfill
\begin{subtable}[t]{0.48\textwidth}
\centering
\caption{iCaRL}
\label{tab:cddb_groupedlong_auc_icarl}
\resizebox{\linewidth}{!}{%
\begin{tabular}{l|cccc}
\toprule
\diagbox[width=5.5em, height=2em, trim=l]{\textbf{Train}}{\textbf{Test}} & T1 & T2 & T3 & T4 \\
\midrule
T1       & 0.819 & 0.762 & 0.433 & 0.582 \\
T2       & 0.558 & 0.889 & 0.527 & 0.541 \\
T3       & 0.466 & 0.612 & 0.897 & 0.435 \\
T4       & 0.507 & 0.830 & 0.844 & 0.881 \\
\midrule
\multicolumn{5}{c}{\textbf{C-AUC:} 0.7655 \quad \textbf{BWT-AUC:} -0.1411 \quad \textbf{FWT-AUC:} -0.2585} \\
\bottomrule
\end{tabular}}
\end{subtable}

\vspace{0.8em}

\begin{subtable}[t]{0.48\textwidth}
\centering
\caption{FD}
\label{tab:cddb_groupedlong_auc_fd}
\resizebox{\linewidth}{!}{%
\begin{tabular}{l|cccc}
\toprule
\diagbox[width=5.5em, height=2em, trim=l]{\textbf{Train}}{\textbf{Test}} & T1 & T2 & T3 & T4 \\
\midrule
T1       & 0.998 & 0.775 & 0.452 & 0.724 \\
T2       & 0.395 & 1.000 & 0.557 & 0.379 \\
T3       & 0.582 & 0.730 & 0.992 & 0.553 \\
T4       & 0.734 & 0.602 & 0.688 & 0.996 \\
\midrule
\multicolumn{5}{c}{\textbf{C-AUC:} 0.7549 \quad \textbf{BWT-AUC:} -0.3224 \quad \textbf{FWT-AUC:} -0.2061} \\
\bottomrule
\end{tabular}}
\end{subtable}
\hfill
\begin{subtable}[t]{0.48\textwidth}
\centering
\caption{KD}
\label{tab:cddb_groupedlong_auc_kd}
\resizebox{\linewidth}{!}{%
\begin{tabular}{l|cccc}
\toprule
\diagbox[width=5.5em, height=2em, trim=l]{\textbf{Train}}{\textbf{Test}} & T1 & T2 & T3 & T4 \\
\midrule
T1       & 0.999 & 0.821 & 0.340 & 0.704 \\
T2       & 0.959 & 0.998 & 0.329 & 0.488 \\
T3       & 0.851 & 0.876 & 0.981 & 0.425 \\
T4       & 0.874 & 0.866 & 0.757 & 0.981 \\
\midrule
\multicolumn{5}{c}{\textbf{C-AUC:} 0.8693 \quad \textbf{BWT-AUC:} -0.1606 \quad \textbf{FWT-AUC:} -0.3114} \\
\bottomrule
\end{tabular}}
\end{subtable}

\vspace{0.8em}

\begin{subtable}[t]{0.48\textwidth}
\centering
\caption{EWC}
\label{tab:cddb_groupedlong_auc_ewc}
\resizebox{\linewidth}{!}{%
\begin{tabular}{l|cccc}
\toprule
\diagbox[width=5.5em, height=2em, trim=l]{\textbf{Train}}{\textbf{Test}} & T1 & T2 & T3 & T4 \\
\midrule
T1       & 0.994 & 0.759 & 0.156 & 0.694 \\
T2       & 0.641 & 1.000 & 0.366 & 0.500 \\
T3       & 0.694 & 0.756 & 0.993 & 0.577 \\
T4       & 0.822 & 0.699 & 0.558 & 0.996 \\
\midrule
\multicolumn{5}{c}{\textbf{C-AUC:} 0.7687 \quad \textbf{BWT-AUC:} -0.3026 \quad \textbf{FWT-AUC:} -0.2643} \\
\bottomrule
\end{tabular}}
\end{subtable}
\hfill
\begin{subtable}[t]{0.48\textwidth}
\centering
\caption{UCIR}
\label{tab:cddb_groupedlong_auc_ucir}
\resizebox{\linewidth}{!}{%
\begin{tabular}{l|cccc}
\toprule
\diagbox[width=5.5em, height=2em, trim=l]{\textbf{Train}}{\textbf{Test}} & T1 & T2 & T3 & T4 \\
\midrule
T1       & 0.984 & 0.665 & 0.471 & 0.749 \\
T2       & 0.477 & 1.000 & 0.651 & 0.578 \\
T3       & 0.498 & 0.584 & 0.990 & 0.492 \\
T4       & 0.732 & 0.914 & 0.746 & 0.998 \\
\midrule
\multicolumn{5}{c}{\textbf{C-AUC:} 0.8477 \quad \textbf{BWT-AUC:} -0.1937 \quad \textbf{FWT-AUC:} -0.0568} \\
\bottomrule
\end{tabular}}
\end{subtable}

\vspace{0.8em}

\begin{subtable}[t]{0.48\textwidth}
\centering
\caption{DER++}
\label{tab:cddb_groupedlong_auc_derpp}
\resizebox{\linewidth}{!}{%
\begin{tabular}{l|cccc}
\toprule
\diagbox[width=5.5em, height=2em, trim=l]{\textbf{Train}}{\textbf{Test}} & T1 & T2 & T3 & T4 \\
\midrule
T1       & 0.995 & 0.619 & 0.066 & 0.734 \\
T2       & 0.841 & 0.999 & 0.078 & 0.650 \\
T3       & 0.697 & 0.974 & 0.979 & 0.514 \\
T4       & 0.816 & 0.934 & 0.503 & 0.962 \\
\midrule
\multicolumn{5}{c}{\textbf{C-AUC:} 0.8037 \quad \textbf{BWT-AUC:} -0.2404 \quad \textbf{FWT-AUC:} -0.4290} \\
\bottomrule
\end{tabular}}
\end{subtable}
\hfill
\begin{subtable}[t]{0.48\textwidth}
\centering
\caption{\method}
\label{tab:cddb_groupedlong_auc_method}
\resizebox{\linewidth}{!}{%
\begin{tabular}{l|cccc}
\toprule
\diagbox[width=5.5em, height=2em, trim=l]{\textbf{Train}}{\textbf{Test}} & T1 & T2 & T3 & T4 \\
\midrule
T1       & 1.000 & 0.805 & 0.195 & 0.836 \\
T2       & 0.999 & 0.985 & 0.796 & 0.649 \\
T3       & 0.967 & 0.747 & 0.968 & 0.775 \\
T4       & 1.000 & 0.882 & 0.768 & 0.979 \\
\midrule
\multicolumn{5}{c}{\textbf{C-AUC:} 0.9075 \quad \textbf{BWT-AUC:} -0.1009 \quad \textbf{FWT-AUC:} 0.2920} \\
\bottomrule
\end{tabular}}
\end{subtable}

\end{table*}

\end{document}